\documentclass{article}
\usepackage{microtype,graphicx,booktabs}
\usepackage[hyperfootnotes=false]{hyperref}

\usepackage[preprint]{icml2027}
\usepackage{bookmark}
\usepackage{amsmath,amssymb,mathtools,amsthm,aliascnt}
\usepackage{algorithm,algorithmic}
\usepackage[capitalize,noabbrev]{cleveref}
\newcommand{\step}[1]{\par\noindent\textbf{#1.}\enspace}
\newtheorem{theorem}{Theorem}
\newaliascnt{lemma}{theorem}
\newtheorem{lemma}[lemma]{Lemma}
\aliascntresetthe{lemma}
\newaliascnt{corollary}{theorem}
\newtheorem{corollary}[corollary]{Corollary}
\aliascntresetthe{corollary}
\newaliascnt{proposition}{theorem}
\newtheorem{proposition}[proposition]{Proposition}
\aliascntresetthe{proposition}
\theoremstyle{definition}
\newaliascnt{definition}{theorem}

\aliascntresetthe{definition}
\newaliascnt{remark}{theorem}

\aliascntresetthe{remark}
\newcommand{\E}{\mathbb E}
\newcommand{\R}{\mathbb R}

\newcommand{\Prob}{\mathbb P}
\newcommand{\one}{\mathbf 1}
\newcommand{\D}{\mathrm d}

\newcommand{\Law}{\mathcal L}
\newcommand{\G}{\mathcal N}
\newcommand{\Lip}{\operatorname{Lip}}
\newcommand{\Var}{\operatorname{Var}}
\newcommand{\dist}{\operatorname{dist}}
\newcommand{\CP}{C_{\mathrm P}}
\newcommand{\KL}{\operatorname{KL}}
\newcommand{\clip}{\operatorname{clip}}

\newcommand{\ip}[2]{\langle #1,#2\rangle}
\newcommand{\norm}[1]{\lVert #1\rVert}
\newcommand{\abs}[1]{\lvert #1\rvert}

\newcommand{\T}{\mathcal T}
\newcommand{\phibar}{\overline\Phi}

\newcommand{\e}{\mathrm e}

\newcommand{\pool}{\mathsf P}

\newcommand{\calW}{\mathcal W}
\newcommand{\PL}{\mathsf P_\lambda}

\newcommand{\gr}{\nabla}
\allowdisplaybreaks[1]

\hypersetup{pdfsubject={Dimension-free bounds for sampling Gaussian tilts from scalar function values}}


\icmltitlerunning{The Dimension-Free Query Complexity of Exact Gaussian Tilting}
\begin{document}
\twocolumn[
\icmltitle{The Dimension-Free Query Complexity of Exact Gaussian Tilting}
\begin{icmlauthorlist}
\icmlauthor{Roi Vence-Nogueira}{rvn}
\icmlcorrespondingauthor{Roi Vence-Nogueira}{roivence25@stu.pku.edu.cn}
\end{icmlauthorlist}
\icmlaffiliation{rvn}{School of Mathematical Sciences, Peking University, Beijing, China}
\icmlkeywords{exact sampling, Gaussian measures, proximal sampling, oracle complexity}
\vskip 0.3in
]
\printAffiliationsAndNotice{}
\begin{abstract}
How much more expensive is exact sampling than
sampling with total variation error $0.99$? Can we sample from Gaussian tilted measures at the same cost no matter the dimension?

We prove that drawing an exact sample from the measure proportional to $\e^f\D\gamma_d$, given only scalar evaluations of $f$, has optimal dimension-free expected query complexity $\Theta(L\e^{L^2/8})$ as $L\to\infty$, requiring only that $f$ be $L$-Lipschitz. The same order holds for every fixed total variation error below one. Thus, exact and approximate sampling cost the same up to constant factors, even for arbitrary adaptive algorithms.

At $L=1$, we give an exact sampler using fewer than $164$ evaluations in expectation, in every dimension, without convexity or differentiability. This gives an exact restricted Gaussian oracle whose step size is independent of both dimension and target accuracy. We also establish the optimal deterministic query budget $\Theta(\log(1/\varepsilon))$ at this scale, with a matching lower bound even for smooth, strongly log-concave targets. \footnote{All results are formally verified in Lean. See \href{https://github.com/RoidaVinci/exactgaussiantilt} {\nolinkurl{github.com/RoidaVinci/exactgaussiantilt}}.}
\end{abstract}

\section{Introduction}

We study the query complexity of sampling from a
distribution obtained by reweighting a Gaussian
measure on $\R^d$ by $\e^f$, given only pointwise
access to $f$. This model covers Bayesian posteriors
with Gaussian priors, the restricted Gaussian oracle
used in proximal sampling, and reward-guided
generation with Gaussian-driven generative models,
including diffusion models. In the latter case,
$f$ is the composition of the reward function with
the generator. We just assume that $f$ is
$L$-Lipschitz, whereas the dimension $d$ is arbitrary,
and $f$ doesn't need to be concave or bounded.

Our main question is whether we can sample exactly
using a dimension-free number of evaluations of $f$,
and whether this cost can be reduced if one settles
for an approximate sample. Because Gaussian concentration
controls the fluctuations of an $L$-Lipschitz function
independently of the dimension, dimension-free
complexity is a natural expectation, but turning this
insight into an exact sampler is not straightforward.

We show that exact sampling can be achieved with
dimension-free expected query complexity, and that
its optimal dependence on $L$ is
\[
 \Theta\!\left(L\e^{L^2/8}\right)
 \qquad (L\to\infty).
\]
Moreover, relaxing exactness to any fixed total
variation error below one, even one as large as
$0.99$, saves at most a constant factor. This lower
bound applies to any adaptive algorithm that may
query $f$ at any point and output any point in
$\R^d$. The bottleneck to achieving this is finding
where the tilted measure concentrates, as a region
of exponentially small Gaussian measure can still
carry nearly all the target probability, and locating
such a region requires, in the worst case, the same
number of queries as exact sampling up to constant
factors.

\subsection{Model and main results}
For the standard Gaussian law $\gamma$ on $\R^d$, write
\[
 Z_f=\int \e^f\,\D\gamma,\qquad
 \pi_f(\D x)=Z_f^{-1}\e^{f(x)}\gamma(\D x).
\]
We assume only that $f$ is $L$-Lipschitz in Euclidean distance, so $Z_f$ is finite. The algorithm knows $d,L$ and may request the exact scalar value $f(x)$ at any point $x$ chosen using earlier replies. It must make measurable decisions and stop almost surely. One \emph{value query} returns one scalar $f(x)$. We count every evaluation, including those on rejected trials. Randomness and internal computation are free. Our samplers use exact real arithmetic unless we specify a precision limit.

Let $N$ count the queries. For $1\le r<\infty$, define
\[
 C_{\varepsilon,r}(L)=
 \sup_{d\ge1}\inf_{\mathcal A}\sup_{\Lip(f)\le L}
                  (\E_f N^r)^{1/r},
\]
where the infimum runs over algorithms $\mathcal A$ whose output law is within $\varepsilon$ of $\pi_f$ in total variation (TV) for every admissible $f$. We take TV to be the supremum of the probability difference over events. Write $C_\varepsilon=C_{\varepsilon,1}$ and set
\[
             \T(B)=(1+\sqrt B)\exp(B/8).
\]
We use the squared Lipschitz bound $B=L^2$ because these bounds add along the Gaussian paths in our construction.

\begin{theorem}[Sharp query order]\label{thm:main}
Fix $0\le\varepsilon<1$ and $1\le r<\infty$. For sufficiently large $L$,
\[
 c_\varepsilon\T(L^2)\le C_\varepsilon(L)
 \le C_{0,r}(L)\le C_r\T(L^2).
\]
The upper bound holds for all $L\ge0$.
\end{theorem}

In particular $L^{-2}\log C_0(L)\to 1/8$. For every fixed $0\le\varepsilon<1$ we have $C_0(L)=\Theta_\varepsilon(C_\varepsilon(L))$. In the hardest examples, finding a region that carries enough probability mass already costs as much, up to a constant factor, as exact sampling in the worst case. We can control any fixed moment by choosing the sampler to suit $r$.

The exponent also determines which polynomial budgets suffice. Let $C_\varepsilon^{(d)}$ denote the cost with the dimension fixed at $d$. For fixed $c>0$ and $L_d=\sqrt{c\log d}$, \cref{sec:lower} gives
\[
 C_\varepsilon^{(d)}(L_d)
 \asymp_{\varepsilon,c} \sqrt{\log d}\,d^{c/8}
 \qquad(d\to\infty).
\]
A linear expected query budget suffices for $c<8$. At $c=8$ the factor $\sqrt{\log d}$ already rules it out.

\begin{theorem}[Explicit unit-scale cost]\label{thm:explicit}
For $L=1$ there is an exact sampler satisfying
\[
          \sup_{d,f}\E_f N<164,\qquad
          \sup_{d,f}\E_f N^2<\infty.
\]
Its finite-difference probes use Gaussian perturbations at scale proportional to $d^{-1/2}$ even at the finest levels.
\end{theorem}

The same guarantee holds in every dimension, without convexity or gradients. Generating a vector and evaluating $f$ can still take time that grows with $d$. The mean query count also tells us little about the cost of a single expensive draw.

\begin{theorem}[Exponential work tail]\label{th:budget}
For $K_L=\exp(C(1+L^2))$ there is a single exact sampler with
\[
            \sup_{d,f}\E_f \exp(N/K_L)\le2.
\]
At $L=1$ the smallest deterministic cap giving TV error $\varepsilon$ in all dimensions is $\Theta(\log(1/\varepsilon))$ as $\varepsilon\downarrow0$.
\end{theorem}

A third sampler gives this tail bound. The lower bound on the cap holds even for smooth bounded perturbations with Hessian norm at most $1/2$, in dimension linear in the query budget. \Cref{sec:joint} treats growing $L$ and $\log(1/\varepsilon)$ together.

The samplers share a starting point. Weight two independent Gaussian points $x,y$ by $\exp(f(x)-f(y))$. Any additive offset cancels, and after normalization the first point has law $\pi_f$. To handle the unbounded weight we correct estimates along a path (\cref{sec:idea}), pool several choices of $y$ (\cref{sec:pool}), or search over smoothing scales (\cref{sec:hardcap}).

\subsection{Restricted Gaussian oracles and related work}\label{sec:related}
A restricted Gaussian oracle (RGO) draws from the law
\[
   q_{y,\eta}(\D x)\ \propto\
   \exp\!\left(-V(x)-\frac{\norm{x-y}^2}{2\eta}\right)\D x .
\]
\citet[Definition~1]{lst} introduced this oracle for convex $V$ in structured sampling. We ask how many evaluations of $V$ it takes to implement one call when $V$ is $G$-Lipschitz and may be nonconvex.

The substitution $x=y+\sqrt\eta\,u$ gives $f(u)=-V(y+\sqrt\eta\,u)$ with $L=G\sqrt\eta$. This bijection preserves TV and the query count in both directions. By \cref{thm:main}, the worst-case expected cost is
\[
       \Theta_\varepsilon\big((1+G\sqrt\eta)\e^{\eta G^2/8}\big)
        \qquad (\eta G^2\to\infty)
\]
for exact sampling and for every fixed TV tolerance $\varepsilon<1$.

\begin{table*}[t]
\caption{Cost of one restricted Gaussian draw. Write $B=\eta G^2$ and $a=\log(1/\delta)$ for TV tolerance $0<\delta<1/2$. The scale conditions suffice for the costs shown. Proposal counts exclude the cost of computing the center. The last two rows assume only that $V$ is Lipschitz.}\label{tab:rgo}
\centering\small
\setlength{\tabcolsep}{4pt}
\renewcommand{\arraystretch}{1.08}
\begin{tabular}{@{}p{.244\linewidth}p{.306\linewidth}p{.115\linewidth}p{.278\linewidth}@{}}
\toprule
Source & Assumptions and access & Accuracy & Scale and work per draw \\
\midrule
\citet[\S4.2]{ccsw} & $\beta$-smooth, values and an exact proximal point & Exact & $\eta\beta d\lesssim1$, $O(1)$ expected proposals \\
\citet[Prop.~5.4]{lcprox} & Convex Lipschitz, values and subgradients & Exact & $Bd\lesssim1$, $O(1)$ expected proposals \\
\citet[Lemma~24]{gll} & Convex Lipschitz components, values and base samples & TV $\le\delta$ & $Ba\lesssim1$, $O(1)$ expected component evaluations \\
\citet[Thm.~6]{fyc} & Semismooth, values and a stationary point with subgradient & TV $\le\delta$ & $Ba\lesssim1$ at $\alpha=0$, $O(1)$ expected values after setup \\
\citet[Thm.~3.3]{ccdrstoch} & Differentiable Lipschitz, noiseless value queries & TV $\le\delta$ & $Ba\lesssim1$, $O(1)$ expected values \\
\citet[Cor.~5.11]{liuchewi} & $C^1$ Lipschitz, values and gradient, no composite term & TV $\le\delta$ & $Ba^3\lesssim1$, $O(a)$ Metropolis steps (fixed budget) \\
\midrule
\Cref{thm:main} & Lipschitz, values only & Exact & All $B$, each fixed $1\le r<\infty$,\newline $\|N\|_r\le C_r(1+\sqrt B)\e^{B/8}$ \\
\Cref{th:budget} & Lipschitz, values only & TV $\le\delta$ & $B=1$, optimal deterministic cap $\Theta(a)$ as $\delta\downarrow0$ \\
\bottomrule
\end{tabular}
\end{table*}

\step{One conditional draw}
\Cref{tab:rgo} compares implementations of one call. The exact rejection samplers of \citet{ccsw} and \citet{lcprox} use a proximal point and cutting planes, respectively. Both obtain constant expected proposal counts at dimension-dependent scales.

\citet{gll} obtain approximate draws from a random series of component differences and a regularized base sampler. \citet[Algorithm~2]{fyc} compare values at two Gaussian points after subtracting a linear term. They center at a stationary point of the regularized potential and treat approximate centering in Appendix~D. For an $\alpha$-Hölder subgradient with constant $H_\alpha$ they assume
\[
 \eta H_\alpha^{2/(1+\alpha)}
 d^{\alpha/(1+\alpha)}\log(1/\delta)\lesssim1 .
\]
At $\alpha=0$, take $H_0=2G$. The scale is dimension-free and shrinks as $\delta\downarrow0$. This is a sufficient condition for their algorithm. It gives no lower bound on the cost of a draw at fixed $\eta$.
\subsection{Application to proximal sampling: removing the explicit dimension factor}\label{sec:proxapplication}

Previous exact implementations in Table~1 use
dimension-dependent step sizes, while dimension-free
implementations shrink the step size with the target
error. \Cref{thm:explicit} removes both restrictions.
For every $G$-Lipschitz potential, we implement the
proximal transition exactly at $\eta=G^{-2}$ using
fewer than $164$ expected value queries, without
convexity, gradients or proximal points.

For convex potentials, combining this result with
\citet[Theorem~2]{ccsw} gives KL error $\varepsilon$
in
\[
 O\!\left(
  1+\frac{G^2W_2^2(\rho_0,\pi)}{\varepsilon}
 \right)
\]
expected value queries, removing the explicit factor
of $d$ from \citet[Corollary~8]{ccsw}.
The per-transition cost is dimension-free.
The relaxation time, however, is
$\Theta(G^2/\alpha)$ and at least $d+1$, where
$\alpha>0$ is the Poincar\'e gap of $\pi$.
See \Cref{app:proximal} for proofs and
R\'enyi guarantees.
\step{From local accuracy to exactness}
\citet[\S3]{ccdr} use Gaussian rotations and gradients. Their Theorem~3.1 is exact for the law defined by a bounded estimator. Clipping the estimator changes its mean in general, and Theorem~3.3 bounds the resulting $\chi^2$ error. Their stochastic extension allows value queries \citep{ccdrstoch}. For noiseless values one can center at $y$ since $\|\nabla V(y)\|\le G$.

Our value differences telescope at a common smoothing scale. Rejection corrects for every outcome of the preliminary estimates (\cref{sec:idea}). To obtain the sharp rate we apply a proximal kernel \citep{ccsw} to a mixture of the Gaussian and its tilt and track the weights in a transport bound \citep{cm}.

\step{Other sampling models}
On the unit ball, bounded oscillation gives exact rejection with $O(\e^{2L})$ expected value queries for an $L$-Lipschitz log weight \citep[Theorem~1]{talwar}. Gaussian log weights can have unbounded range. Selection from a fixed batch \citep{block} imposes the domination constraint described above. Our lower bound allows adaptive queries and any output point.

For Gaussian-driven generators the result also applies to reward tilts when the composition of generator and reward has a known Lipschitz bound (\cref{sec:precision}).

\section{Why the exponent is one eighth}\label{sec:why}
The factor $\e^{L^2/8}$ appears twice, for seemingly different reasons. In the lower bound, a query must find a region roughly $L/2$ standard deviations away in an unknown direction. In the upper bound, the cost of moving mass from the Gaussian to its tilt peaks near the midpoint of a path of length $L$.

\subsection{Finding a hidden cap}
For a unit vector $v$ and $R_d=\sqrt d+d^{1/4}$, set
\[
 f_v(x)=L\min\{(\ip v x-h)_+,(R_d-\norm x)_+\}.
\]
The radial cutoff prevents a query of arbitrarily large norm from testing many directions simultaneously. For $v$ uniform on the sphere, any fixed query lands in the cap $\{f_v>0\}$ with probability at most $\phibar(h)+o_d(1)$, where $\Phi$ is the standard normal distribution function and $\phibar=1-\Phi$.

Run the algorithm twice with the same random bits, once on the zero function and once on $f_v$. The replies agree until the first hit. Counting the output on zero as one more chance to hit the cap, we bound the probability of returning a point there by
\[
               (1+\E_0 N)(\phibar(h)+o_d(1)).
\]
The argument allows the algorithm to choose when to stop.

Under the target law, the probability of the cap tends to
\[
 \frac{\e^{L^2/2-Lh}\Phi(L-h)}
      {\Phi(h)+\e^{L^2/2-Lh}\Phi(L-h)}
\]
by completing the square along $v$. At $h=L/2$ the limit is $1/2$. At $h=L/2+c/L$ it approaches $1/(1+\e^c)$ as $L$ grows. For any fixed $\varepsilon<1$, choose $c$ so the limiting mass exceeds $\varepsilon$. Mills' ratio then gives the lower bound in \cref{prop:lower}. Comparing the chance of missing the cap on every query with that for independent projections improves the constant (\cref{cor:constant}).

\subsection{Transport for a mixture}
To see how the same exponent arises in the sampler, write $u=f-\log Z_f$. We will estimate $\log Z_f$ by varying the offset $a$ in the unnormalized mixture
\[
       \nu_b=\gamma+\e^b\pi_f,\qquad b=\log Z_f-a.
\]
Its density relative to $\gamma$ is $1+\e^{f-a}$, which we can evaluate for any guess $a$. The next estimate tracks the cost of a poor guess.

\begin{proposition}[Mixture estimate]\label{prop:maintransport}
For $L\ge1$ there exists a coupling $X\sim\gamma,Y\sim\pi_f$ such that for $b\ge0$,
\begin{align*}
 \E(g(Y)-g(X))^2&\le D_b\int \|\nabla g\|^2\,\D\nu_b,\\
 D_b&\le C\frac{\e^{L^2/8}}{L}
       \left(\e^{-b/4}+\e^{-L^2/128}\right)
\end{align*}
for smooth bounded $g$ with bounded gradient. In particular the Poincar\'e constant of the equal mixture is $O(\e^{L^2/8}/L)$.
\end{proposition}

The factor $1/L$ comes from integrating in two different orders. Couple the coordinates successively by conditional quantiles and put $Z_t=(1-t)X+tY$. Write $r=\|Y-X\|$, $s=t(1-t)$ and $h_t=\D\Law(Z_t)/\D\gamma$. Applying the arithmetic--geometric mean inequality to the diagonal derivatives of the triangular map gives
\[
       h_t(Z_t)\le \exp\{t u(Y)-s r^2/2\}.
\]
Set $A_t=r^2h_t(Z_t)/(1+\e^{u(Z_t)+b})$. The Lipschitz bound and completion of the square give
\[
 A_t\le r^2 \exp\left\{\tfrac s2
            (L^2-(r-L)^2)-tb\right\}.
\]
The exponential factor peaks at $\e^{L^2/8}$ when $b=0$, $r=L$ and $t=1/2$. Maximizing over paths first leaves a peak of width $1/L$ in $t$. Fixing the path first yields a narrower peak. On $1/4\le t\le3/4$, we can retain an extra factor from the Lipschitz bound,
\[
        \exp\{-|L(1-t)r-u(Y)-b|/4\},
\]
which restricts the effective width to order $1/(Lr)$. Weighted Cauchy--Schwarz along each path, followed by a change of variables, allows us to take $D_b$ equal to
\[
 \left(\operatorname*{ess\,sup}_{X}\int_0^1\sqrt{A_t}\,\D t\right)
 \left(\int_0^1\operatorname*{ess\,sup}_{X}\sqrt{A_t}\,\D t\right).
\]
Near $r=L$, each integrand carries a factor $r$. The two widths together leave the factor $1/L$ in the proposition. \Cref{thm:transport} treats the ends of the interval and measurable perturbations. For $f(x)=Lx$ on the line, the equal mixture consists of two Gaussians a distance $L$ apart. A test function that changes only within $1/L$ of their midpoint gives a matching Poincar\'e lower bound.

\subsection{A normalizer estimate at sharp cost}
Set $\eta=L^{-2}$ and start a proximal chain at $\gamma$, with the normalized mixture as its stationary law. From $X$, observe $Y=X+\sqrt\eta\,G$ for an independent standard Gaussian $G$ and update to
\[
       X'=\frac{Y}{1+\eta}+\sqrt{\frac{\eta}{1+\eta}}\,W .
\]
Given $Y$, the density of $W$ relative to $\gamma$ is proportional to $1+\exp(f(X')-a)$. Its logarithm is 1-Lipschitz in $W$, so an exact sampler at unit scale suffices for every step.

In equilibrium the probability of a tilted label is $p=(1+\e^{-b})^{-1}$. At state $X$ we can draw this label with conditional probability $(1+\e^{a-f(X)})^{-1}$. Let $p_n$ be the probability of a tilted label after $n$ steps from $\gamma$. The energy estimate in \cref{sec:pilot} yields
\[
  p_n\le\e^b,\qquad
  0\le p-p_n\le p\sqrt{D_b/(\eta n)}\quad(b\ge0).
\]
A single label is informative when the offset is far from $\log Z_f$. Start with a bracket of width $O(L^2)$ and test its midpoint. Keep the lower or upper three quarters according to the label. The overlap protects us when the midpoint is already close. At width $w$ we need just $\lceil\T(L^2)\e^{-w/5000}\rceil$ steps. The decay in $D_b$ makes the error probabilities summable across the coarse scales. The chain lengths add up to $O(\T(L^2))$, saving a factor of $\log L$.

Once the bracket has constant width, the mixture density is comparable to that of the equal mixture. The spectral gap bound and independent label draws then yield an estimate of $\log Z_f$ with additive error $\tau$ and failure probability $\alpha$ at cost
\[
       O_r\big(\T(L^2)\tau^{-2}
                    \log(2/\tau)\log(1/\alpha)\big)
\]
in $L^r$ norm (\cref{prop:pilot}). We use this estimate to propose a draw. The next step explains how to correct it when the estimate fails.

\section{From estimates to an exact sample}\label{sec:idea}
Simply substituting an estimate for a normalizing constant can bias a sample, however rarely the estimate fails. We keep the random choices behind the estimate and use them in a second sampling operation. The argument applies to any reference law for which we can perform the two operations below.

\subsection{A rejection rule on auxiliary records}
Let $z$ have law $P$. We want to weight it by a computable function $T(z)>0$. Given $z$, a forward operation draws an auxiliary record $u$ with law $F_z$ and returns a positive score $S(z,u)$. We also need a reverse operation that draws the state and record together with subprobability law
\begin{equation}\label{eq:introrev}
         K^{-1} S(z,u)\,P(\D z) F_z(\D u)
\end{equation}
for a known $K$. The missing mass is the probability of failure. For example, draw $M$ exchangeable candidate--weight pairs with positive weights $A_i$. Choose a pair in proportion to its weight and swap it with the first. In the new order the likelihood ratio is $M A_1/\sum_i A_i$. This identity holds even when the weights are themselves estimates.

Suppose $\E[\log S\mid z]\ge\log T(z)$. For independent records at $z$, the variables $Y_i=(1+\log(S_i/T))_+$ have mean at least one. For a block of size $n_j=2^j$, set $b_j=1-2^{-1-j/4}$ and form
\[
 g_j=\min(1,\overline Y/b_j),\qquad G_0=I_0=g_0 .
\]
For $j>0$, average the two values of $G_{j-1}$ on the half blocks to get $D_j$. Add only the increase $I_j=(g_j-D_j)_+$, giving $G_j=D_j+I_j$. By the law of large numbers $g_j\to1$. Since $g_j\le G_j\le1$, telescoping now gives
\[
              \sum_{j\ge0}\E[I_j\mid z]=1.
\]

We can propose a block at density $\bar S/K$ by putting one reverse record in a uniformly chosen slot and drawing the rest forward. For $j>0$, an increment can be positive only if the two half averages of $Y$ differ by more than $2(b_j-b_{j-1})$. Pair corresponding slots across the two halves. Given the unordered pairs, either orientation is equally likely because $\bar S$ is symmetric. By changing the odds of a swap we can favor large differences without another query.

\begin{algorithm}[t]
\caption{One trial for the weight $T$}\label{alg:alloc}
\begin{algorithmic}[1]
\STATE Choose level $j$ with probabilities $W_j/\sum_l W_l$.
\STATE Run the reverse trial \eqref{eq:introrev}. Reject on failure.
\STATE Put its record in one of $2^j$ slots uniformly.
\STATE Fill all other slots independently from $F_z$.
\STATE Resample the pair orientations at density $\rho_j$ relative to fair swaps. Use $\rho_0=1$.
\STATE Compute $I_j$ on the resulting block.
\STATE Return $z$ with probability $T I_j/(W_j\bar S\rho_j)$. Otherwise reject.
\end{algorithmic}
\end{algorithm}

In \cref{lem:alloc} we weight each orientation by an even power of the difference between the two means plus a positive regularizer. A moment bound for random signs gives computable weights $W_j$ such that
\[
      T I_j\le W_j\bar S\rho_j,\qquad
      \sum_j 2^{jr}W_j<\infty.
\]
Thus \cref{alg:alloc} accepts with measure $TP/(K\sum_j W_j)$. The pointwise ratio $T/S$ can be unbounded. What matters is the lower bound on the conditional mean of $\log S$ and the ability to sample the joint law in \eqref{eq:introrev}. \Cref{lem:alloc} controls the cost of filling the block, taking account of the bias in the common state.

\subsection{The unit-scale operation}
The recursion needs a sampler at unit scale to get started. We also use it to correct unusually large increments. Here the log weight is $F(u)=\log\int\e^{l(u,v)}\D\gamma(v)$ with $\Lip_u(l)\le\delta\le1$. We can evaluate $l$ and draw $v$ from the Gaussian tilted by $l(u,\cdot)$, even though we cannot evaluate the integral. The record in \cref{lem:coarse} satisfies
\begin{equation}\label{eq:introstar}
 \E[\log S_*\mid u]\ge
       \frac{F(u)-\log Z_F}{\delta}-C_*,
 \qquad \|S_*\|_{9/4}\le C_* .
\end{equation}
The reverse mass and the number of latent draws are bounded. When we can evaluate the potential directly, we dispense with the latent variable.

Rotate two independent standard Gaussians as a pair. At any fixed angle, their position and velocity are independent standard Gaussians. Write the velocity as a signed, normalized sum of Gaussian columns. Evaluate symmetric differences along the columns and favor signs that give larger differences. In reverse, we draw the columns before we choose their signs. Going forward, we know the velocity and use a projection to draw the columns conditionally. The likelihood is a product of ratios of biased to fair sign probabilities.

For a nonsmooth function, the important choice is to keep the Gaussian smoothing variance fixed as we halve the angular interval. Mean differences then telescope at shared endpoints, so the slopes form a martingale under random halving. A large observed slope calls for more columns on a finer interval. Refinement also moves the anchor of the latent law. We correct for this move with a second draw and an exchange test \citep{exchange}. \Cref{sec:coarse} specifies the intervals, stopping test and likelihood. To start the recursion we apply this construction to $f$ and $-f$ on independent points. The weight $\exp(f(x)-f(y))$ then has integral at least one.

\subsection{Breaking a large tilt into small steps}
For $B=L^2>1$, we spread the tilt over a Gaussian path. Use $f$ for either sign of the potential, take $V\sim\gamma$ and set
\[
 F_s(x)=\log \E\exp f(x+\sqrt{1-s/B}\,V),
 \quad 0\le s\le B.
\]
From position $x$ at time $s$, the ordinary path adds $\sqrt{h/B}\,w$ with $w\sim\gamma$. Under the tilt, the log likelihood ratio for this step is
\[
        g(w)=F_{s+h}(x+\sqrt{h/B}\,w)-F_s(x).
\]
In particular $\E\e^g=1$ and $\Lip(g)\le\sqrt h$. Along a path ending at $X$, the log likelihood ratios telescope to $f(X)-\log Z_f$. Given $X$, both paths have the same Gaussian bridge.

Split unit block $k$ into $n=N_0(k+1)^2$ steps of length $1/n$ for a large fixed $N_0$. Reserve a final step of length at most one for the local construction. On a short step put $\delta=n^{-1/2}$. Run the pilot twice at each of $M=n^2$ independent candidates to estimate the difference $g$. We ask for accuracy $1/n^2$ and failure probability at most $\e^{-n^2}$ per candidate. With $A_i=\exp(\clip_{[-1,1]}\widehat g_i)$, set
\[
 R=\frac{M A_1}{\sum_i A_i},\qquad
 S=R+\e^{-1/(2\delta)} I S_* ,
\]
where $I$ indicates that $\widehat g_1$ exceeds a fresh uniform threshold in $[0.49,0.51]$. The first term selects a candidate in proportion to $A_i$. The second uses the local record $S_*$ for the first log integral in $g$ and checks the same threshold. It needs an exact latent draw with squared Lipschitz bound $B-s-h$. Both terms are densities relative to the same forward law.

To see why errors stay small along the path, fix any prefix. \Cref{lem:step} gives
\begin{align*}
       \E[\log S\mid w]&\ge g(w)-C/n^2,\\
       \E[\e^{-g}S^2]&\le 1+C/n^2 .
\end{align*}
For moderate $g$, Jensen's inequality on the candidate average gives the first bound. For $g>1$, the factor $1/\delta$ in \eqref{eq:introstar} offsets the small coefficient of the local proposal. Measuring the second moment relative to the tilted increment law lets us multiply the bounds over many steps.

Let $S_f$ be the product of the step scores. Each block contributes $n_k$ errors of order $1/n_k^2$, and $\sum_k n_k/n_k^2$ converges. The product of reverse masses is bounded as well. Writing $w_f=\e^f/Z_f$, we get
\begin{align*}
 \E[\log S_f\mid X]&\ge\log w_f(X)-C,\\
 \E[S_f^2/w_f(X)]&\le C.
\end{align*}
We can compute the score from the path even though we do not know $w_f$.

\subsection{The last unknown constant}
On an independent pair $x,y$, the two path scores still leave us with $C(1)=\log Z_f+\log Z_{-f}$. Define $C(\beta)$ in the same way for $\beta f$. Lower $\beta^2 B$ from $B$ to zero in steps of at most one. Gaussian concentration puts the corresponding decrements $c_k$ of $C$ in $[0,1]$. For each $k$ draw $m_k=(k+1)^2$ clipped pilot estimates $a_{ki}$ with bias $O(1/m_k)$ and set $A=\sum_{k,i}a_{ki}/m_k$.

Treat the array as part of the state and use the computable weight
\[
                    T=\exp(f(x)-f(y)-A).
\]
Since $A$ is independent of the pair, the first marginal remains correct. Also $\E A=C(1)+O(1)$, so $\E T$ is bounded away from zero. For each entry draw an independent partner $a'_{ki}$ and bias their order with exponential weights of arguments $\pm(a'_{ki}-a_{ki})/m_k$. The inequality $\log\cosh t\le t^2/2$ gives a score $S_A$ whose conditional mean logarithm is at least $C(1)-A-O(1)$. A constant multiple of $S_f S_{-f} S_A$ now meets the condition for \cref{alg:alloc}. The calculation averages over all pilot outcomes, including failures.

\subsection{Why the recursion closes}
The nonrecursive work in block $k$ costs a polynomial in $n_k$ times $\T(B-k)$. Since $\T(B-k)/\T(B)\le\e^{-k/8}$, the total is $O_r(\T(B))$ with a constant that can depend on $N_0$. We recurse only on the local branch or when the pilot triggers a correction. The latter event has probability $O(\e^{-cn_k})$ under the relevant forward and reverse laws. The weighted second moment transfers the conditional cost bound from the tilted path to the proposal. The coefficient of the inductive cost bound is then at most
\[
         C_r\sum_{k\ge0} n_k\exp(-c_r\sqrt{n_k}).
\]
Here $C_r,c_r$ are independent of $N_0$, so we can choose $N_0$ large enough to bring the coefficient below $1/2$. Each call reduces the squared budget by at least $1/N_0$. The moment induction in \cref{sec:assembly} completes the upper bound in \cref{thm:main}.

\section{The unit Lipschitz bound}\label{sec:practical}
The proof of \cref{thm:explicit} is independent of the large-$L$ recursion. Its two main ingredients are exchangeability of the Gaussian proposals and a change of measure for the part of the likelihood above a truncation threshold.

\subsection{Exchangeability and truncation}
In the notation of \cref{sec:pool}, let $B$ denote the number of auxiliary points. For independent standard Gaussian vectors $x,y_1,\ldots,y_B$, define
\[
 H=f(x)-\log\left(\frac1B\sum_{i=1}^B \e^{f(y_i)}\right).
\]
Since the denominator is independent of $x$, reweighting by $\e^H$ and normalizing gives first marginal $\pi_f$. Exchangeability permits each point in the collection to serve as the distinguished point $x$.

Let $p_i$ be the fraction of the total exponential weight assigned to point $i$. The corresponding likelihood is $t_i=Bp_i/(1-p_i)$. For the cutoff $C$ in \cref{sec:pool}, the truncated likelihoods satisfy
\[
              \sum_i\min(t_i,C)\le C+B^2/C .
\]
Indeed, if every $p_i\le1/2$, the sum is at most $2B$. Otherwise, for the unique $i$ with $p_i>1/2$, the remaining terms sum to at most $B^2/t_i$. Thus a single envelope suffices for all the truncated likelihoods, and at most one index contributes to the residual $(\e^H-C)_+$.

\subsection{The residual measure}
The reverse proposal for the residual uses a Gaussian rotation between a uniformly chosen auxiliary point and the distinguished point. Representing the velocity as a signed sum of Gaussian columns with balanced signs cancels the common offset. This reduces the cost to one evaluation per column. Conditional on the columns, the normalizing constant of the tilted sign law is an elementary symmetric polynomial computable in $O(m^2)$ arithmetic operations for $m$ columns.

Two successive rejection tests depend only on the distinguished record and its partner. \Cref{lem:filters} proves that applying these tests before generating the remaining records preserves the accepted measure. Bounding their joint survival probability requires control of the biased sign law. A pointwise likelihood estimate would introduce an exponential dependence on the number of columns.

\Cref{thm:comparison} gives a convex order comparison with linear Gaussian columns. The argument combines the FKG inequality on ordered subsets with a one-dimensional contraction estimate that retains the dependence on the rotation angle. The resulting bounds on the expected query count include all rejected trials. The parameter choices, summation of the cost bounds and interval enclosures for \cref{thm:explicit} appear in \cref{sec:pool,sec:ucost,sec:thin,sec:fastcost}.

\section{Deterministic query budgets}\label{sec:hardcap}
At fixed $L$, a bounded second moment gives a simple stopping rule. After $n$ calls, return a fallback point if the sampler has yet to finish. Coupling with the uninterrupted run bounds the TV error by $\Prob(N>n)\le \E N^2/n^2$. Thus $O(\varepsilon^{-1/2})$ calls suffice. To reduce this to a logarithmic budget, we change how the sampler finds an informative comparison. \Cref{sec:maxtime,sec:search,sec:coin,sec:reciprocal,sec:final} give the proofs.

\subsection{Searching over smoothing scales}
For $L=1$ and a Gaussian pair $(x,y)$, write $H=f(x)-f(y)$. On the region where $H$ exceeds a fixed threshold, the construction in \cref{sec:search} compares the Gaussian smoothings of $f$ at $x$ and $y$. Their difference interpolates between zero and $H$ and need not be monotone. The search locates adjacent scales at which the estimated difference crosses a prescribed threshold. At fine scales, the standard deviation of each estimate decays faster than the separation between consecutive thresholds.

Correlated Gaussian projections represent the endpoint estimates on a refined interval. The difference between the estimates induces a bias in the ranking of the signed columns. In the reverse procedure this ranking determines the distribution of the signs. The resulting likelihood gain is exponential in the number of columns and accounts for both the weight $\e^H$ and the probability of selecting the search indices.

On this range of $H$, the reverse proposal has density $\e^H q(x,y)$ relative to the Gaussian pair. We do not know the probability $q$ that a fresh forward search passes the ranking test. We do know that if $p_j$ is the probability of failure at doubling stage $j$, then
\[
 q=1-\sum_{j\ge0}p_j,\qquad
 p_j\le\exp\{-c H(j+1)^6\}.
\]
Testing for failure at stage $j$ takes $O(H+j+1)$ calls, even on inputs where the full search would run much longer.

\subsection{Correcting the unknown probability}
Write $F_j=(1-\sum_{i\le j}p_i)^{-1}$ and $F_{-1}=1$. The identity
\[
             F_j-F_{j-1}=p_j F_{j-1}F_j
\]
suggests a correction that costs extra only when the search fails. \Cref{prop:recip} constructs estimators $B_j\in[1,2]$ of $F_j$ using tests through level $j$. A Bernoulli factory ensures that a long run requires many rare failures. Run one full search. Return 1 on success and $1+B_{j-1}B_j$ on failure at $j$, using independent estimates. The result is bounded by five and has expectation $1/q$. This gives an exact rejection rule with an exponential work moment. Even on a difficult pair, the correction needs only one full search.

\subsection{Lower bound by analytic continuation}
The obstruction already appears for smooth, bounded functions. We hide a direction of unknown squared norm $p$ in a Gaussian bump and add a term depending on another coordinate. The target probability of a fixed half-space takes the form $1/2+c/Z(p)$, where the normalizer has a complex zero in the right half-plane.

Give the algorithm the exact inner product with the hidden direction at every call. Even with this extra information, rotational invariance reduces $n$ adaptive queries to the first $n$ coordinates of a uniform spherical vector. Averaged over directions, the output probability has an analytic approximation bounded by $C^n$ on a fixed complex neighborhood. Interpolating from the real interval to the zero of $Z$ forces error at least $c\e^{-Cn}$ in dimension $O(n)$. \Cref{th:hard} makes the truncation explicit.

\section{Scope and open questions}
The three constructions control different aspects of the cost. The first gives the sharp growth rate as $L$ increases, with large constants. At $L=1$ the second uses fewer than 164 queries in expectation, with no fixed bound on a single run. The third gives an exponential tail at the expense of a larger bound on the mean.

For a fixed budget, combining the mixture kernel with the third sampler at unit scale gives $O(\T(L^2)\log(2/\varepsilon))$ queries. The lower bound in \cref{th:joint} rules out simply adding the costs of large $L$ and small error. Two questions remain open. How does the optimal budget depend jointly on these parameters? What is the leading constant in the large-$L$ expected cost?

Precision raises a separate question. A grid law has TV distance one from a continuous target, so we round the target and the output in the same way. For $|f(0)|\le1$, \cref{thm:word} specifies a dyadic grid and reply format with word length logarithmic in $d$, $1+L$ and $1/\varepsilon$. Any fixed table meeting its accuracy requirement permits the sharp query order for rounded outputs. Internal words allow an extra $O_r(L^2+b)$ bits for $b$ fractional output bits. \Cref{prop:roundcost,prop:gridlower} give corresponding lower bounds for rounding and fixed input alphabets.

A fixed table defines a single perturbed potential, independently of the number of queries. If its uniform error is $\xi$, the normalized density ratio lies between $\e^{-2\xi}$ and $\e^{2\xi}$. We pay for this change of law once. Our construction tolerates $\xi\le c_r(1+d)^{-3}(1+L^2)^{-6}$ up to a constant adjustment for the query mesh. \Cref{sec:precision} treats fresh random rounding and errors in internal arithmetic separately.

\section*{Impact Statement}
This work advances the theoretical foundations of sampling, a fundamental problem underlying machine learning, Bayesian inference and scientific computing. It raises no specific ethical concerns beyond those associated with the applications of sampling algorithms.

\bibliography{references}
\bibliographystyle{icml2027}

\newpage
\appendix
\onecolumn
\section{Proof guide and perturbation model}\label{sec:proofmap}
The proof turns an estimate that may fail into a sample with the exact law. A \emph{pilot} estimates a log normalizer. We use these estimates to propose steps along a Gaussian \emph{path} ending at the candidate point. A \emph{record} keeps the auxiliary draws and the likelihood needed to correct the proposal, even when a pilot fails.

\begin{center}
\begin{tabular}{@{}p{.225\linewidth}p{.70\linewidth}@{}}
\toprule
Section & Role in the proof \\
\midrule
\Cref{sec:allocation} & An exact rejection rule from a lower bound on the conditional mean log likelihood. \\
\Cref{sec:coarse} & A construction at unit scale that also works when the potential is an unknown log integral. \\
\Cref{sec:transport,sec:pilot} & A way to estimate a log normalizer at sharp cost using only the unit-scale sampler. \\
\Cref{sec:path,sec:assembly} & A proposal built one Brownian increment at a time, with a smaller squared Lipschitz bound at each recursive call. \\
\Cref{sec:precision} & Separate bounds on oracle resolution, internal precision and output rounding. \\
\bottomrule
\end{tabular}
\end{center}
To handle rounding later, we allow a small perturbation from the start. A fixed measurable function $f$ has \emph{budget} $B$ and error $\xi$ if it lies uniformly within $\xi$ of some $\sqrt B$-Lipschitz function $f_0$. Only $f$ is available to the algorithm. Setting $\xi=0$ recovers the upper bound in \cref{thm:main}.
\begin{theorem}[Robust upper bound]\label{thm:robust}
For each fixed $r$ there are positive constants $c_r,D_r$ such that, for budget $B$ and
\begin{equation}\label{eq:tolerance}
 \xi\le c_r (1+d)^{-3}(1+B)^{-6},
\end{equation}
one can sample exactly from $\pi_f$ with $\norm{N}_{L^r}\le D_r\T(B)$.
\end{theorem}
We write $x_+=\max\{x,0\}$, use natural logarithms unless a base is shown, and fix $1\le r<\infty$ throughout the proof. Unindexed constants are independent of the dimension, the budget and any additive offset in the potential. In $\lesssim_r$ the constant may depend on $r$. Whenever we scale a rejection probability, we use a deterministic bound, either an explicit envelope or a fixed constant chosen from the inequalities in the proof.

For an $a$-Lipschitz function $h$ and $X\sim\gamma$, we will use
\begin{equation}\label{eq:gauss}
 \E\e^{s(h(X)-\E h(X))}\le\e^{s^2a^2/2},
 \qquad (\log Z_{s h})'-\E h(X)\le s a^2\quad(s\ge0).
\end{equation}
For smooth $h$, differentiate $\E[\e^{s h(X)}h(tX+\sqrt{1-t^2}Y)]$ with respect to $0<t<1$, taking $Y\sim\gamma$ independently. Gaussian integration by parts leaves $s$ times the expectation of the exponential multiplied by the inner product of the two gradients. Integrating in $t$ gives the second estimate. Integrating in $s$ and repeating the argument for $-h$ gives the first. Gaussian smoothing and dominated convergence remove the smoothness assumption. Replacing the exponential by $h(X)$ in the same interpolation and applying Cauchy--Schwarz gives the Gaussian Poincar\'e inequality.

For later use, if $Y$ lies in an interval of length $b$, the second derivative of $\log\E\e^{sY}$ is its variance under the exponential tilt, at most $b^2/4$ by centering at the interval midpoint. Integrating twice gives $\log\E\e^{s(Y-\E Y)}\le s^2b^2/8$. Multiplying these bounds for independent variables and optimizing the exponential Markov bound gives the usual Hoeffding bound for averages.

\section{A cap at the critical height}\label{sec:lower}
Write $\phi,\Phi$ for the standard normal density and distribution function and $\phibar=1-\Phi$. Integration by parts gives $u\phi(u)/(1+u^2)\le\phibar(u)\le\phi(u)/u$ for $u>0$. These bounds give both the exponential rate and the prefactor in the query lower bound.
\begin{proposition}\label{prop:lower}
For any $L,h>0$,
\[
 C_\varepsilon(L)+1\ \ge\ \frac1{\phibar(h)}
 \left(\frac{\e^{L^2/2-Lh}\Phi(L-h)}
 {\Phi(h)+\e^{L^2/2-Lh}\Phi(L-h)}-\varepsilon\right).
\]
In particular $\liminf_{L\to\infty}C_0(L)/(L\e^{L^2/8})\ge\sqrt{2\pi}/4$.
\end{proposition}
\begin{proof}
Hold $L,h$ fixed as $d$ grows. With $R_d=\sqrt d+d^{1/4}$ and a unit vector $v$, set
\[
 f_v(x)=L\min\{(\ip vx-h)_+,(R_d-\norm{x})_+\},
 \qquad A_v=\{f_v>0\}.
\]
Both terms inside the minimum are 1-Lipschitz, so the function is $L$-Lipschitz. Draw $V$ uniformly on the sphere. Any fixed query lies in $A_V$ with probability at most $q_d=\Prob(\sqrt d\,V_1>h\sqrt d/R_d)$. This tends to $\phibar(h)$ by the normalized Gaussian representation of $V$.

Run the algorithm on the zero function with the same supplied $L$. Fix its random bits and reuse them on the hidden input. The runs agree up to the first visit to $A_V$. Even if no query finds the cap, the output on zero might land there by chance. Counting it as another query and averaging over the bits gives the upper bound $q_d(1+\E_0 N)$ on the probability of a hidden output in $A_V$. Accuracy requires at least $\pi_{f_v}(A_v)-\varepsilon$, the same for every direction.

To compute the target mass, rotate $v$ to $e_1$. Under $\gamma$, the distance $R_d-\norm X$ tends to infinity in probability, while $\e^{f_v(X)}\le\e^{L(X_1-h)_+}$. Uniform integrability reduces both integrals to the one-dimensional tilt, giving the displayed fraction. The bound applies to every algorithm before we take the dimension limit.
Now set $h=L/2+c/L$. The fraction tends to $1/(1+\e^c)$, while $1/\phibar(h)\sim \sqrt{2\pi}(L/2)\e^{L^2/8+c/2}$. A fixed, sufficiently negative $c$ makes the limiting fraction larger than $\varepsilon$. At zero error, $c=0$ gives the stated constant.
\end{proof}

These inputs also give a lower bound for estimating $\log Z_f$ to any fixed positive additive error with probability at least $3/4$. The worst-case expected cost is at least $\Omega(\T(L^2))$ as $L$ grows. Choose a fixed negative $c$ so that $\log(1+\e^{-c})$ exceeds twice the error tolerance. For large enough dimension and Lipschitz bound the two success intervals are disjoint. The coupled estimates must differ with probability at least $1/2$, so the same argument applies without counting the output as a query.

\step{When the dimension and the Lipschitz bound grow together}
The dimension limit above kept $L$ fixed. To justify the polynomial threshold in the introduction, take $L=\sqrt{c\log d}$ for fixed $c>0$ and $h=L/2+b/L$, choosing $b$ so that $1/(1+\e^b)>\varepsilon$. We check both estimates in the same dimension $d$.

For $G\sim\gamma$, Gaussian Poincar\'e gives $\sqrt{d-1}\le\E\norm G\le\sqrt d$. By \eqref{eq:gauss}, the event $|\norm G-\sqrt d|>d^{1/4}/2$ has probability at most $C\e^{-\kappa\sqrt d}$ for some $\kappa>0$. Writing $V=G/\norm G$ gives
\[
 q_d\le\phibar\!\left(h\,\frac{\sqrt d-d^{1/4}/2}{R_d}\right)
             +C\e^{-\kappa\sqrt d}
      \le (1+o(1))\phibar(h).
\]
Indeed $h^2d^{-1/4}\to0$, so the change in the squared threshold is $o(1)$.

Rotate the hidden direction to $e_1$ and write $W=\exp(L(G_1-h)_+)$. The radial cutoff changes neither the weight nor the cap indicator when $\norm G\le\sqrt d+d^{1/4}/2$ and $G_1\le h+d^{1/4}/2$. The exceptional probability is again at most $C\e^{-\kappa\sqrt d}$ after adjusting constants. Since $\E W^2\le 1+\exp(2L^2-2Lh)=1+\e^{-2b}d^c$, Cauchy--Schwarz bounds the changes in both target integrals by $o(1)$. Thus the cap mass tends to $1/(1+\e^b)$. The coupling bound $q_d(1+\E_0 N)\ge\pi_{f_v}(A_v)-\varepsilon$ now gives $\E_0N\gtrsim_{\varepsilon,c}\sqrt{\log d}\,d^{c/8}$ in dimension $d$ itself. The uniform upper bound in \cref{thm:main} matches it.

\subsection{A sharper lower bound on the leading constant}

The union bound counts a run more than once if several queries land in the cap. This matters when the chance of hitting the cap is appreciable. We bound the probability of missing it altogether. The argument below treats large thresholds and allows an adaptive algorithm to stop at a random time. For a stronger finite-dimensional comparison with the regular simplex, see \citet{mulgund}.

\begin{lemma}\label{lem:orthant}
Uniformly over $n\ge1$ and centered jointly Gaussian $X_1,\ldots,X_n$ of unit variances, as $u\to\infty$,
\[
 \Prob(\max_i X_i\le u)\ \ge\ \exp[-n\phibar(u)]-o(1).
\]
\end{lemma}
\begin{proof}
Put $p=\phibar(u)$. We need only consider $np\le\log u$, since otherwise the exponential on the right is at most $1/u$. Set $t_0=1-1/u$ and $X(t)=\sqrt t X+\sqrt{1-t}G$ with $G$ an independent standard Gaussian vector. At $t_0$, conditioning on $X$ makes the exceedances independent. Write $p_i$ for their conditional probabilities. Then
\[
 \Prob(\max_i X_i(t_0)\le u)
 \ge \E\exp(-\textstyle\sum_i p_i)-\tfrac12\sum_i\E p_i^2
 \ge \e^{-np}-\tfrac n2\phibar\!\left(u\sqrt{2/(1+t_0)}\right).
\]
For the first inequality, telescope the products and use $\e^{-x}-(1-x)\le x^2/2$ for $x\in[0,1]$. For the last, draw one coordinate twice, independently conditional on the original vector. The draws have correlation $t_0$. If both exceed $u$, their average exceeds it as well. Gaussian tail bounds now give a uniform $o(1)$ error.

We next remove the independent noise. For $t_0\le t<1$ write $r_{ij}=\E X_i X_j$. By the Gaussian Fourier transform, differentiating the density in time amounts to applying $\sum_{i<j}r_{ij}\partial_i\partial_j$ to it. Integrate over the lower orthant at $u$. For each $i<j$, two integrations give $r_{ij}$ times the bivariate density at $(u,u)$ times the conditional probability that the remaining coordinates lie below $u$. For a lower bound we can discard all nonnegative correlations. For $r_{ij}=-a<0$, put $z=ta/(1-ta)$. The absolute contribution is at most
\[
 \frac{a}{2\pi\sqrt{1-t^2a^2}}\exp\!\left(-\frac{u^2}{1-ta}\right)
 \le C\e^{-u^2}z\e^{-u^2z}\le C\e^{-u^2}/u^2\le C' p^2 .
\]
We used $t\ge1/2$ for large $u$. Integrate up to $1$ and use continuity there, even if the final covariance is singular. The total loss is at most $C'(np)^2/u=o(1)$.
\end{proof}

\begin{corollary}\label{cor:constant}
For $0\le\varepsilon<1$,
\[
 \liminf_{L\to\infty}\frac{C_\varepsilon(L)}{L\e^{L^2/8}}
 \ \ge\ \sqrt{\frac{\pi}{2}}\sup_{x>0}
 \frac{1}{\sqrt x}\log\!\left(\frac{1}{\varepsilon+(1+x)^{-1}}\right).
\]
In particular at zero error the lower bound exceeds $1.0085$, already by taking $x=4$.
\end{corollary}
\begin{proof}
Fix the random bits of the run on zero in \cref{prop:lower}. Represent the hidden direction as $V=G/\norm G$ with $G\sim\gamma$ independent of these bits. If any of the $N+1$ points hits the cap, then a projection of $G$ along one of their directions exceeds $u_d=h(\sqrt d-d^{1/4})/R_d$, except on $\{\norm G<\sqrt d-d^{1/4}\}$, an event of probability $o_d(1)$. Assign arbitrary directions to points at the origin. Given the random bits, all projections are jointly Gaussian. By \cref{lem:orthant} and Jensen's inequality, the probability of no hit is at least
\[
 \exp[-(1+\E_0 N)\phibar(u_d)]-o_{u_d}(1)-o_d(1).
\]
Accuracy bounds this probability above by $1-\pi_{f_v}(A_v)+\varepsilon$. First let $d\to\infty$ for fixed $L$, then let $L\to\infty$ with $h=L/2-(\log x)/L$. We can bound the error in the lemma uniformly for $u_d\ge h/2$. In this order of limits, $\pi_{f_v}(A_v)$ tends to $x/(1+x)$ and $L\e^{L^2/8}\phibar(h)\to\sqrt{2/\pi}\sqrt x$. Taking logarithms gives the claim.
\end{proof}

\section{From a log bound to an exact rejection rule}\label{sec:allocation}
Let $P$ be the law of a state $z$. We can compute its target weight $T(z)>0$ in at most two calls and write $Z=\E_P T$. A \emph{record} consists of a draw $u$ from a kernel $F_z$ and a computable positive score $S(z,u)$. We assume the following two operations are available.
\begin{enumerate}
\item Given $z$, the forward operation generates $u\sim F_z$.
\item A reverse trial produces $(z,u)$ with subprobability law
\begin{equation}\label{eq:reverse}
 K^{-1}S(z,u)P(\D z)F_z(\D u)
\end{equation}
for a known $K\ge1$. The trial fails with the remaining probability.
\end{enumerate}
The reverse operation must produce $z$ as well as the record. It may use extra random variables, which we integrate out in \eqref{eq:reverse}. Throughout, a score means a likelihood weight.

\begin{lemma}[Allocation]\label{lem:alloc}
Suppose $\E[\log S\mid z]\ge\log T(z)$ almost surely, $K\le K_0$ and $Z\ge z_0>0$. Let $H$ be the $L^r$ cost of one reverse trial, including failure, and let $C(z)$ be the conditional $L^r$ cost of a forward record. Write $s(z)=\E[S\mid z]$. There is an exact sampler from $TP/Z$ with query count satisfying
\begin{equation}\label{eq:alloc}
 \norm{N}_{L^r}\le c(r,K_0,z_0)
 \left(1+H+\left[\int s C^r\,\D P\right]^{1/r}\right).
\end{equation}
In particular the last term is at most
$\norm{\D(sP)/\D Q}_{L^2(Q)}^{1/r}\norm{C}_{L^{2r}(Q)}$
for any probability $Q$ dominating $sP$.
\end{lemma}
\begin{proof}
We keep track of the cost conditional on the state because we will need it in the recursion. Set $Y=(\log S-\log T+1)_+$, so that $\E[Y\mid z]\ge1$ and $S/T\ge Y$. Take $n_j=2^j$ and $b_j=1-2^{-1-j/4}$. For a block of $n_j$ records with average $\bar Y$, let $g_j=\min(1,\bar Y/b_j)$. Start with $G_0=I_0=g_0$ and for $j\ge1$ set
\[
 A_j=\tfrac12(G_{j-1}^{\rm left}+G_{j-1}^{\rm right}),\qquad
 I_j=(g_j-A_j)_+,\qquad G_j=A_j+I_j,
\]
where the halves retain their original order. The conditional law of large numbers squeezes $G_j$ to one since $g_j\le G_j\le1$. Telescoping expectations gives $\sum_{j\ge0}\E[I_j\mid z]=1$. Here $Y$ is integrable given the state because $\E[S\mid z]<\infty$ and $T>0$.

At level $j$, place the result of a successful reverse trial in a uniformly chosen slot. Draw the other records independently given $z$. Including the possibility of failure, the resulting density is $\bar S/K$ relative to $P F_z^{\otimes n_j}$, where $\bar S$ is the average score. For level zero, $W_0=2$ suffices because $I_0\le W_0\bar S/T$.

For $j\ge1$ write $m=n_j/2$ and $\Delta=b_j-b_{j-1}$. Pair slots $i,i+m$. If $I_j>0$, the smaller and larger half averages $U,V$ of $Y$ must straddle the previous threshold, so $U<b_{j-1}<V$. Otherwise the two linear bounds or the two caps already cover $g_j$. In fact,
\[
 U+V>b_j(1+U/b_{j-1}),\qquad
 D:=V-U>2\Delta,\qquad
 \bar S/T\ge\bar Y>1/4.
\]
The middle inequality uses $\Delta\le b_{j-1}$.

Since $\bar S$ is invariant under permutations, the two orientations of each unordered pair are equally likely, independently across pairs. To favor large differences, choose an even integer $p>4r$ and redraw the orientations with density
\[
 \rho_* = \frac{D^p+m^{-p/2}}{\E_{\rm signs}D^p+m^{-p/2}}
\]
relative to fair signs. Take the original order as the reference for swaps. Direct enumeration gives the normalizer. To draw one sign at a time we can instead use the binomial formula for prefix and suffix moments up to degree $p$.
Writing $d_i=Y_i-Y_{i+m}$ before random swaps gives
\begin{align*}
 \E_{\rm signs}D^p
 &= m^{-p}\E\Big|\sum_{i=1}^m \epsilon_i d_i\Big|^p
 \le (p-1)!!\,m^{-p/2}\frac1m\sum_i |d_i|^p \\
 &\le 2\e(p/\e)^p (p-1)!!\,m^{-p/2}\bar S/T .
\end{align*}
Replacing the signs by independent standard Gaussians can only increase the even-moment expansion. The power mean inequality and $Y^p\le \e(p/\e)^p S/T$ give the two bounds above. It follows that $I_j\le W_j\bar S\rho_*/T$ with
\begin{equation}\label{eq:weights}
 W_j=\big[4+2\e(p/\e)^p(p-1)!!\big]\,m^{-p/2}(2\Delta)^{-p}.
\end{equation}
These weights are a geometric sequence for $j\ge1$, and $\sum_j n_j^r W_j<\infty$.

Draw $j$ in proportion to $W_j$ and run the corresponding trial. Accept with probability $I_j T/(W_j\bar S\rho_*)$, taking $\rho_*=1$ at level zero. Integrating over the records and summing the increments gives accepted measure $TP/(K\sum W_j)$ per attempt. On failure, start afresh.

It remains to count the calls spent on the other slots. By conditional independence and convexity, the $r$th moment of this cost at level $j$ is at most $n_j^r\int s C^r\,\D P/K$. Hence the cost $Q_1$ of one attempt has $L^r$ norm bounded by the right side of \eqref{eq:alloc} up to a constant depending only on $r$. Whether we reach attempt $i$ is independent of its cost. With $p_0=Z/(K\sum W_j)$, Minkowski's inequality gives the factor $\sum_{i\ge1}(1-p_0)^{(i-1)/r}\le r/p_0$. Cauchy--Schwarz gives the last assertion.
\end{proof}

We will combine scores in three ways. Scaling a score by a positive constant scales its reverse mass $K$ by the same factor. For a sum, choose a trial in proportion to its reverse mass. If the auxiliaries are independent given $z$, draw the unselected ones from their forward laws. For a product along a path, run the reverse kernels in order until the first failure or the end of the path. When a term is present only on an event, we specify the common forward law explicitly.

\section{A unit-scale proposal using ordinary differences}\label{sec:coarse}
The local proposal serves two purposes. It starts the recursion at unit scale and corrects rare, large increments later on. To compare two Gaussian points, we rotate one into the other along a quarter circle. A random subarc gives a difference of function values. We express the velocity as a signed sum of Gaussian vectors, so that changing the probabilities of the signs favors motion toward higher values. Keeping the smoothing scale fixed as we halve the arc lets the differences telescope.

\begin{lemma}[Local proposal]\label{lem:coarse}
Let $0<\delta\le1$ and suppose $l(u,v)$ is within $\xi$ uniformly of a function $l_0$ that is $\delta$-Lipschitz in $u\in\R^d$ for each $v$. Put
\[
 F(u)=\log\int \e^{l(u,v)}\,\D\gamma(v),\quad
 g(u)=F(u)-\log\int\e^F\,\D\gamma,\quad
 P_u(\D v)=\e^{l(u,v)-F(u)}\gamma(\D v).
\]
Assume $l,l_0$ are jointly measurable and the integrals are finite. The variable $v$ may be absent. Given a measurable sampler in $u$ with exact law $P_u$ with $L^r$ cost at most $D$ uniformly in $u$, there is a record over $x\sim\gamma$ with score $S_*$ satisfying
\begin{equation}\label{eq:coarse}
 \E[\log S_*\mid x]\ge g(x)/\delta-C_*,
 \qquad \norm{S_*}_{L^{9/4}}\le C_*,
 \qquad K_*\le C_*,
\end{equation}
provided $\xi\le c_*\delta(1+d)^{-2}$. Here $C_*,c_*>0$ are numerical constants. The reverse $L^r$ cost is at most $c(r)(1+D)$. The forward conditional $L^r$ cost is bounded by $D+P(x)$, where $\norm{P}_{L^q(\gamma)}\le c(r,q)$ for every fixed $q\ge1$. A call to $l$ counts as one. With no $v$ let $D=0$.
\end{lemma}

\subsection{Arcs and columns}
Draw $y\sim\gamma$ and set $r_0^2=\norm{x}^2+\norm{y}^2$, $R=16\sqrt d$ and $t=\pi/2$. We handle the exterior region $r_0>R$ separately, using the likelihood ratio
\[
 S_*=(3/2)^{-d}\exp(r_0^2/6).
\]
In reverse we draw a centered Gaussian pair with covariance $(3/2)I_{2d}$ and require $r_0>R$. On this region $\log S_*\ge \sqrt2 r_0+2\xi/\delta\ge (F(x)-F(y))/\delta$ for sufficiently small $c_*$. To bound the $9/4$ moment there, use $\E\exp(7r_0^2/16)=8^d$ together with $r_0^2/16>16d$.

On $r_0\le R$ define the rotation
\[
 z(\theta)=y\cos\theta+x\sin\theta,\qquad
 w(\theta)=x\cos\theta-y\sin\theta.
\]
Under the unrestricted reference law, position and velocity are independent standard Gaussians at every fixed $\theta$. Partition $[0,t]$ into $J_0=10^5 R^2$ equal intervals. Choose one uniformly, then refine it by choosing either half with equal probability. At level $i$ denote the midpoint by $\theta_i$ and the half width by $h_i=t/(2J_0 2^i)$. Set
\begin{align*}
 U_i&=z(\theta_i)\cos h_i,\quad w_i=w(\theta_i),\quad
 a_i=16\cdot 2^i,\quad m_i=1+2a_i^2,\quad \lambda_i=\pi a_i/32,\\
 k_i&=\exp(-0.008a_i^2),\qquad
 i_{\max}=\min\{i\ge0:a_i\ge R\}.
\end{align*}
The arc has endpoints $U_i\pm w_i\sin h_i$. Draw $v\sim P_{U_0}$ once and use the same draw at every refinement. Write $q_v(u)=l(u,v)/\delta$ and $q_v^0=l_0(\cdot,v)/\delta$. If $v$ is absent we skip the sampling and exchange steps for this variable.

At level $i$ abbreviate $m=m_i$, $h=h_i$ and $\lambda=\lambda_i$. To run a column experiment, draw fair signs $\epsilon_b$ and independent standard Gaussian columns $G_b$, then set
\begin{align}
 V_b&=G_b-\frac{\epsilon_b}m\sum_c\epsilon_cG_c+\frac{\epsilon_b}{\sqrt m}w_i,\nonumber\\
 A_b&=\frac{q_v(U_i+h\sqrt m V_b)-q_v(U_i-h\sqrt m V_b)}{2h\sqrt m},\notag\\
 T_i&=\frac1{\sqrt m}\sum_b\epsilon_b A_b,\qquad
 \rho_i=\prod_b\frac{\exp(\epsilon_b\lambda A_b/\sqrt m)}{\cosh(\lambda A_b/\sqrt m)}.\label{eq:columns}
\end{align}
The first line removes the component along the sign vector and inserts the prescribed velocity. This gives the law of independent Gaussian columns conditioned on $\sum_b\epsilon_bV_b/\sqrt m=w_i$. Conversely, if the columns are drawn first, fair signs give a standard Gaussian velocity. Choosing each sign with probability proportional to $\exp(\epsilon_b\lambda A_b/\sqrt m)$ multiplies the joint density by exactly $\rho_i$, since the two exponentials sum to twice the hyperbolic cosine.

The first experiment decides whether to stop. Stop if $T_i\le u_i a_i$, where $u_i$ is independent and uniform on $[0.78,0.82]$, or if $i=i_{\max}$. Otherwise refine the interval. Once we stop, run a \emph{fresh} experiment at that level and return the score
\begin{equation}\label{eq:kstop}
 S_*=k_i(1+\rho_i).
\end{equation}
We use the second experiment alone to compute $\rho_i$. Before the factor $\sqrt m$ in \eqref{eq:columns}, the step is at least $h_{i_{\max}}\gtrsim d^{-3/2}$. The actual scale $h_i\sqrt{m_i}$ stays of order $1/d$.

\subsection{Why the log inequality holds}
We use the Lipschitz function $l_0$ in the proof. The algorithm only queries $l$. Define
\[
 \sigma=h_i\sqrt{m_i-1}=16\sqrt2 h_0,\qquad
 G_v(u)=\E q_v^0(u+\sigma Z),\quad Z\sim\gamma,
\]
and define the unobserved slope
\[
 D_i=\frac{G_v(U_i+\sin(h_i)w_i)-G_v(U_i-\sin(h_i)w_i)}{2h_i}.
\]
The identity for the smoothing scale is the reason for our choice of column counts. Every arc uses the same $G_v$, so the two child increments add to the parent increment. Given the pair, the initial interval and $v$, the slopes $D_i$ therefore form a martingale under fair refinement, with $|D_i|\le R$.

\step{The initial slope}
If we charged for smoothing on every interval, we would lose the desired bound. We first telescope the \emph{smoothed log integrals} and pay for smoothing only at the two outer endpoints. Write $\widetilde F(u)=\E_Z F(u+\sigma Z)$. For either endpoint $z_\pm$ of the chosen initial interval, fix $Z$. Under $P_{U_0}$ the random variable
\[
 W=l(z_\pm+\sigma Z,v)-l(U_0,v)
\]
has absolute value at most $b(Z)=\delta(h_0 R+\sigma\norm Z)+2\xi$. Applying the exponential moment bound for a bounded variable gives
\[
 0\le F(z_\pm+\sigma Z)-F(U_0)-\E_{P_{U_0}} W
 \le b(Z)^2/2 .
\]
Average over $Z$ and subtract the two endpoint bounds. In the difference under $P_{U_0}$, replacing $l$ by $l_0$ costs at most $2\xi$. Thus $2\delta h_0 \E[D_0\mid x,y,\text{interval}]$ differs from $\widetilde F(z_+)-\widetilde F(z_-)$ by at most $2\xi+\E b(Z)^2$.

The latent law can change between intervals. What matters is that each comparison now involves differences of the same function $\widetilde F$, which telescope. At the two outer endpoints use $|\widetilde F-F|\le \delta\sigma\sqrt d+2\xi$. We obtain
\begin{align}
 t\E[D_0\mid x,y]&\ge (F(x)-F(y))/\delta
 -2\sigma\sqrt d-4\xi/\delta
 -\frac{t}{2h_0\delta}\left(2\xi+\E b(Z)^2\right)\nonumber\\
 &\ge (F(x)-F(y))/\delta-1 .\label{eq:initial}
\end{align}
Indeed $\E b(Z)^2\le3\delta^2(h_0^2R^2+\sigma^2 d)+12\xi^2$, $\sigma^2=512h_0^2$ and $R^2=256d$. It suffices here and below to take $\xi/\delta\le h_{i_{\max}}/[100(1+R)]$, which follows for a fixed sufficiently small $c_*$. With this choice and $\delta\le1$, the total loss in \eqref{eq:initial} is at most $t/100+2000 h_0d<0.016$. This also holds with $R=17\sqrt d$ and the corresponding larger $J_0$ used in \cref{sec:word}.

\step{A test and a fresh score}
Condition on the arc, the pair and $v$. Use superscript $0$ for the experiment with $q_v^0$. Each $A_b^0$ is odd and 1-Lipschitz in its column. For any fixed signs, $\epsilon_b\sqrt m V_b$ has law $\G(w_i,(m-1)I)$. Oddness and Gaussian symmetry give
\[
 \E T_i^0 = \mu_i=\frac{G_v(U_i+h_iw_i)-G_v(U_i-h_iw_i)}{2h_i},
 \qquad |\mu_i-D_i|\le R h_i^2/6.
\]
For fixed signs the projection is a contraction, so $T_i^0$ is 1-Lipschitz in the independent $G_b$. Its mean is the same for every sign pattern. The oracle changes the test by at most $\xi/(\delta h_i)$. Hence each one-sided tail of $T_i-D_i$ at distance $s+0.01$ is at most $\exp(-s^2/2)$ for $s\ge0$.

By Gaussian Poincar\'e, $\Var(A_b^0\mid\epsilon)\le1-1/m$ and $(\E[A_b^0\mid\epsilon])^2=\mu_i^2/m$. Using $\log\cosh u\le u^2/2$ and $|\log\rho_i-\log\rho_i^0|\le2\lambda_i\xi/(\delta h_i)$ gives
\begin{equation}\label{eq:logrho}
 \E\log\rho_i\ \ge\ \lambda_i\mu_i-
 \frac{\lambda_i^2}2(1+\mu_i^2/m_i)-2\lambda_i\xi/(\delta h_i).
\end{equation}
Let $B_i(v')=\lambda_i v'-0.02a_i^2$. If $D_i\le0$, $\log k_i\ge B_i(D_i)$. For $0<D_i\le a_i$, \eqref{eq:logrho} gives
\[
 \E\log[k_i(1+\rho_i)]\ge B_i(D_i).
\]
Indeed $1+\mu_i^2/m_i\le1.51$, $0.008+1.51(\pi/32)^2/2<0.016$, and the errors from the mean and the oracle together are less than $0.01$. For all $D_i$ the log score is at least $-0.008a_i^2$.

\step{Stopping with a noisy test}
The conditional mean of $B_{i+1}(D_{i+1})$ minus $B_i(D_i)$ is $\lambda_iD_i-0.06a_i^2$. This is nonnegative for $D_i\ge0.62a_i$. On $[0.62a_i,a_i]$ either decision therefore preserves the bound. Below this interval the probability of continuing is at most $\exp[-(0.15a_i+0.62a_i-D_i)^2/2]$. Above it the probability of stopping is at most $\exp[-(0.17a_i+D_i-a_i)^2/2]$. At the forced stop, $D_i>a_i$ is impossible.

Multiply each error probability by the possible loss, at most $\lambda_i|D_i|+0.06a_i^2$. This bounds the expected loss at each level by $2(1+a_i^2)\exp(-a_i^2/100)$. To see this, write $s$ for the distance outside the interval and use $s\e^{-s^2/2}\le1$. The test is independent of the fresh score and of the next fair refinement. Backward induction therefore costs us at most the sum of these bounds, a numerical constant. Since $\lambda_0=t$, \eqref{eq:initial} gives the log inequality conditional on $x,y$ up to a numerical constant. Finally average over $y$ and use $\E F(y)\le\log\int\e^F\D\gamma$.

\subsection{Producing a record in reverse}
For every $i\le i_{\max}$ give each of two trials, plain and biased, mass $\e^{2} k_i$. Include the exterior trial with mass one. Denote the total by $K_*$. Choosing a uniform level-$i$ interval fixes its ancestors. Draw $z(\theta_i)$ from the standard Gaussian and then $v\sim P_{U_i}$. Draw the fresh columns $V_b$ independently from the standard Gaussian and compute $A_b$. Use fair signs in the plain trial. In the biased trial choose signs independently with
\[
 \Prob(\epsilon_b=s\mid V,z,v)=
 \frac{\exp(s\lambda_i A_b/\sqrt{m_i})}{2\cosh(\lambda_i A_b/\sqrt{m_i})}.
\]
Set $w_i=\sum_b\epsilon_b V_b/\sqrt{m_i}$ and invert the rotation to get $x,y$. Require $r_0\le R$.

Only now can we identify the starting anchor, so we must change the latent law to $P_{U_0}$. For this adjustment we use the fact that $U_0$ is close to $U_i$. On the interior, $|l(U_0,v)-l(U_i,v)|\le 1$ for every $v$ since $\norm{U_0-U_i}\le 3R h_0$ and $\xi$ is small. Draw $v'\sim P_{U_0}$ independently given the inputs and retain the trial with probability
\begin{equation}\label{eq:exchange}
 \exp\{l(U_0,v)-l(U_i,v)+l(U_i,v')-l(U_0,v')-2\}.
\end{equation}
If there is no latent variable, retain with probability $\e^{-2}$. Otherwise integrating out $v'$ gives $\e^{-2}\D P_{U_0}/\D P_{U_i}(v)$. Run independent tests along the selected ancestors and at the chosen level. The first stop must occur at $i$.

Under fair signs before the exchange, $w_i$ is standard Gaussian independent of $z(\theta_i)$. Conditional on the velocity and signs, the fresh columns have law \eqref{eq:columns}. The biased trial multiplies this joint density by $\rho_i$. The exchange corrects the latent law in both trials, and the interval has the same selection probability in each direction. Adding the two masses gives \eqref{eq:reverse} with score \eqref{eq:kstop} on each stopping event. We never need the unknown normalizer.

\subsection{Moments and costs}
Fix a level and generate the fresh columns in reverse with fair signs and $v\sim P_{U_i}$. For now, omit the tests and the radial restriction. Given $z(\theta_i),v$, the ideal $A_b^0$ are independent, centered and 1-subgaussian. For $p>1$ and $p(p-1)\lambda_i^2<m_i$, averaging over the signs gives
\begin{equation}\label{eq:rhoLp}
 \norm{\rho_i^0}_{L^p}\le
 \left(1-p(p-1)\lambda_i^2/m_i\right)^{-m_i/(2p)}.
\end{equation}
Indeed $\log\cosh(pu)-p\log\cosh u\le p(p-1)u^2/2$ by integrating the difference of the hyperbolic tangents. For a 1-subgaussian $A$, $\E\e^{sA^2/2}\le(1-s)^{-1/2}$ for $0\le s<1$, by introducing an independent Gaussian. At $p=9/4$ the log of the right side of \eqref{eq:rhoLp} is below $0.0062a_i^2$ by $-\log(1-v)\le v/(1-v)$. The oracle perturbation changes $\log\rho_i$ by at most $0.01$. On the interior the actual latent likelihood ratio relative to this reference is at most $\e^2$. Dropping the tests and summing $k_i$ times these norm bounds proves \eqref{eq:coarse}.

At level $i$ a reverse trial uses at most two latent draws and $4+2m_i+2\sum_{j\le i}m_j$ other calls. Summing the corresponding moments against $k_i$ bounds the reverse cost.

In the forward direction, the single latent draw contributes at most $D$ to the conditional norm. Reaching $i>0$ requires the test at $i-1$ to exceed $0.78a_{i-1}$. To bound this probability, preselect the fair interval, ignore earlier tests and compare the initial latent law with $P_{U_{i-1}}$ on the interior. This costs a factor of at most $\e^2$. For fair columns at this level, conditional on $z,v$ and the signs, the ideal test is a centered 1-Lipschitz function of independent Gaussian columns. Its error is at most $0.01$. Thus the probability of reaching $i$ is at most $\e^2\exp(-0.28 a_{i-1}^2)$. All fixed moments of the remaining work are bounded under $x\sim\gamma$. Its conditional $L^r$ norm defines $P(x)$. Conditional Jensen gives the claimed moments and completes the proof of \cref{lem:coarse}.

\begin{corollary}[Starting the recursion]\label{cor:unit}
For $B\le1$ and $\xi$ as in \eqref{eq:tolerance} with small $c_r$, an exact sampler with bounded $L^r$ cost exists.
\end{corollary}
\begin{proof}
Use two independent copies of \cref{lem:coarse} without a latent variable and with $\delta=1$, for $f(x)$ and $-f(y)$. Their normalized log tilts sum to $f(x)-f(y)-C$, where $0\le C=\log Z_f+\log Z_{-f}\le 1+2\xi$ by \eqref{eq:gauss}. Multiply their product score and reverse mass by $\exp(2C_*+2)$ and apply \cref{lem:alloc} with $T=\exp(f(x)-f(y))$, $P=Q=\gamma\otimes\gamma$. The target integral is at least one by Cauchy--Schwarz. Return $x$.
\end{proof}

\section{A transport bound at the scale of the barrier}\label{sec:transport}
The pilot has to work before we know the relative masses of the two components. We therefore prove a transport bound that keeps track of the mixture weight. Assume $L\ge1$, $\norm{f-f_0}_\infty\le \xi\le1$ and $\Lip(f_0)\le L$. Set $u=f-\log Z_f$ and $\pi=\pi_f$. For $b\in\R$ consider the unnormalized measure
\[
 \nu_b=\gamma+\e^b\pi=(1+\e^{u+b})\gamma .
\]
For a probability $\mu$, $\CP(\mu)$ denotes the least constant in
$\Var_\mu(g)\le\CP(\mu)\int\norm{\nabla g}^2\D\mu$.
\begin{theorem}[Transport and the mixture gap]\label{thm:transport}
There is a coupling $X\sim\gamma$, $Y\sim\pi$, independent of $b$, such that for $b\ge0$ and smooth bounded $g$ with bounded gradient,
\begin{align}
 \E (g(Y)-g(X))^2&\le D_b\int\norm{\nabla g}^2\D\nu_b,\label{eq:trace}\\
 D_b&\le C\frac{\e^{L^2/8}}{L}
 (\e^{-b/4}+\e^{-L^2/128}).\label{eq:trace2}
\end{align}
In particular for $|b|\le A$ fixed, $\CP(\nu_b/(1+\e^b))\le C_A\e^{L^2/8}/L$. This order is sharp at $b=0$ even in dimension one.
\end{theorem}
\begin{proof}
Couple the coordinates in order by their conditional quantiles. This gives an increasing triangular transport $Y=T(X)$. Set $r_0=\norm{Y-X}$, $Z_t=(1-t)X+tY$, $s=t(1-t)$ and $h_t=\D\Law(Z_t)/\D\gamma$. We first show that
\begin{equation}\label{eq:displacement}
 h_t(Z_t)\le \exp\{t u(Y)-s r_0^2/2\}.
\end{equation}
The diagonal derivative $a_i$ of $T$ is the ratio of the two conditional densities. For the interpolated map the corresponding derivative satisfies $1-t+t a_i\ge a_i^t$. Multiply over coordinates, change variables one coordinate at a time and use the identity
$\norm{Z_t}^2=(1-t)\norm X^2+t\norm Y^2-sr_0^2$.

The same calculation works for measurable perturbations. With the earlier coordinates fixed, Gaussian tails and the uniform perturbation bound keep the conditional target density bounded above and away from zero on each compact interval. The quantile maps and their inverses are therefore locally absolutely continuous in the last coordinate. By triangularity we can recover earlier source coordinates from earlier interpolated coordinates. We need no derivatives in those variables. The density identities hold almost everywhere and can be integrated in $t$.

For $r_0>0$ define along each path
\[
 A_t=\frac{r_0^2 h_t(Z_t)}{1+\e^{b+u(Z_t)}}.
\]
The slack in the Lipschitz bound is $G_t=L(1-t)r_0-u(Y)+u(Z_t)+2\xi\ge0$. Completing the square in \eqref{eq:displacement} and writing $m_t=\min(t,1-t)$ gives
\begin{equation}\label{eq:pathweight}
 A_t\le r_0^2\exp\!\left(
 \tfrac s2[L^2-(r_0-L)^2]-tb+2t\xi-tG_t-m_t|u(Z_t)+b|\right).
\end{equation}
This uses $t v-\log(1+\e^v)\le-m_t|v|$.

We will integrate in both orders. First fix the path. On $1/4\le t\le3/4$,
\[
 tG_t+m_t|u(Z_t)+b|\ge
 \tfrac14\abs{L(1-t)r_0-u(Y)-b+2\xi}.
\]
Along this path, the quantity inside the absolute value is affine in $t$ with slope $-Lr_0$. Integrating the resulting exponential gives
\[
 \mathop{\rm ess\,sup}_{X}\int_{1/4}^{3/4}\sqrt{A_t}\,\D t
 \le (16\e/L)\e^{L^2/16-b/8}.
\]
Now maximize over paths first. Use $\sup_{a\ge0} a\exp[-s(a-L)^2/4]\le L+2/\sqrt s$ and $s=1/4-(t-1/2)^2$. The remaining Gaussian integral in $t$ gives
\[
 \int_{1/4}^{3/4}\mathop{\rm ess\,sup}_{X}\sqrt{A_t}\,\D t
 \le C\e^{L^2/16-b/8}.
\]
On the two end intervals we can use the second order of integration to bound both expressions. The bound is $C(1+L)\e^{3L^2/64}$ since $s\le3/16$ and $s^{-1/2}$ is integrable. This is at most $C L^{-1}\e^{L^2/16-L^2/128}$.

We can now see why we needed both orders. The fundamental theorem of calculus and weighted Cauchy--Schwarz give
\[
 (g(Y)-g(X))^2\le
 \left(\int_0^1\sqrt{A_t}\,\D t\right)
 \int_0^1 \frac{r_0^2}{\sqrt{A_t}}\norm{\nabla g(Z_t)}^2\D t.
\]
A path of length zero contributes nothing. In the first factor, integrate along the path before taking the supremum. In the second factor, write $r_0^2/\sqrt{A_t}=\sqrt{A_t}(1+\e^{b+u(Z_t)})/h_t(Z_t)$. The change of variables cancels the density in the denominator, so we can take the supremum before integrating in time. Multiplying the two bounds and using $2ab\le a^2+b^2$ gives \eqref{eq:trace}--\eqref{eq:trace2}.

For $b=0$, center at $\E_\gamma g$ and apply $(a+b)^2\le2a^2+2b^2$, Gaussian Poincar\'e and \eqref{eq:trace}. For bounded $b$, compare densities with the equal mixture.

To see sharpness, take $f(x)=Lx$. The two components have means $0,L$ and unit variance. Let a test function rise linearly from zero to one on $[L/2-1/L,L/2+1/L]$ and be constant elsewhere. Its variance stays bounded below for large $L$, while its energy is $O(L\e^{-L^2/8})$. Smooth approximation gives the desired lower bound.
\end{proof}

\section{Estimating a log normalizer at sharp cost}\label{sec:pilot}
\begin{proposition}[Pilot estimates]\label{prop:pilot}
With budget $B$ and error \eqref{eq:tolerance}, one can estimate $\log Z_f$ to additive error $0<\tau\le1$ with failure probability at most $0<\alpha\le1/4$ using
\begin{equation}\label{eq:pilotcost}
 O_r\big(\T(B)\,\tau^{-2}\log(2/\tau)\log(1/\alpha)\big)
\end{equation}
calls in $L^r$. This includes all work on failed runs. It uses only \cref{cor:unit} for exact simulation.
\end{proposition}
\begin{proof}
Set $L=\max(1,\sqrt B)$ and $\eta=L^{-2}$. For a trial offset $a$ write $b=\log Z_f-a$, $p=\e^b/(1+\e^b)$ and $h=1/(1+\e^{f-a})$. In the normalized mixture $\mu=\nu_b/(1+\e^b)$ the tilted component has mass $p$. At a given point $x$ we can compute the conditional probability $1-h(x)$ of a tilted label without knowing $b$.

\step{Kernel and energy}
Let $K$ be the proximal kernel on $\mu$. From $X$, observe $Y=X+\sqrt\eta\,G$. Then draw $X'$ from the conditional law of $X$ given $Y$ under $X\sim\mu$. Completing the square gives
\[
      x_Y(w)=\frac{Y}{1+\eta}+\sqrt{\frac{\eta}{1+\eta}}\,w,\qquad
      X'=x_Y(W').
\]
To implement the second draw, use \cref{cor:unit} to sample $W'$ with log weight $w\mapsto\log(1+\exp(f(x_Y(w))-a))$ relative to $\gamma$. The choice of step size keeps this within $\xi$ of a 1-Lipschitz function because $L\sqrt{\eta/(1+\eta)}\le1$, uniformly in $a,Y$.

In $L^2(\nu_b)$ the operator $K$ is a positive self-adjoint contraction, since it is the composition of conditional expectation and its adjoint. For bounded $v$,
\begin{equation}\label{eq:gradK}
 \eta\int\norm{\nabla Kv}^2\D\nu_b
 \le \langle v,Kv\rangle_{\nu_b}-\norm{Kv}_{L^2(\nu_b)}^2 .
\end{equation}
To prove this, put $j(Y)=\E[v(X)\mid Y]$. Differentiating the Gaussian convolution at $x$ gives $\eta^{-1/2}\E[Gj(x+\sqrt\eta G)]$. Projecting onto the Gaussian coordinates shows that the squared norm of this derivative times $\eta$ is at most the conditional variance of $j(Y)$ given $X=x$. Integration proves \eqref{eq:gradK}. Iteration gives
\[
 \eta\int\norm{\nabla K^n v}^2\D\nu_b\le \norm{v}_{L^2(\nu_b)}^2/n,\quad n\ge1,
\]
as can be seen by summing the one-step bound. Indeed its right side at $w=K^j v$ is $a_j=\langle w,(K-K^2)w\rangle_{\nu_b}\le\norm w^2-\norm{Kw}^2$. These upper bounds telescope. Moreover $a_j-a_{j+1}=\langle (I-K)w,(K+K^2)(I-K)w\rangle_{\nu_b}\ge0$, so $n a_{n-1}\le\sum_{j<n} a_j\le\norm v^2$.

\step{What one label tells us}
Start at $\gamma$. After $n$ steps, return a tilted label with probability $1-h(X_n)$. For every $b$ the probability $p_n$ of this outcome is at most $\e^b$, since $\gamma\le\nu_b$ and $K$ preserves $\nu_b$. Set $v=h-(1-p)$. Then $\int v\,\D\nu_b=0$, $\norm v_{L^2(\nu_b)}^2\le p$ and, writing $j=K^n v$,
\[
 0\le p-p_n=\langle v,K^n v\rangle_{\nu_b}
 =p\left(\int j\,\D\gamma-\int j\,\D\pi_f\right).
\]
For $b\ge0$, \cref{thm:transport} and \eqref{eq:gradK} give
\begin{equation}\label{eq:test}
 0\le p-p_n\le p\sqrt{D_b/(\eta n)}.
\end{equation}
The two bounds serve different purposes. The first makes a tilted label unlikely when the offset is too high. The second lets us recognize an offset that is too low after a short run, even from the Gaussian start.

\step{Search}
For a single Gaussian $G$, \eqref{eq:gauss} and the perturbation bound put $\log Z_f$ in $[f(G)-8L,f(G)+L^2/2+8L]$ with probability at least $0.99$. The width $w$ is at most $17L^2$. While $w>W$, for a large numerical constant $W$, test the midpoint $a$ with
\[
 n=\left\lceil \T(L^2)\e^{-\lambda w}\right\rceil,\qquad \lambda=1/5000.
\]
Keep the upper three quarters on a tilted label and the lower three quarters otherwise. If $b<-w/4$, the chance of losing the true value is at most $\e^{-w/4}$. If $b>w/4$, \eqref{eq:test} bounds this chance by
\[
 \e^{-w/4}+C\left[\e^{\lambda w}\big(\e^{-w/16}+\e^{-L^2/128}\big)\right]^{1/2}
 \le C'\e^{-c w}
\]
for a numerical $c>0$. In the remaining case both intervals contain the answer. Each test uses fresh randomness, and the error bounds condition only on having retained the answer so far. The widths shrink by a factor of $3/4$. Their error bounds sum to less than $0.01$ for large enough $W$, and the chain lengths satisfy $\sum n=O(\T(B))$ even after rounding up. The cost bound holds on every search history.

\step{Refinement}
If the search succeeds, the final midpoint satisfies $|b|\le W$. By \cref{thm:transport}, $\CP(\mu)\le C_W\e^{L^2/8}/L$. Apply Poincar\'e to \eqref{eq:gradK}, then Cauchy--Schwarz, to get $\norm K\le\CP(\mu)/(\CP(\mu)+\eta)$ on centered $L^2(\mu)$. The density of $\gamma$ relative to $\mu$ is bounded by $1+\e^W$. Thus $O_W(\T(B)\log(2/\tau))$ steps suffice to bring the bias of the label probability below $c_W\tau$ for any fixed small $c_W>0$.

Average $O_W(\tau^{-2})$ independent labels from separate runs. Clip the fraction to $[(1+\e^W)^{-1},1-(1+\e^W)^{-1}]$ and apply $x\mapsto a+\log(x/(1-x))$. This map has bounded derivative on the clipping interval. Choose the constants by Hoeffding's inequality to obtain error at most $\tau$ with overall probability at least $0.9$. Taking the median of $O(\log(1/\alpha))$ independent repetitions gives the desired confidence. Each kernel step has the same conditional $L^r$ cost bound whatever the previous outcomes, so Minkowski's inequality gives \eqref{eq:pilotcost}.
\end{proof}

\section{An exact correction along a Brownian path}\label{sec:path}
We now prove \cref{thm:robust} for $B>1$. We will choose the integer $N_0$ at the end, once we know the moment order. The bounds on rejection probabilities must therefore hold uniformly as $N_0$ grows.

\subsection{Dividing the path into steps}
Take $0\le s\le B$ and let $f$ stand for either sign of the potential. Define
\[
 F_s(x)=\log\int\exp\big(f(x+\sqrt{1-s/B}\,v)\big)\,\D\gamma(v).
\]
At $s=0,x=0$ this is $\log Z_f$. At $s=B$ it is $f(x)$. On a step from $s$ to $s+h$ starting at $x$ let
\begin{equation}\label{eq:gstep}
 g(w)=F_{s+h}(x+\sqrt{h/B}\,w)-F_s(x).
\end{equation}
By the Gaussian semigroup identity, $\E_\gamma\e^g=1$. In the first log integral the potential, viewed as a function of $w,v$, lies within $\xi$ of a function with Lipschitz bounds $\sqrt h$ and $\sqrt{B-s-h}$ in the two variables. Thus $g$ is within $2\xi$ of a normalized $\sqrt h$-Lipschitz log tilt.

Set $J=\lceil B\rceil-1$. Split $[0,J]$ into unit blocks indexed by $k=0,\ldots,J-1$. Give block $k$ exactly
\begin{equation}\label{eq:grid}
 n_k=N_0(k+1)^2
 \quad\text{steps of length}\quad h=1/n_k .
\end{equation}
The last step has length $B-J\in(0,1]$. Start at zero. Under the reference law, each step draws a fresh $w\sim\gamma$ and updates $x\leftarrow x+\sqrt{h/B}\,w$, so the endpoint $X$ has law $\gamma$. The log likelihood ratios $g$ telescope to $f(X)-\log Z_f$. Reweighting the path by $\e^{f(X)}/Z_f$ therefore gives transition law $\e^g\D\gamma$ at every prefix.

The weight depends only on the endpoint. Given $X$, both laws thus have the same Gaussian bridge. To draw it, project independent Gaussian increments onto the constraint $\sum_i\sqrt{h_i/B}\,w_i=X$.

A forward record starts at the endpoint, draws this bridge and then attaches a record to each increment. In reverse we start from zero and run the steps in order. If all succeed, we return the endpoint and record. The last step uses \cref{lem:coarse} with no latent variable and $\delta=1$. It has a fixed log loss, bounded reverse mass and bounded weighted second moment
$\E[\e^{-g}S_*^2]$ by H\"older and \eqref{eq:gauss}. We can afford a constant loss on this one step. On the earlier steps the losses must be summable.

\subsection{One short step}
Set $n=n_k$, $\delta=n^{-1/2}$ and $M=n^2$. Once we fix $N_0$, choose $c_r$ in \eqref{eq:tolerance} small enough that $\xi\le n^{-2}$ and $\xi\le c_*\delta(1+d)^{-2}$ at every short step. This is possible because $n\le N_0(1+B)^2$.

Given the prefix $s,x$ and increment $w$, estimate the two terms in \eqref{eq:gstep} independently using \cref{prop:pilot}. Give each estimate tolerance $1/(2n^2)$ and failure probability $\e^{-n^2}/2$. Their difference $\widehat g$ satisfies, uniformly in $s,x,w$,
\[
 \Prob(|\widehat g-g|>n^{-2}\mid w)\le\e^{-n^2}.
\]
Each pilot needs budget at most $B-k$, whatever the inputs. Going forward, set $w_1=w$, draw $w_2,\ldots,w_M$ independently from $\gamma$ and compute a fresh estimate for each candidate. Put
\begin{equation}\label{eq:Rstep}
 A_i=\exp(\clip_{[-1,1]}\widehat g_i),\qquad
 R=\frac{M A_1}{\sum_i A_i},\qquad I=\one\{\widehat g_1\ge U\},
\end{equation}
with $U$ independent and uniform on $[0.49,0.51]$. In the central reverse trial draw all $M$ candidates from the reference law, choose $i$ in proportion to $A_i$ and swap the chosen candidate into the first slot. By exchangeability the density of the reordered sample is $R$.

On $I=1$ also draw an independent local record at $w_1$ from \cref{lem:coarse} for
\[
 l(w,v)= f(x+\sqrt{h/B}\,w+\sqrt{1-(s+h)/B}\,v).
\]
A recursive call with budget $B-s-h$ draws from the conditional law of the latent variable. Set
\begin{equation}\label{eq:shortS}
 S=R+\kappa I S_*,\qquad \kappa=\exp(-1/(2\delta)).
\end{equation}
Take $I S_*$ to be zero if the record is absent. We propose $S$ by mixing two trials with total mass $K=1+\kappa K_*$.
\begin{enumerate}
\item With weight one perform the central reverse operation, draw $U$, and fill in the extra forward record exactly when $I=1$.
\item With weight $\kappa K_*$ start with the reverse trial of \cref{lem:coarse} to obtain $w_1$ and its extra record. Generate the ordinary forward candidates, estimates and $U$ given $w_1$. Require $I=1$.
\end{enumerate}
Relative to the same forward law, the two subprobability densities add to $S/K$. This identity includes runs on which the pilot misses its tolerance.

\begin{lemma}[Step bounds]\label{lem:step}
For sufficiently large $N_0$, uniformly at each prefix,
\begin{equation}\label{eq:stepbounds}
 \E[\log S\mid w]\ge g(w)-C/n^2,\qquad
 \E_{\gamma}[\e^{-g}S^2]\le1+C/n^2 .
\end{equation}
The expectation in the second estimate includes all forward auxiliaries. Under the ordinary law, the law tilted by $\e^g$, and the central reverse law with density $R$, the extra record is requested with probability at most $C\e^{-c n}$.
\end{lemma}
\begin{proof}
The ideal normalized log tilt $g_0$ is $\delta$-Lipschitz, and $-\delta^2/2\le\E g_0\le0$ by \eqref{eq:gauss}. Thus $\Prob_\gamma(|g|>1/4)\le C\e^{-cn}$ and all moments $\E \exp(a|g|)$ for fixed $a$ are uniformly bounded. Together with the pilot failure bound and $\e^{-2}\le R\le\e^2$, this proves the three assertions about $I$, using Cauchy--Schwarz for the tilted law.

Let $A$ be the weight of a reference candidate. When $|g|\le1/2$ and the pilot succeeds, $|A-\e^g|\le C/n^2$. On the complementary event use Cauchy--Schwarz and the exponential moment bounds. Together these give
\begin{equation}\label{eq:Ak}
 |\E A-1|\le C/n^2,\qquad
 \E[\e^{-g}(A-\e^g)^2]\le C/n^4 .
\end{equation}
For fixed $w$, $\E[\log A_1\mid w]\ge\clip_{[-1,1]}g(w)-C/n^2$. Also, by Jensen and $A_1\le\e$,
$\E[\log(M^{-1}\sum A_i)\mid w]\le C/n^2$.
This proves the log bound for $g(w)\le1$. When $g(w)>1$, we have $I=1$ with probability at least $1-\e^{-n^2}$. On this event the extra score is independent of the pilot conditional on $w$. For all sufficiently large $N_0$,
\[
 \E[\log S\mid w]\ge
 (1-\e^{-n^2})\big[(g(w)-1/2)/\delta-C_*\big]-2\e^{-n^2}
 \ge g(w).
\]
This bound holds however large $g(w)$ becomes.

For the second moment, $\E R=1$. Hence
\[
 \E[\e^{-g} R^2]=1+\E[\e^{-g}(R-\e^g)^2].
\]
If $\bar A=M^{-1}\sum A_i$, then $|R-A_1|\le\e^2|\bar A-1|$, and conditional on the first candidate and its estimate, $\E[(\bar A-1)^2]\le C/M+C/n^4$ by independence and \eqref{eq:Ak}. This proves the required estimate for $R$. H\"older gives
$\E[\e^{-g}S_*^2]\le(\E\e^{-9g})^{1/9}\norm{S_*}_{9/4}^2\le C$.
The triangle inequality in the weighted space and $\kappa\le C/n^2$ finish the proof.
\end{proof}

\subsection{Combining all increments}
Write $S_f$ for the product of step scores and $K_f$ for the product of reverse masses. Given the endpoint and reference increments, we can add the log bounds. We can also multiply the weighted moment bounds by conditioning successively on the prefixes, since the estimates hold uniformly in each prefix. Hence
\begin{align}
 \E[\log S_f\mid X]&\ge f(X)-\log Z_f-C,\label{eq:pathlog}\\
 K_f&\le C,\qquad
 \E\left[\frac{S_f^2}{\e^{f(X)}/Z_f}\right]\le C.\label{eq:pathmoment}
\end{align}
Here $\sum_k n_k n_k^{-2}\le\sum_{j\ge1}j^{-2}$ and $\sum_k n_k\e^{-\sqrt{n_k}/2}$ is uniformly bounded. The constants here and in \cref{lem:step} are uniform in $N_0$.
The denominator in \eqref{eq:pathmoment} lets us estimate costs under the tilted path, whose transitions we know. Dropping it could introduce an exponential factor.

\section{The normalizer and the cost of recursion}\label{sec:assembly}
The right side of \eqref{eq:pathlog} contains an unknown normalizer. Substituting even a very accurate estimate of $\log Z_f$ would leave a problem on runs where the estimate is too small. We make the bounded estimates part of the target and correct for them by randomizing the order of pairs.

\subsection{A bounded correction for the normalizer}
Let $m=\lceil B\rceil$, $\beta_k=\sqrt{(B-k)_+/B}$ for $k=0,\ldots,m$, and write
\[
 C(\beta)=\log Z_{\beta f}+\log Z_{-\beta f},\qquad
 c_k=C(\beta_k)-C(\beta_{k+1}),\quad 0\le k<m.
\]
For $f_0$ the corresponding increments lie in $[0,1]$. The sum of log normalizers is even and convex, and \eqref{eq:gauss} bounds its derivative on $\beta\ge0$ by $2\beta B$. Integrate between successive grid points. Passing to the observed $f$ puts each increment within $4\xi$ of $[0,1]$.

Draw $m_k=(k+1)^2$ independent estimates $a_{kj}$ of $c_k$. Each estimate uses four fresh pilots, then clips their signed sum to $[0,1]$. Give each pilot tolerance and failure probability $1/(8m_k)$. The largest budget is $B-k$. Let $P_A$ denote the product law of the estimates and set
\begin{equation}\label{eq:A}
 A=\sum_{k=0}^{m-1}\frac1{m_k}\sum_{j=1}^{m_k}a_{kj}.
\end{equation}
Clipping and a union bound give $|\E a_{kj}-c_k|\le C/m_k+4\xi$. Summing over blocks and using \eqref{eq:tolerance} yields $|\E A-C(1)|\le C$. For an unperturbed oracle take $\xi=0$.

For a forward record at a given array, generate an independent partner array $a'$ and use the score
\[
 S_A=\prod_{k,j}\frac{\e^{v_{kj}}}{\cosh(v_{kj})},
 \qquad v_{kj}=(a'_{kj}-a_{kj})/m_k .
\]
In reverse, draw two independent arrays and orient each pair independently with probabilities $\e^{\pm v_{kj}}/(2\cosh v_{kj})$, using the positive sign to retain the original order. Relative to two ordered independent arrays, the density is $S_A$ and has mass one. Using $\log\cosh v\le v^2/2$ and $\cosh(2v)/\cosh^2 v=1+\tanh^2v\le\exp(v^2)$ gives
\begin{equation}\label{eq:orientation}
 \E[\log S_A\mid a]\ge C(1)-A-C,
 \qquad \E S_A^2\le \exp\left(\sum_k 1/m_k\right).
\end{equation}
For the second bound we average over the two equally likely orientations under the reference law.

Now use base law $P=\gamma\otimes\gamma\otimes P_A$ for $(x,y,a)$, and take
\begin{equation}\label{eq:base}
 T(x,y,a)=\exp(f(x)-f(y)-A),\qquad
 S=\e^{C_1}S_f(x)S_{-f}(y)S_A(a)
\end{equation}
with the auxiliary records drawn independently given the base state. Choose $C_1$ to cover both losses in \eqref{eq:pathlog} and the loss in \eqref{eq:orientation}. Then $\E[\log S\mid x,y,a]\ge\log T$. The target has mass $\e^{C(1)}\E\e^{-A}\ge\exp(C(1)-\E A)\ge c>0$ and, after normalization, first marginal $\pi_f$. The reverse mass $\e^{C_1}K_f K_{-f}$ is bounded. For
\[
 Q=\pi_f\otimes\pi_{-f}\otimes P_A,\qquad s_0(x,y,a)=\E[S\mid x,y,a],
\]
conditional Jensen, \eqref{eq:pathmoment} and \eqref{eq:orientation} yield
\begin{equation}\label{eq:relative}
 \norm{\D(s_0P)/\D Q}_{L^2(Q)}^2
 \le \E_{P,\mathrm{records}}
 \left[\frac{S^2}{(\e^{f(x)}/Z_f)(\e^{-f(y)}/Z_{-f})}\right]\le C .
\end{equation}
All three constants in \cref{lem:alloc} and \eqref{eq:relative} can be chosen uniformly in $N_0$.

\subsection{The cost of recursive calls}
Fix $r$. Suppose we already have an exact sampler for every $B'\le B-1/N_0$ with conditional $L^r$ cost at most $D_r\T(B')$ uniformly over its input functions. Each short step fits this induction hypothesis. Its recursive call uses budget $B-s-h$, and even the first step has $h=1/N_0$. Translations and scalings preserve the oracle error bound, which is less restrictive at smaller budgets. The last step needs no latent draw. Whatever their budgets, the pilots call only the unit sampler.

In \cref{lem:alloc} we need the $L^r$ cost of a reverse trial and the $L^{2r}(Q)$ norm of the conditional forward $L^r$ cost. For a forward step of cost $Z$, conditional Minkowski lets us treat the contributions separately. With $c(\mathrm{path})=(\E[Z^r\mid\mathrm{path}])^{1/r}$, conditional Jensen gives
\begin{equation}\label{eq:bridgecost}
 \left\|\big(\E[Z^r\mid X]\big)^{1/r}\right\|_{L^{2r}(\pi_f)}
 \le \norm{c}_{L^{2r}(\text{tilted path})}.
\end{equation}
This uses the fact that the tilted and reference paths have the same Gaussian bridge given $X$. We never condition the running time of a pilot on the quality of its answer.

\step{Nonrecursive work}
At each short step, \eqref{eq:pilotcost} bounds the combined $L^r$ cost of all candidates and estimates in \eqref{eq:Rstep} by $C_r n^a\T(B-k)$ for a fixed power $a$. This holds uniformly in the prefix and any fixed first candidate. It covers both generating the central reverse trial before selection and filling in the candidates after a local reverse trial. The estimates in \eqref{eq:A} and their partners cost at most $C_r(k+1)^a\T(B-k)$ per block, increasing $a$ if needed. The last step costs a bounded amount under either law by \cref{lem:coarse}, \eqref{eq:bridgecost} and the uniform moments of $\e^g$ under $\gamma$. Since
\begin{equation}\label{eq:discount}
 \T(B-k)/\T(B)\le \e^{-k/8},
\end{equation}
summing over $n_k=N_0(k+1)^2$ steps per full block gives a bound of $C_r(N_0)\T(B)$. In reverse, the past determines whether we reach a step, so a uniform conditional bound there suffices.

\step{The rare local records}
At a short step the local lemma gives reverse cost at most $C_r(1+D_r\T(B))$ in $L^r$ and forward conditional norm at most $P(w)+D_r\T(B)$ with all required Gaussian moments of $P$ uniformly bounded. Given the prefix, the same moments under the tilted transition $\e^g\D\gamma$ are bounded by H\"older. In reverse, selection of the local reverse branch has probability at most $C\e^{-\sqrt n/2}$. Its contribution to the $L^r$ cost is at most
\[
 C_r\e^{-\sqrt n/(2r)}(1+D_r\T(B)).
\]
The central reverse branch requests a local forward record with probability at most $C\e^{-cn}$ by \cref{lem:step}. We use fresh randomness for that record. Apply Cauchy--Schwarz to the request indicator and the conditional cost to power $r$. This gives at most $C_r\e^{-c_r' n}(1+D_r\T(B))$ because the selected candidate has density at most $\e^2$ relative to the reference.

For the forward bridge, with $p_I(w)$ the conditional probability of requesting the extra record, the conditional norm for this part at a fixed increment is at most
\[
 p_I(w)^{1/r}\,[P(w)+D_r\T(B)] .
\]
Its $L^{2r}$ norm under the tilted transition is at most $C_r\e^{-c_r' n}(1+D_r\T(B))$ by Cauchy--Schwarz. Here we used $p_I^4\le p_I$ and \cref{lem:step}. The bound is uniform in the prefix, so \eqref{eq:bridgecost} applies. The negative path satisfies the same estimates.

In particular the induction uses only $r$th moments of the recursive sampler. The higher moments belong to the conditional cost bound and to the Gaussian column work.

\step{Closing the induction}
The total contribution of the rare records to either norm is bounded by
\[
 b_r(N_0)(1+D_r\T(B)),\qquad
 b_r(N_0)\le C_r\sum_{k\ge0}N_0(k+1)^2
 \exp[-c_r'\sqrt{N_0}(k+1)]\ \longrightarrow\ 0.
\]
By \cref{lem:alloc} and \eqref{eq:relative} the full sampler has $L^r$ cost at most
\[
 \big[A_r(N_0)+C_r' b_r(N_0) D_r\big]\T(B)
\]
with $C_r'$ independent of $N_0$. The order of choices matters. First take $N_0$ large enough for the step estimates and for $C_r'b_r(N_0)\le1/2$. Next choose $c_r$ in \eqref{eq:tolerance} small enough for the local oracle tolerances. Finally choose $D_r\ge2A_r(N_0)$ large enough to cover \cref{cor:unit} as well. Induction on $\lceil N_0(B-1)_+\rceil$ proves \cref{thm:robust} and shows that the recursion tree is finite almost surely. At $\xi=0$, combining this bound with \cref{prop:lower} proves \cref{thm:main}.

\section{Precision and consequences}\label{sec:precision}
\subsection{A finite-resolution value oracle}
Which quantities can we round, and how many bits do we need? We first address oracle inputs and replies, allowing arbitrary precision in the rest of the computation.

\begin{corollary}[Rounded data and output]\label{cor:bits}
Let $f$ be $L$-Lipschitz. Suppose a fixed oracle on a dyadic grid returns values with absolute error at most $\eta$, represented by finite strings. Let the grid step be $a$. If
\[
 b=\eta+La\sqrt d\le c_r(1+d)^{-3}(1+B)^{-6},\qquad B\ge L^2,
\]
there is a sampler with $L^r$ query cost at most $D_r\T(B)$ whose output after any specified coordinate rounding has TV error at most $\e^{2b}-1$ relative to the same rounding of $\pi_f$. In particular for $0<\varepsilon<1$ one can use $O_r(1+\log d+\log(1+L)+\log(1/\varepsilon))$ fractional bits for both queries and replies and keep the sharp order in $L$.
\end{corollary}
\begin{proof}
Draw independent uniform $U_i$ on $[0,1]$ once. For each real input $x$ query the table at $q_i(x)=a\lfloor x_i/a+U_i\rfloor$. Conditional on $U$ this defines one fixed function $\widetilde f(x)$ uniformly within $b$ of $f(x)$. Applying \cref{thm:robust} gives a target whose density relative to $\pi_f$ lies in $[\e^{-2b},\e^{2b}]$. Mixing over $U$ and applying the same rounding map to both laws preserve the TV bound. Set $B=\lceil L^2\rceil$, impose $b\le\tfrac12\log(1+\varepsilon)$ as well as the stated tolerance, and allow each term in $b$ half the smaller bound.
\end{proof}

This controls the fractional bits. Unbounded coordinates and arbitrary offsets can still require arbitrarily many integer bits. We round both laws because any finite grid has probability zero under a continuous target. A transport distance would also allow us to compare rounded and real outputs directly.

\step{Internal arithmetic}
With a dyadic oracle and output grid we can make the ideal decisions by refining intervals until each comparison is settled. Take integer $B$ at entry, rational budgets and the deterministic pilot counts of \cref{sec:word} without its work cutoff. Generate uniforms and Gaussians progressively from independent random bits. The local and path thresholds use fresh continuous randomness, and independent uniforms determine acceptance and categorical draws.

Minima, maxima, clipping, finite sums and the orientation probabilities in \cref{lem:alloc} are continuous where used. The regularizer in $\rho_*$ avoids testing whether a variance vanishes. The radial boundary has measure zero under the Gaussian pair and any absolutely continuous change of that law. In a forward step with a fixed candidate, $y$ is fresh. In reverse, the pair has an absolutely continuous law before testing, even with a latent draw.

The subtlety is that every grid call uses the same shift $U$. Freeze all other random bits. For a fixed finite transcript of discrete choices and replies, the next real argument is determined without further access to $U$. There are only countably many such arguments, including those in nested calls. Almost surely none lands on a shifted grid boundary. The final point also has a density conditional on $U$, so output ties have probability zero. We can therefore cache replies and refine until every decision is settled. This gives almost sure termination, with no fixed limit on the number of bits. Below we give a construction with predetermined word lengths.

\subsection{Fresh bounded randomness in the oracle}\label{sec:random-oracle}
To limit the number of bits in a grid call, it helps to give each call its own random shift. We first show how to sample with an oracle of this kind. At $x$ let the oracle return a random scalar $Y(x)$ from a fixed measurable kernel, using fresh independent randomness conditional on the argument. For a $\sqrt B$-Lipschitz function $f_0$ assume
\[
              |Y(x)-f_0(x)|\le\xi\quad\text{almost surely at every }x .
\]
The effective log weight is $\bar f(x)=\log\E\exp(Y(x))$. We can sample from the corresponding tilt without evaluating $\bar f$.

\begin{proposition}\label{prop:random}
Under \eqref{eq:tolerance}, with a possible reduction of $c_r$, one can sample exactly from $\pi_{\bar f}$ with $L^r$ call cost $O_r(\T(B))$. In particular the law is exactly $\pi_{f_0}$ if the error is additive with a distribution independent of $x$.
\end{proposition}
\begin{proof}
For a random log weight $l$, the calculation uses $\bar l=\log\E\e^l$. This function lies within $\xi$ of the same Lipschitz function as the original replies. The sign matters. For $-l$ we must use $\log\E\e^{-l}$. Keep each raw reply with the record whose likelihood depends on it. A new operation calls the oracle afresh.

\step{Tilting one reply}
Fix the argument. If the reply $Y$ has support of diameter at most $2\xi$, draw a reference reply $Y_0$. Repeatedly propose an independent $Y'$, accepting it with probability
\[
                    \exp(Y'-Y_0-2\xi).
\]
Even conditional on $Y_0$, the accepted reply $Y^\star$ has density $\e^{Y-\bar l}$ relative to the original law. Each trial succeeds with probability at least $\e^{-4\xi}$, giving bounded cost in every fixed moment. The argument survives any scalar 1-Lipschitz transformation, including the pilot's softplus.

\step{Local operations}
In \cref{lem:coarse} set $F(u)=\log\int\e^{\bar l(u,v)}\,\D\gamma(v)$ and define $P_u$ using $\bar l$. We compare the two endpoints in the initial slope argument using this deterministic function $\bar l$. Column tests and scores still use raw replies, since the comparison with $l_0$ required only a pointwise error bound. In reverse, draw the column replies before biasing the signs. This gives the desired likelihood on the enlarged record.

The exchange test in \eqref{eq:exchange} needs more care. Draw $v\sim P_{U_i}$ and $v'\sim P_{U_0}$ as before, then obtain four conditionally independent replies. Use ordinary replies for the positive terms at $(U_0,v)$ and $(U_i,v')$. Use exponentially tilted replies for the negative terms at $(U_i,v)$ and $(U_0,v')$. The same uniform bound on differences at nearby inputs keeps the acceptance probability at most one. Its conditional mean equals \eqref{eq:exchange} with $\bar l$, since $\E\e^{-Y^\star}=\e^{-\bar l}$. Integrating out the four replies thus recovers the corrected latent law.

\step{Base sampler and pilot}
For the two signs in \cref{cor:unit}, Cauchy--Schwarz on the joint space and comparison with $f_0$ put the sum of the effective log normalizers in $[0,1+2\xi]$. Include independent ordinary replies $Y_x,Y_y$ in the base state and use weight $\exp(Y_x-Y_y)$. Given $x,y$, draw both path scores independently of these replies. In reverse, attach the replies after generating the endpoints. Their signed sum differs from the sum of the effective potentials by at most $4\xi$, so multiply the score and reverse mass by $\e^{4\xi}$. Integrating over the replies gives the desired first marginal.

The pilot works because the random softplus $\log(1+\e^{Y-a})$ has effective potential $\log(1+\e^{\bar f-a})$. The base sampler thus implements the exact kernel. To label $x$, tilt a reply by $1+\e^{Y-a}$ using the construction above on the softplus. Under this bias the conditional mean of $1/(1+\e^{Y-a})$ is $1/(1+\e^{\bar f-a})$. For the initial bracket, one ordinary reply at $G$ suffices up to the allowed perturbation. This proves \cref{prop:pilot} in the new setting.

\step{Paths and final assembly}
Use the effective log integral of the raw oracle on the positive path and that of the negated oracle on the other path. The Gaussian semigroup identities and normalized increment estimates still hold. Each latent draw calls the same sampler with a smaller budget. In \cref{sec:assembly} take
\[
 C(\beta)=\log\E_{G,Y}\e^{\beta Y(G)}
             +\log\E_{G,Y}\e^{-\beta Y(G)} .
\]
Its increments differ by at most $4\xi$ from those for $f_0$. Multiply raw replies by the indicated signed coefficients before using the pilots. As in the base case, include ordinary endpoint replies, use weight $\exp(Y_x-Y_y-A)$ and allow an extra log loss of $4\xi$. For \eqref{eq:relative}, take the two effective tilted marginals and $P_A$ in product, then attach ordinary replies conditionally. Given the endpoints and the array, the score is independent of the two replies. This preserves the second moment bound.

The extra work is a bounded number of tilted replies per local experiment or label and a bounded number of calls per base state. Their conditional moments are uniformly bounded, so the induction in \cref{sec:assembly} uses the same order of choices for the constants.
\end{proof}

\subsection{Predetermined word lengths for the full sampler}\label{sec:word}
For an integer $b\ge0$, write $[X]_b$ for rounding to the nearest point of $2^{-b}\mathbb Z^d$, breaking ties by a fixed rule. Oracle replies can be relatively coarse. The internal arithmetic must also resolve the many random choices the algorithm makes between calls.

\begin{theorem}[Finite arithmetic]\label{thm:word}
Fix $1\le r<\infty$ and supply $B=\max(1,\lceil L^2\rceil)$. Given $d,B,r$ and $0<\varepsilon\le1/2$, one can choose a finite dyadic input grid, a dyadic reply format and an absolute error tolerance using
\[
 w_{\rm ext}=O_r(1+\log(d+1)+\log(1+L)+\log(1/\varepsilon))
\]
bits per input coordinate and per reply, including integer bits. One algorithm works for every $L$-Lipschitz $f_0$ with $|f_0(0)|\le1$ and every fixed table in this format within tolerance of $f_0$ on the grid. Given table access it samples within TV $\varepsilon$ of $[X]_b$ for $X\sim\pi_{f_0}$, with internal words of
\[
 w_{\rm int}=O_r(1+B+\log(d+1)+\log(1/\varepsilon)+b)
\]
bits. Its number of calls satisfies
\[
       \norm N_{L^r}=O_r(\T(B)),\qquad
       N=O_r(\T(B)\varepsilon^{-1/r})\quad\text{on every run}.
\]
With indexed storage, the $L^r$ norm of bit work outside the oracle is at most $\T(B)$ times a polynomial in $d,w_{\rm int}$ for fixed $r$.
\end{theorem}
The table can be evaluated on demand. We exclude its construction and evaluation from the bit count. The bound at zero limits the range of replies. An arbitrary constant offset would require unbounded range, but a known offset can be removed before encoding.

\begin{proof}
We count operations on both addresses and operands. It suffices to work at integer order $r_0\ge r$, which we denote by $r$ in the proof. This bounds the requested norm and gives a sufficient cap since $1/r_0$ is no larger than the requested exponent. All polynomial degrees are fixed at this order. Round $\varepsilon$ down to a power of two within a factor of two. The mesh and reply tolerance then depend only on the supplied parameters.

\step{Independent rounding of each call}
Fix a sufficiently small rational $c_r>0$. For the tolerance $\xi_*$ below, take the reply error $\eta$ and grid step $a$ to be the largest powers of two at most $\xi_*/2$ and $\xi_*/(2\sqrt{Bd})$, respectively. Then
\[
    \xi=\eta+La\sqrt d
    \ \le\ \xi_*:=\min\{c_r(1+d)^{-3}(1+B)^{-6},\ \varepsilon/16\}.
\]
We can choose these powers by squared rational comparisons and use the known upper bound $\xi_*$ throughout. At each call draw fresh independent $U_j$ uniform on $[0,1]$ and query the table at $q_j(x)=a\lfloor x_j/a+U_j\rfloor$. Each grid comparison now has its own random threshold. By \cref{prop:random} the ideal sampler produces the effective tilt, within TV $\e^{2\xi}-1\le\varepsilon/4$ of $\pi_{f_0}$. Until we bound the required range, extend the table outside it by any valid dyadic approximations.

\step{Choosing cutoffs and loop counts}
In each experiment of \cref{lem:coarse}, draw an independent cutoff radius uniformly on $[16\sqrt d,17\sqrt d]$. Fix $J_0=10^5\cdot289d$ and choose $i_{\max}$ using $17\sqrt d$. Use the same cutoff law in both directions. In reverse, generate the pair before revealing the radius. The smallest radius suffices for the exterior estimates and the largest for the interior estimates. A single sufficiently small $c_*$ works throughout. In particular, we may bound $R^2$ by $289d$ in the initial slope estimate.

The pilot needs integer loop counts that we can determine exactly. Start with the bracket $[Y(G)-8L'^2,Y(G)+9L'^2]$, where $L'^2=\max(1,B')$ at budget $B'$. This gives the required coverage and width $17L'^2$. Later widths are rational multiples of the initial width.

For a length proportional to $(1+L')\exp(u)$, take $u=L'^2/8$ or $L'^2/8-\lambda w$ at search width $w$. Round up $L'$ only in the prefactor. Keep $L'^2$ exact in $u$ and use $2^{\lceil su\rceil}$ for the exponential, choosing a rational $s$ between $\log_2\e$ and $\log_2\e+1/(1+B)$. This costs at most a constant factor. Handle the other ceilings with rational arithmetic, rounded integer logarithms and sufficiently large fixed integer constants. For example, a median with failure probability $\e^{-n^2}/2$ uses a fixed multiple of $n^2+1$ runs. The pilot tolerances are rational. At the last bracket clip at a fixed rational number between zero and $(1+\e^W)^{-1}$ and at its reflection about one half. Here $W$ is the stopping width in \cref{sec:pilot}. These choices preserve the bounds there.

In block $k$ a recursive call reduces the budget by $k+i/n_k$ for $1\le i\le n_k$. Along a branch the decrements sum to at most $B$ and each is at least $1/N_0$. The logarithm of the product of the denominators is at most $\sum_{\rm edges}(\log N_0+2\log(k+1))=O_r(B)$. Thus $O_r(1+B)$ bits suffice to store exact rational budgets and test for the last step. The local grid indices and loop counts need $O_r(1+B+\log(d+1))$ bits. We never have to decide which side of an integer a nearly integral transcendental number lies on.

\step{Total work before truncation}
Charge one extra unit per attempt, kernel step, candidate, local experiment and trial for a tilted reply. In \cref{lem:alloc} also charge the full block size $n_j$, even on immediate failure. The $L^r$ norm of the resulting count is still $O_r(\T(B))$. The extra block charge contributes at most $\sum n_j^r W_j$ to the bound for one attempt. The new local charges have bounded geometric moments or cost at most one unit per stage. The polynomial bounds for the pilots and nonrecursive arrays already cover their extra charges. Each recursive call includes its own charges, so its coefficient remains bounded by a constant times $b_r(N_0)$ and the same induction applies.

Cap the count at an integer $Q\asymp_r\T(B)\varepsilon^{-1/r}$, rounded up as above. Choose the constant so that Markov's inequality bounds the overflow probability by $\varepsilon/4$. If a geometric draw of $j$ would take the charge past $Q$, stop drawing. Return the zero grid point on overflow. In finite arithmetic, use the same fallback for an out-of-range index or intermediate value, an unsafe denominator or an invalid elementary operation. Fix a tie rule. Allow twice the magnitude bounds below and guard positive divisors at half their lower bounds. These rules define the calculation even after an error. We couple it to the capped real calculation up to the first decision that differs.

\step{Range of coordinates and replies}
Put $H=(d+2)(Q+2)$, so $\log H=O_r(1+B+\log(d+1)+\log(1/\varepsilon))$. For any fixed $a_0>0$, we claim that except on an event of probability at most $H^{-a_0}$, the magnitudes of all arguments and replies before the cutoff are polynomial in
\[
                     d,\quad 1+B,\quad \log H.
\]
Bound every primitive Gaussian coordinate by $C\sqrt{\log H}$. There are polynomially many such coordinates in $H$, and we may choose $C$ depending on $r,a_0$. Each local level uses $O(d+1)$ columns, rotated or projected with bounded coefficients. Before testing, a reverse proposal is a rotation of these data once we fix the signs, or a Gaussian with covariance $3I/2$. A reverse endpoint is a sum of such vectors or ordinary Gaussians with coefficients of magnitude at most one. The number of terms is polynomial in $1+B$. A forward bridge adds a projection of these increments. The number of short steps and candidates per step is polynomial in $1+B$.

Each recursive sampler returns a latent point in its own standardized coordinates. Once the discrete choices are fixed, its own Gaussian inputs determine that point. The parent potential affects which point is selected.

A pilot chain can run for a long time. To bound every position at once, take pilot budget $B'$ and set $s=1/\max(1,B')$, $c=(1+s)^{-1}$. Starting at a standard Gaussian, the chain updates by
\[
 X_{t+1}=cX_t+c\sqrt{s}\,G_t+\sqrt{sc}\,W'_t.
\]
Here $G_t$ is a fresh Gaussian and $W'_t$ is the standardized output of \cref{cor:unit}, hence an endpoint of the accepted reverse trial. In an interior trial each coordinate of $m_i^{-1/2}\sum_j\epsilon_j V_j$ is bounded in magnitude by $\sqrt{m_i}$ times the largest absolute column entry. Inverting the rotation adds at most one more Gaussian coordinate in magnitude. The exterior trial simply rescales a Gaussian. On the event above we thus have $\norm{W'_t}_\infty\le C(1+\sqrt d)\sqrt{\log H}$ at every completed step. This bound holds for every selection, even though $X_t$ influences the choice. Summing the geometric series with $1/(1-c)=1+\max(1,B')\le1+B$ gives
\[
 \norm{X_t}_\infty\le \norm{X_0}_\infty+
 C'(1+B)(1+\sqrt d)\sqrt{\log H}.
\]
The same bound covers failed bracket searches. A partially completed step uses the same bounded shift and local constructions. We need no independence after selection.

The $O_r(1+B)$ nested translations into the original oracle have scale factors of magnitude at most one. They add only polynomially bounded terms. Pad the coordinate range by one and call its bound $R_{\rm ext}$. The normalization at zero bounds the absolute replies by $1+\sqrt{Bd}\,R_{\rm ext}+\eta$. Both ranges, together with the required fractional bits, fit $w_{\rm ext}$. Check the range before reading each entry.

\step{Internal sensitivity}
Take a dyadic unit at most $u=(2^bH)^{-C_0}$ with $C_0=C_0(r)$ sufficiently large. Up to the first discrete disagreement, couple the two runs using common uniforms and their binary midpoint approximations at this precision. For Box--Muller generation, exclude uniforms within $H^{-C_2}$ of either endpoint. For large enough $C_2$ this costs at most $H^{-a_0}$ in probability. With guard bits the primitive Gaussians then have errors at most $\operatorname{poly}(H)u$. Clip rounded contraction coefficients to $[-1,1]$. We show that the same error bound holds for all decision statistics.
\begin{enumerate}
\item \emph{Coordinates.} Evaluate square roots of positive rationals and angular steps directly. Nonzero deterministic denominators and positive step parameters are at least $H^{-O_r(1)}$. Compare radii using norms or squared norms. For fixed discrete choices the sampling coordinates are affine in the primitive normals. Each path, projection or arc uses polynomially many terms with polynomially bounded coefficients. In a pilot update, $W'_t$ is independent of the numerical value of $X_t$ once the choices and normals are fixed. Since $c\le1$, the maximum coordinate error satisfies $e_{t+1}\le e_t+\operatorname{poly}(H)u$. Over $Q$ steps this still gives $\operatorname{poly}(H)u$. Nested calls compose evaluation points by translations and scalings of magnitude at most one. No oracle reply becomes a multiplier of a generated point.
\item \emph{Replies and pilots.} All signed scalings of a fixed reply have magnitude at most one. The softplus in the unit pilot kernel has slope at most one. One initial reply and rational shifts determined by the decisions give the offset. Taking medians and clipping cannot increase the maximum error. The final logit acts on a fixed compact subinterval of $(0,1)$. Pilot estimates enter scores or clipped arrays, so logit derivatives do not multiply through the recursion. Divisors in local differences are bounded below by inverse polynomials in $H$.
\item \emph{Likelihoods.} Add log likelihoods for products. Use log-sum-exp for sums of positive weights and normalized or capped exponentials for probabilities. Log-sum-exp is 1-Lipschitz in the maximum norm. This handles $\log\cosh$, normalized candidate probabilities and local mixtures. Record lengths, log weights and intermediate sums are polynomial in $H$.
\item \emph{Sign choices.} In \cref{lem:alloc} write $M_{i,j}=\E_{\rm signs}(\sum_{l=i}^m\epsilon_l d_l)^j$ for $0\le j\le p$, starting with $M_{m+1,j}=\one_{\{j=0\}}$. Odd moments vanish and
\[
 M_{i,j}=M_{i+1,j}+\sum_{\substack{2\le l\le j\\ l\ {\rm even}}}
                \binom jl d_i^l M_{i+1,j-l}.
\]
The bound $|M_{i,j}|\le(\sum_l |d_l|)^j$ makes the moments polynomial in $H$. Write $E_j$ for the maximum absolute error at degree $j$. The key is that the term of the same degree has coefficient one. Each $d_i$ has error at most $\operatorname{poly}(H)u$. Summing over $m\le Q$ positions therefore gives $E_j\le m\,\operatorname{poly}(H)(u+\sum_{q<j} E_q)$. Induction up to the fixed degree $p$ yields $E_j\le\operatorname{poly}(H)u$.

Given a prefix sum $s$, the two sign masses are proportional to $m^{-p}\E_{\rm signs}(s\pm d_i+\sum_{l>i}\epsilon_l d_l)^p+m^{-p/2}$. Evaluate these by the binomial formula. Compute $\rho_*$ directly from the initial moment and the realized difference to avoid a long product of probabilities. The regularizer $m^{-p/2}$ gives an inverse polynomial lower bound on the conditional denominators. The orientation density and $W_j$ have such bounds up to the cutoff as well. In the final test, cap $T/\bar S$ at $3n_j$ on the log scale. A positive increment requires a positive $Y_i$, hence $T/\bar S<\e n_j$. The cap preserves the ideal probability and stabilizes the calculation even when the increment vanishes.
\end{enumerate}
Minima, maxima and clipping are continuous, so ties here require no branch decision. Clip probabilities to $[0,1]$. Binary range reduction, power series on compact intervals and bisection for square roots take polynomial time in $w_{\rm int}$ with a constant factor of guard bits. For logarithms on $[1,2]$ use the series of $2\operatorname{arctanh}((x-1)/(x+1))$. Angles are bounded. In normalized exponential sums, compare the log arguments to a cutoff before evaluating the exponential and discard terms below the local absolute tolerance.

\step{Coupling the decisions}
Each grid index uses a fresh uniform. Conditional on the past, the floor can change only if the ideal shifted argument lies within $\operatorname{poly}(H)u/a$ of an integer. This has probability at most twice that distance, and $1/a$ is polynomial in $H$. The random radii, column cutoffs, short-step triggers, acceptance coins and categorical draws likewise use fresh uniforms. Their thresholds have densities bounded by a polynomial in $H$. The same comparisons generate uniform indices.

As long as the histories agree and remain in range, a discrepancy requires a near-boundary event. Bound each event conditional on the past alone, dropping restrictions on future randomness. A union bound over the polynomial number of tests costs at most $H^{-a_0}$ in probability for large enough $C_0$, in addition to the range exceptions.

For the last rounding step, consider the untruncated ideal output. Each coordinate has density at most $C(1+\sqrt B)\exp(CB)$, a polynomial bound in $H$. Indeed, condition on the other coordinates and compare the potential on this slice with its value at zero. The density is bounded by
$\phi(t)\e^{\sqrt B|t|+2\xi}/\E\e^{-\sqrt B|G|}$ for $G$ standard normal. Within range there are at most $2^b\operatorname{poly}(H)$ rounding boundaries. A union bound using the untruncated law for successful runs adds at most $H^{-a_0}$ to the probability of output disagreement. Thus the probability that a decision or the rounded answer differs from the capped ideal run is $O_r(H^{-a_0})$. For $a_0>r+5$ this is at most $\varepsilon/4$ by $Q\gtrsim_r\varepsilon^{-1/r}$ and the choice of constants, as required for the TV budget. Both runs charge at most $Q$, so disagreements add at most $O_r(Q^r H^{-a_0})$ to the $r$th moment of the augmented count.

Each recursive call returns just the required point or summary, then releases its scratch space. For a block of length $n_j$, the suffix recursion, sign draws and block tree use $O_r(n_j)$ arithmetic operations against a charge of $n_j$. Each charged unit therefore costs at most a polynomial in $d,w_{\rm int}$, including address arithmetic. The moment bound for the augmented count proves the claimed bit complexity.
\end{proof}

\subsection{Gaussian references and reward tilting}
To handle $X=m+AG$ with $G\sim\gamma$, tilt the Gaussian input. If $f$ gives a map $u\mapsto f(m+Au)$ with known Lipschitz bound $L_A$, the exact query bound is $D_r\T(L_A^2)$ even for rank-deficient $A$. Applying the change of variables in both directions gives a sharp dimension-uniform query order of $\T(\eta G^2)$ as $\eta G^2\to\infty$ for the restricted Gaussian oracle with weight $\exp(-V(x)-\norm{x-y}^2/(2\eta))$ and $G$-Lipschitz $V$.

The same argument applies to a fixed generator $X=\mathcal G(Z)$ driven by Gaussian noise. Set $f=r\circ\mathcal G$ for a terminal log reward $r$. Drawing the tilted noise and applying $\mathcal G$ gives the reward-weighted output law. Each query can require a full run of the generator and reward function. We need a known global bound on $\Lip(r\circ\mathcal G)$, which may be difficult to obtain for a trained network. Taking the identity generator recovers the lower bound.

\subsection{Scope}
The minimax result determines the exponential rate and polynomial factor. The local proposal, pilot confidence levels and recursion threshold can still give very large constants. For $L=1$ we use the separate implementation in \cref{sec:thin}. The leading multiplicative constant in $C_0(L)$ remains open.

\section{The explicit sampler at unit Lipschitz bound}\label{sec:pool}
We prove \cref{thm:explicit} in two stages. Starting with 64 columns gives a bound of 285 evaluations and lets us analyze complete blocks. In \cref{sec:thin,sec:fastcost} we test one record before committing to the rest of the block. With 48 initial columns and new parameters, the bound falls to 164. Throughout this part $B$ counts anchors.

\subsection{The pool and the rejection rule}
Fix $B=16$, $h=4.9$ and $C=\e^h$. Under $\pool$ the pool $z=(x,y_1,\ldots,y_B)$ consists of independent standard Gaussians. Write
\[
 H=f(x)-\log\Big(\tfrac1B\sum_{j=1}^B \e^{f(y_j)}\Big),\qquad
 T=(\e^H-C)_+,\qquad Z=\E_\pool\e^H\ge1 .
\]
Independence and Jensen's inequality for the reciprocal give the last inequality. After normalization, $\e^H\D\pool$ has first marginal $\pi_f$. We sample the capped weight $\min(\e^H,C)$ directly and reserve a separate trial for the excess $T$.

\step{Leave one out}
Each of the $B+1$ vectors can play the role of the candidate. Let $p_i$ denote the fraction of the total exponential weight carried by vector $i$. When this vector comes first, $\e^H$ equals $t_i=Bp_i/(1-p_i)$. The capped weights share a single budget,
\begin{equation}\label{eq:cap}
 \sum_i\min(t_i,C)\le C+B^2/C .
\end{equation}
If every $p_i\le1/2$, the sum is at most $2B$. Otherwise set $p=\max p_i$ and $u=Bp/(1-p)>B$. The remaining terms contribute at most $B(1-p)/p=B^2/u$. Since $\min(u,C)+B^2/u\le C+B^2/C$, the bound follows. Only the heaviest vector can have $t_i>C$.

\step{What a record must do}
At a fixed pool we draw a record from its forward law $F_z$ and compute a positive score $S$. We need a lower bound on its expected logarithm,
\begin{equation}\label{eq:unitlog}
   \E[\log S\mid z]\ \ge\ \log T(z)\qquad(H>h).
\end{equation}
The score consists of a constant $K_P=4.5$ and nonnegative terms $K_c R_c$. For each term a reverse experiment samples the joint measure $R_c\D\pool\,\D F_z$. Its mass is at most one, with any shortfall assigned to rejection. We defer the construction to \cref{sec:ucol} and first show why \eqref{eq:unitlog} suffices to sample the tail exactly.

\subsection{Nonnegative increments on blocks}\label{sec:udyad}
Use $n_j=48\cdot2^j$ for $j\ge0$, $b_0=0.976$ and $b_j=b_{j-1}+\Delta_j$. In units of $10^{-3}$ the first thirteen increments are
\[
 45,\ 35,\ 29,\ 25,\ 23,\ 22,\ 21,\ 27,\ 23,\ 19,\ 16,\ 13,\ 9 .
\]
Thereafter $\Delta_{j+1}=2^{-1/5}\Delta_j$. Set $a=1.344>\lim_j b_j$. On a pool with $T>0$ form independent scores $S_i$ and put
\[
 Y_i=(a+\log S_i-\log T)_+,\qquad g_j=\min(1,\overline Y/b_j)
\]
on each block of size $n_j$. At level zero set $G_0=I_0=g_0$. On larger blocks use the given order to form the halves and put
\[
 A_j=\tfrac12(G_{j-1}^{\rm left}+G_{j-1}^{\rm right}),\qquad
 I_j=(g_j-A_j)_+,\qquad G_j=A_j+I_j .
\]
By construction $\E[Y_i\mid z]\ge a$ and $g_j\le G_j\le1$. The law of large numbers therefore gives $G_j\to1$ almost surely. Taking expectations and telescoping over the two halves gives
\begin{equation}\label{eq:uinc}
   \sum_{j\ge0}\E[I_j\mid z]=1 .
\end{equation}
The component masses have finite sum, so $\E_\pool\E[S\mid z]<\infty$ and the scores are integrable.

\step{Orientations}
Before reordering, the proposal density relative to the pool and independent forward records is proportional to $\bar S$. At $j=0$ keep the order and set $\rho_*=1$. Otherwise let $m=n_j/2$, pair positions $i,i+m$ and write $D$ for the absolute difference between the half averages. Given the unordered pairs, the swaps are fair because $\bar S$ is invariant under them. To favor larger differences we redraw the swaps with density
\[
 \rho_*=\frac{D^p}{\E_{\rm swaps} D^p},\qquad
 p=p_j=\begin{cases}
 2&1\le j\le7,\\4&8\le j\le13,\\6&14\le j\le16,\\8&j\ge17.
 \end{cases}
\]
Reject if the denominator vanishes. To draw the swaps, set $d_i=Y_i-Y_{i+m}$ and consider the signed sum $\sum_i\epsilon_i d_i$. A backward pass computes the even moments through order $p$ of each suffix by binomial expansion. A forward pass chooses each sign with weight equal to the conditional $p$th moment given the prefix and that sign. The two passes cost $O(mp^2)$ arithmetic operations.

\begin{lemma}\label{lem:udyad}
For the new order, $I_j\le W_j\bar S\rho_*/T$ with
\begin{align}
 W_0&=\e^{a-1}/b_0,\nonumber\\
 W_j&=\frac{\e^{a-p}(p-1)^{p-1}(p-1)!!}
 {2 b_{j-1}\,m^{p/2}(2\Delta_j)^{p-1}}\qquad(1\le j\le17),\label{eq:uw}\\
 W_{j+1}&=2^{-2.6}W_j\qquad(j\ge17).\nonumber
\end{align}
In particular $\calW=\sum W_j<1.6$, $\sum n_j W_j<159$ and $\sum n_j^2 W_j<\infty$.
\end{lemma}
\begin{proof}
At level zero use $\e^u\ge\e u$ and $S_i/T\ge \e^{1-a}Y_i$. At a larger level write $b=b_{j-1}$, $\Delta=\Delta_j$, and let $U\le V$ be the two half averages. The increment can be positive only if $U<b<V$. In that case
\[
 I_j\le\left(\min\left(1,\frac{U+D/2}{b+\Delta}\right)
                    -\frac{1+U/b}{2}\right)_+
       \le\frac{(D-2\Delta)_+}{4b}.
\]
The expression inside the positive part increases with $U$ up to $U=b+\Delta-D/2$ because $\Delta<b$, then decreases. In particular, a zero denominator in the swap rule forces the increment to vanish.

For $t\ge0$, $(t-c)_+\le (p-1)^{p-1}t^p/(p^p c^{p-1})$. Expanding the even moment of the signed sum and comparing with the same sum with Gaussian coefficients gives
\begin{align*}
 \E_{\rm swaps}D^p
 &\le (p-1)!!\,m^{-p/2}\,\frac1m\sum_{i=1}^m |d_i|^p\\
 &\le (p-1)!!\,m^{-p/2}\,2\e^a(p/\e)^p\,\bar S/T .
\end{align*}
The second line uses $|d_i|^p\le Y_i^p+Y_{i+m}^p$ and $y^p\le (p/\e)^p\e^y$ for $y>0$. Substitution proves \eqref{eq:uw}. In the geometric tail we freeze $b_{j-1}$ at $b_{16}$, which can only enlarge the bound. Summing the finite part and the geometric series gives the three estimates. \Cref{sec:ucost} describes the numerical check.
\end{proof}

\subsection{One complete attempt}\label{sec:ufull}
At the start of each attempt choose a component with the masses below, normalized by their sum $M$. Repeat independently until acceptance.
\begin{enumerate}
\item With mass $(C+B^2/C+K_P\calW)/(B+1)$, draw the ordinary pool and evaluate every vector. Draw a point uniformly on an interval of length $C+B^2/C+K_P\calW$. Assign length $\min(t_i,C)$ to immediate acceptance of vector $i$. If $t_i>C$, reserve a further length $K_P\calW$ for a plain tail trial with that vector first. Reject on the unused part. In a plain trial choose $j$ with weights $W_j$ and draw $n_j$ forward records.
\item For each other component $c$ use mass $K_c\calW$. Perform its reverse experiment to produce the pool and a marked record. Require $H>h$ and all gates for that term. Choose $j$ proportionally to $W_j$, insert the mark in a uniform slot among $n_j$ slots and fill the rest with independent forward records.
\item In either tail case apply the orientation rule, compute $I_j$ in the resulting order and accept the first vector $x$ with probability $I_jT/(W_j\bar S\rho_*)$.
\end{enumerate}
When moving a candidate to the front, randomly permute the remaining anchors. By exchangeability and \eqref{eq:cap}, immediate acceptance contributes weight $\min(\e^H,C)/M$ relative to $\pool$. At level $j$ the tail proposal before swaps has density $W_j\bar S\one_{\{H>h\}}/M$ relative to $\pool F_z^{\otimes n_j}$. The plain trial contributes $K_P$, and the uniform location of the mark averages every other term over the slots. Reordering multiplies this density by $\rho_*$. By \cref{lem:udyad} the acceptance probability is valid. Summing over levels using \eqref{eq:uinc} gives tail weight $T/M$. Thus each attempt succeeds with probability $Z/M$ and returns a draw from $\pi_f$ on success.

\section{The record}\label{sec:ucol}
\subsection{Following a random arc from an anchor to the candidate}
Choose $y$ uniformly from the $B$ anchors. The arc runs for time $t=\pi/2$, with position and velocity
\[
 z(\theta)=y\cos\theta+x\sin\theta,\qquad
 w(\theta)=x\cos\theta-y\sin\theta .
\]
At any fixed angle this rotation preserves the independent standard Gaussian laws under the reference pool. Divide $[0,t]$ into $J=128\lceil32\sqrt d\rceil$ equal intervals and choose one uniformly. At each refinement choose either half with equal probability. Let $\theta_i$ be the midpoint at level $i\ge0$ and set
\[
 h_i=\frac{t}{2J\cdot 2^i},\quad
 m_i=60\cdot4^i+4,\quad \sigma_i=\sqrt{m_i-1}\sin h_i,
 \quad r_i=\sqrt{m_i}\sin h_i .
\]
Let $b_i'$ be an independent $d$-dimensional Brownian motion sampled at times $\sigma_0^2-\sigma_i^2$, so $b_0'=0$. These times are increasing since
$\sigma_{i-1}^2-\sigma_i^2=\sin^2 h_i(9-4(m_{i-1}-1)\sin^2 h_i)>0$.
Set $U_i=\cos h_i\,z(\theta_i)+b_i'$ and $w_i=w(\theta_i)$. All probes at level $i$ have scale $r_i$, with
\begin{equation}\label{eq:scale}
 \frac{0.001}{\sqrt d}\le r_i\le\frac{0.0016}{\sqrt d}.
\end{equation}
These bounds follow from $4096\sqrt d\le J\le4224\sqrt d$ and $\sin u\ge0.99u$ on $[0,h_0]$.

For a standard Gaussian $G$, write $F_i(u)=\E f(u+\sigma_i G)$. The proof uses $F_i$ to define a slope that the sampler never has to compute,
\[
 v_i=\frac{F_i(U_i+\sin(h_i)w_i)-F_i(U_i-\sin(h_i)w_i)}{2h_i}.
\]
Given the pool and anchor, the slopes form a martingale. Averaging over the next Brownian increment turns $F_{i+1}$ into $F_i$. Averaging over the two halves then cancels the value at their common endpoint and recovers the parent slope. Since $|v_i|\le R=(\norm x^2+\norm y^2)^{1/2}$, we can average over the initial interval and the choice of anchor. The endpoint differences telescope, giving
\begin{equation}\label{eq:slope}
 t\,\E[v_0\mid z]\ge f(x)-B^{-1}\sum_j f(y_j)-2\sigma_0\sqrt d
 \ge H-2\sigma_0\sqrt d .
\end{equation}

\subsection{Balanced signs}
At a given level write $m=m_i$, $U=U_i$, $w=w_i$. Draw a uniform balanced sign vector $\epsilon\in\{-1,1\}^m$ with exactly $m/2$ plus signs, and independent $G_j\sim\gamma$. Set
\begin{align*}
 V_j &= G_j-\frac{\epsilon_j}{m}\sum_k\epsilon_k G_k
                       +\frac{\epsilon_j}{\sqrt m}w,\qquad
 A_j=\frac{f(U+r_i V_j)}{h_i\sqrt m},\\
 T_\delta&=\frac{1}{\sqrt m}\sum_j\delta_j A_j,\qquad
 T_i^{\rm col}=T_\epsilon,\qquad
 \rho_{i,\lambda}=\frac{\e^{\lambda T_\epsilon}}
 {\E_{\delta}\e^{\lambda T_\delta}} .
\end{align*}
In the denominator we average over uniform balanced $\delta$ with the columns fixed. Balance makes the statistics invariant under a common shift of the $A_j$. Each column costs one evaluation. By orthogonal projection, the $V_j$ have the law of independent standard Gaussians conditioned on $\sum\epsilon_j V_j/\sqrt m=w$. Fix the arc, pool, anchor, jitter and patterns $\epsilon,\delta$. With $c=\epsilon\cdot\delta/m$,
\[
   \E_G T_\delta=c v_i,\qquad
   \Prob(T_i^{\rm col}\le v_i-u)\le \e^{-u^2/2}\quad (u\ge0).
\]
The mean follows from balance and the marginal column means $\epsilon_j w/\sqrt m$ and variances $1-1/m$. For the tail bound, $A_j$ is 1-Lipschitz in $V_j$ and the projection is a contraction, so Gaussian concentration applies. We draw fresh columns at each level and reuse them for every $\rho$ and for the gate $T_i^{\rm col}$ at that level.

\begin{lemma}\label{lem:col}
At a level with $4\mid m$, condition on the arc, pool, anchor, jitter and $\epsilon$. For $\lambda\ge0$ and $m_*=m^2/(m+2)$,
\[
 \E\log\rho_{i,\lambda}\ge
 F(m,\lambda,v_i):=\lambda v_i-\lambda^2/2-
                         \frac{\lambda^2 v_i^2}{2(m_*+\lambda^2)} .
\]
\end{lemma}
\begin{proof}
For real $u$ the statistic $T_\delta-uT_\epsilon$ is $\sqrt{1+u^2-2cu}$-Lipschitz in the original Gaussian columns. Write $M_m(s)=\E_\delta\e^{s c}$. Center the sign statistics at $uT_\epsilon$ in both numerator and denominator. Jensen's inequality for the log denominator and the Gaussian moment generating function bound give
\[
 \E\log\rho_{i,\lambda}
 \ge \lambda v_i-\tfrac12\lambda^2(1+u^2)
             -\log M_m(\lambda v_i-\lambda^2 u).
\]
We claim $\log M_m(s)\le s^2/(2m_*)$. Write $m=4l$. Then $c=J'/l$ with probabilities proportional to $\binom{2l}{l+j}^2$, $-l\le j\le l$. For $j\ge0$ the ratio of successive probabilities is
\[
 \left(\frac{l-j}{l+j+1}\right)^2\le
       \exp\{-4(j+1/2)/(l+1/2)\}.
\]
Hence $|J'|$ is stochastically dominated by the absolute value of a lattice Gaussian on $\mathbb Z$ with parameter $\tau^2=(l+1/2)/4$ and weights proportional to $\e^{-j^2/(2\tau^2)}$. Its moment generating function is at most $\e^{s^2\tau^2/2}$ at $s$. Completing the square leaves a periodized Gaussian whose nonnegative Fourier coefficients place its maximum at zero. By symmetry the comparison applies to $\cosh$, proving the claim since $\tau^2/l^2=1/m_*$. Taking $u=\lambda v_i/(m_*+\lambda^2)$ yields the lemma.
\end{proof}

\subsection{The mixture and its stopping rule}
At level zero the score starts with
\[
  S^{(0)}=4.5+0.85\,\rho_{0,2.55}+0.012\,\rho_{0,4.65}.
\]
Continue if $T_0^{\rm col}>7.1$. Whenever we reach a level $i\ge1$, set
\begin{equation}\label{eq:refine}
 s_i=3.5\cdot2^{i-1},\quad \lambda_i=1.15s_i,\quad
 \kappa_1=0.0014,\qquad \kappa_{i+1}=\kappa_i\e^{-s_i^2/2}.
\end{equation}
Add $\kappa_i(1+\rho_{i,\lambda_i})$ and continue only if $T_i^{\rm col}>2.8s_i$ and $R>3.4s_i$. Write $S$ for the sum of all terms reached. The radius rule makes this a finite sum at every fixed pool.

\begin{proposition}\label{prop:record}
This score satisfies \eqref{eq:unitlog}.
\end{proposition}
\begin{proof}
Suppose we reach level $i\ge1$. Condition on the history up to the choice of arc and jitter at this level, before drawing its columns. We claim that the logarithm of the sum of all terms from this level onward has conditional expectation at least
\begin{equation}\label{eq:affine}
    \log\kappa_i+s_i v_i-0.7s_i^2 .
\end{equation}
We work backwards from the radius cutoff. If $v_i\le0$, the plain term suffices. For $0\le v_i\le3.4s_i$ apply \cref{lem:col}. Since $m_*\ge240\cdot4^{i-1}$, the loss $s_i v_i-F(m_i,\lambda_i,v_i)$ is convex in $v_i$ and less than $0.7s_i^2$ at both endpoints.

If $v_i>3.4s_i$, the radius permits another step and the gate passes with probability at least $p=1-\e^{-0.18s_i^2}$. The next half and Brownian increment are independent of the gate, so the next slope still has conditional mean $v_i$ after we learn the outcome. Keep only the later terms on continuation and the plain term on stopping. After subtracting $\log\kappa_i$, we obtain the lower bound
\[
     p(2s_i v_i-3.3s_i^2)\ge s_i v_i-0.7s_i^2 .
\]
It suffices to check the inequality at $v_i=3.4s_i$ since the left side has greater slope.

Put $s=2.115$, $q=2s/\pi>1$, and
\[
     B_0=(q-1)\log(q-1)-q\log q-(q-1)h .
\]
At level zero our target lower bound is $s v_0+B_0+0.01$. For $v=v_0\le9.7$, convexity of log-sum-exp and \cref{lem:col} reduce the problem to
\begin{equation}\label{eq:smalltable}
  \log\big(4.5+0.85\e^{F(64,2.55,v)}+
                  0.012\e^{F(64,4.65,v)}\big)\ge s v+B_0+0.01 .
\end{equation}
For $v\le0$ the constant suffices. On $[0,9.7]$ the interval check in \cref{sec:ucost} verifies the inequality. For $v>9.7$, set $p_0=1-\e^{-(9.7-7.1)^2/2}$. Using \eqref{eq:affine} and independence of the future refinement from the gate gives
\[
 (1-p_0)\log 4.5+p_0(\log\kappa_1+s_1 v-0.7s_1^2)
      \ge s v+B_0+0.01 .
\]
The inequality holds at $9.7$ and persists because $p_0s_1>s$. The margin covers the smoothing loss, since $2q\sigma_0\sqrt d<0.005$. Averaging over the initial interval and anchor in \eqref{eq:slope} now gives the result. Indeed $\log(\e^H-\e^h)\le q H+B_0$ for $H>h$, as one sees by maximizing the difference over $H$.
\end{proof}

\subsection{Reverse experiments}\label{sec:reverse-unit}
At level zero the two biased components have masses $0.85,0.012$. Each level $i\ge1$ has two components of mass $\kappa_i$, one with $\lambda=0$ and one with $\lambda=\lambda_i$. For the chosen component draw the anchor index, a uniform level-$i$ interval and the jitter along its ancestry. Draw $z(\theta_i)$ and all $V_j$ as independent standard Gaussians. Compute the $A_j$ and draw balanced signs with weights $\exp(\lambda T_\epsilon)$. Set $w_i=\sum_j\epsilon_j V_j/\sqrt{m_i}$, invert the rotation and draw the other anchors independently. With fair signs the columns have the forward law conditional on the pool. Biasing the signs multiplies the joint density by $\rho_{i,\lambda}$.

Reject unless $H>h$. For $i\ge1$, draw the preceding columns from their forward laws and check all gates needed to reach $i$. Complete the record after $i$ by the forward rule. On the tail event this gives density $\rho_{i,\lambda}$ times the indicator of reaching $i$, as required by \cref{sec:ufull}. The ordinary pool already supplies the plain term at level zero.

To choose among infinitely many refined components, propose each with mass $\kappa_1 2^{-4(i-1)}$ in place of $\kappa_i$ and retain it with probability $\kappa_i/(\kappa_1 2^{-4(i-1)})$ before making any queries. This increases $M$ by adding trials that cost no evaluations. To draw balanced signs, choose the $m/2$ positive positions with subset weights $\prod_{j\in S}\exp(2\lambda A_j/\sqrt m)$. The normalizer is the elementary symmetric polynomial of degree $m/2$. Building its coefficients on successive prefixes and sampling backwards costs $O(m^2)$ arithmetic operations and no further evaluations. We can store the coefficients on a log scale.

\section{A tail comparison for biased balanced signs}\label{sec:comparison}
How often does a reverse trial force us to fill a large block? We need a bound that accounts for the angle of the arc, since the same bias in the signs can have quite different effects at opposite ends of the arc.

Let $\Phi,\phi$ be the standard Gaussian distribution function and density and write
\[
     J_+(z)=z\Phi(z)+\phi(z),\qquad
     \Psi(t)=\begin{cases}
       1&t\le0,\\
       1-\Phi(J_+^{-1}(t))&t>0 .
     \end{cases}
\]
For a $D$-Lipschitz function $G$ of a standard Gaussian, with mean at most $b$ and $D>0$,
\begin{equation}\label{eq:meanquantile}
       \Prob(G>h)\le\Psi((h-b)/D).
\end{equation}
Let $G^*(u)$ denote the quantile at probability $\Phi(u)$. Gaussian isoperimetry makes this function $D$-Lipschitz. We give the argument in \cref{sec:gaussian-tools}. If $\Prob(G>h)=1-\Phi(z)$, then $G^*(u)\ge h-D(z-u)_+$ apart from possible endpoint conventions. Integrating against a standard normal gives the bound. Here $J_+(z)=\E(z-Z)_+$ for $Z\sim\G(0,1)$. Since $J_+(0)<0.4$ and $J_+'=\Phi\le1$, we also have $\Psi(t)\le1-\Phi(t-0.4)$ for $t>0.4$.

\begin{theorem}[Balanced sign comparison]\label{thm:comparison}
Let $m\ge2$ be even. Under the reference law $U,V_1,\ldots,V_m,\epsilon$ are mutually independent. The vector $U$ is standard Gaussian, the $V_j$ are identically distributed standard Gaussian columns and $\epsilon$ is uniform on balanced signs. Given $U$, use $A_j=A(U,V_j)$, where the same function is 1-Lipschitz in the column. Bias the signs by $\rho_\lambda$ as in \cref{sec:ucol}, with $\lambda\ge0$. Denote the resulting probability by $\PL$ and put
\[
 w=m^{-1/2}\sum_j\epsilon_jV_j,\qquad
 L_\lambda=\lambda\sqrt{\frac{2}{1+\sqrt{1+4\lambda^2/(m-1)}}}.
\]
For $D>0$, if $G(w,U)$ is $D$-Lipschitz jointly, $a_0$-Lipschitz in $w$, with mean $b$ under fair signs, then
\begin{equation}\label{eq:comparison}
        \PL(G>h)\ \le\ \Psi\big((h-b-a_0 L_\lambda)/D\big).
\end{equation}
For any event $E$ of reference probability at most $1-\Phi(g)$, including events involving further independent auxiliary variables,
\begin{equation}\label{eq:comparisongate}
         \PL(E)\le\Psi(g-L_\lambda).
\end{equation}
\end{theorem}

\subsection{The linear case dominates in convex order}
Fix $U$. By Gaussian isoperimetry we can represent each $A_j$ as a nondecreasing contraction $\psi$ of a scalar standard Gaussian. Let $\zeta=(\zeta_1,\ldots,\zeta_m)$ be independent standard normals. Replacing the contraction by the identity gives, for $v=\epsilon/\sqrt m$, the likelihood
\[
      R_v(\zeta)=\frac{\exp(\lambda v\cdot\zeta)}
                {\E_{v'}\exp(\lambda v'\cdot\zeta)},
\]
where $v'$ is uniform on the scaled balanced signs. We claim for every real $c$ that
\begin{equation}\label{eq:convexorder}
     \E[(\rho_\lambda-c)_+\mid U]\le\E[(R_v(\zeta)-c)_+] .
\end{equation}
Permutation invariance lets us fix $v$ on the right.

Condition on the sorted values of $\zeta$ and average over uniform signs. Interpolate linearly from $\psi(\zeta_j)$ to $\zeta_j$. The scores remain ordered by $j$ throughout the interpolation. Because the map is a contraction, their velocities $\zeta_j-\psi(\zeta_j)$ have the same order.

Represent the positive positions by an increasing list of indices, ordered coordinatewise. Under the Gibbs law a list has weight proportional to the product of its individual index weights. Increasing functions of the list have nonnegative covariance, a special case of the FKG inequality~\citep{fkg}.

Here is a direct proof. For one index use $\E[(f(X)-f(X'))(g(X)-g(X'))]\ge0$ with an independent copy $X'$. For longer lists condition on the last index $j$. The shorter list has the same product rule on indices below $j$, so its conditional covariance is nonnegative by induction. Conditional means of increasing functions also increase with $j$. Indeed for $j<k$, the prefix law at $j$ is the prefix law at $k$ conditioned on the decreasing event that every prefix entry is below $j$. By induction this conditioning can only lower an increasing function's mean, as can replacing its final argument $k$ by $j$. The covariance decomposition and the one-index case finish the proof.

Now differentiate the uniform average of the positive parts of the likelihoods minus $c$. Almost everywhere the derivative is the Gibbs covariance of two functions, the indicator that the likelihood exceeds $c$ and the derivative of the unnormalized log weight. Both increase on the lattice, so this covariance is nonnegative. Absolute continuity along the interpolation proves \eqref{eq:convexorder} even for a nonsmooth contraction.

\subsection{Reduction to one real coordinate}
Suppose $\lambda>0$ and let $r$ be the increasing Gaussian quantile of $\log R_v(\zeta)$. The log likelihood increases strictly in direction $v$, so its law has no atoms. It is also concave, so its superlevel sets are convex. Applying the Ehrhard--Borell inequality~\citep{ehrhard} from \cref{sec:gaussian-tools} to two superlevel sets shows that
\[
     t\ \longmapsto\ \Phi^{-1}\Prob(\log R_v(\zeta)\ge t)
\]
is concave on the interior of its range. Negating and taking the increasing inverse shows that $r$ is concave. Hence $\D Q=\e^{r(u)}\D\gamma_1(u)$ is a probability law with a $1$-strongly log-concave density, where $\gamma_1$ is the standard normal law. Its increasing transport $T_Q$ from $\gamma_1$ is 1-Lipschitz by Caffarelli's contraction principle~\citep{caff}. We give a direct proof in one dimension that allows nonsmooth $r$. Let $q$ be the density of $Q$, $x=T_Q(u)$ and $s$ a supporting slope of $r$ at $x$. Concavity gives
\[
 \frac{q(y)}{q(x)}\le\frac{\phi(y-s)}{\phi(x-s)} .
\]
Integrating to the left and right of $x$ yields
\[
 \frac{\Phi(u)}{q(x)}\le\frac{\Phi(x-s)}{\phi(x-s)},\qquad
 \frac{1-\Phi(u)}{q(x)}\le\frac{1-\Phi(x-s)}{\phi(x-s)} .
\]
The ratio $\Phi/\phi$ increases and $(1-\Phi)/\phi$ decreases, as follows by writing the latter as $\int_0^\infty\exp(-ut-t^2/2)\,\D t$ at $u$. Use the first inequality if $u\ge x-s$ and the second otherwise. Either way $q(x)\ge\phi(u)$, so $T_Q'(u)=\phi(u)/q(x)\le1$ since $q$ is continuous and positive. The likelihood is nondecreasing, which also gives $T_Q(u)\ge u$.

It remains to bound the mean, $\E_Q u\le L_\lambda$. Write $\bar v$ for the Gibbs mean of $v$ given $\zeta$. The Gaussian log-Sobolev bound~\citep{gross}, proved in \cref{sec:gaussian-tools}, gives for fixed $v$
\[
 2\KL(Q\Vert\gamma_1)=2\E R_v\log R_v
  \le\lambda^2\E R_v\norm{v-\bar v}^2
  =\lambda^2\big(1-\E\norm{\bar v}^2\big).
\]
Here $\gr\log R_v=\lambda(v-\bar v)$, and $r$ has the same distribution under $\gamma_1$ as $\log R_v$ under the column law. To obtain the equality on the right, average over $v$. By symmetry the preceding expectation is the same for every balanced $v$. Put $u_0=1-\E\norm{\bar v}^2$. Gaussian integration by parts gives
$\E \bar v\cdot\zeta=\lambda u_0$ from the trace of the Gibbs covariance. Since $\bar v$ is orthogonal to the all-ones vector, Cauchy--Schwarz yields $\lambda^2 u_0^2\le(m-1)(1-u_0)$. Solve this quadratic for $u_0$. To conclude, compare $Q$ to $\G(t,1)$ in relative entropy. Nonnegativity gives $\KL(Q\Vert\gamma_1)\ge t\,\E_Q u-t^2/2$. Taking $t=\E_Q u$ yields $(\E_Q u)^2\le2\KL(Q\Vert\gamma_1)$. When $\lambda=0$, take $Q=\gamma_1$.

\subsection{Keeping the dependence on the angle}
An event of reference probability $p$ has biased probability at most $\inf_c\{cp+\E(\rho_\lambda-c)_+\}$. Applying \eqref{eq:convexorder} gives an upper bound equal to the $Q$ mass of the upper interval of $\gamma_1$ probability $p$. Indeed, choose $c$ at the corresponding likelihood quantile. The argument also holds conditionally on $U$. For $p\le1-\Phi(g)$ this mass is at most $\Prob(T_Q(Z)>g)$ for $Z\sim\gamma_1$. Applying \eqref{eq:meanquantile} gives \eqref{eq:comparisongate}.

Let $G^*(u,U)$ be the increasing Gaussian quantile of $G(w,U)$ over $w$ for fixed $U$. Under the reference law $w$ is standard Gaussian. The quantile is $a_0$-Lipschitz in its first argument and $D$-Lipschitz jointly. To see the joint bound, take a sublevel set in the $w$ slice at $U$ of measure at least $\Phi(u)$. Its enlargement by distance $l$ has measure at least $\Phi(u+l)$. Throughout that enlargement the value at $U'$ exceeds the old threshold by at most $D\sqrt{l^2+\norm{U-U'}^2}$. Apply this to the quantile and use monotonicity for decreases in $u$. Interchanging the points proves the bound even in the presence of atoms.

By the conditional event comparison, $\PL(G>h)$ is at most the probability that $G^*(T_Q(Z),U)>h$ for independent $Z\sim\gamma_1$ and standard Gaussian $U$. The latter function is $D$-Lipschitz by contraction and has mean at most
\[
   b+a_0\E[T_Q(Z)-Z]\le b+a_0 L_\lambda.
\]
A final application of \eqref{eq:meanquantile} gives \eqref{eq:comparison} and proves \cref{thm:comparison}.

\subsection{Gaussian inequalities used in the comparison}\label{sec:gaussian-tools}
The proof uses two properties of Gaussian measure. One controls quantiles after a Lipschitz map. The other bounds the entropy of a change of law. Both follow by differentiating Gaussian convolutions. In this subsection $P_t f(x)=\E f(x+\sqrt t\,Z)$ with $Z$ standard Gaussian in the relevant space. Differentiating the Gaussian density gives $\partial_t P_t f=\tfrac12\Delta P_t f$ for $t>0$.

\step{Interpolation of sets}
Write $J(A)=\Phi^{-1}(\gamma(A))$ with $J(A)=+\infty$ at full measure. For closed sets $A,B,C$ of positive Gaussian measure and $a,b>0$ with $a+b=1$, we need
\[
             aA+bB\subseteq C
    \quad\Longrightarrow\quad J(C)\ge aJ(A)+bJ(B).
\]
First take Lipschitz functions $f,g,h$ with $h(ax+by)\ge af(x)+bg(y)$. Put $F=\Phi^{-1}P_t(\Phi\circ f)$ and similarly define $G,H$. Then
\[
       2\partial_t F=\Delta F-F\norm{\gr F}^2,\qquad
       \Lip(F)\le\Lip(f).
\]
The equation follows from $\phi^{\prime}(z)=-z\phi(z)$ and the chain rule. For the gradient bound, adding a constant $s$ to $f$ changes $F$ at rate at most one. Indeed the derivative is $P_t[\phi(f+s)]/\phi(\Phi^{-1}P_t[\Phi(f+s)])\le1$ by concavity of $\phi\circ\Phi^{-1}$, whose second derivative is the negative reciprocal of its value. Compare translates of $f$ to get the Lipschitz bound.

Consider the difference $W=H(t,ax+by)-aF(t,x)-bG(t,y)$. Differentiating in the same spatial direction in both variables, with $\mathcal D=\sum_i(\partial_{x_i}+\partial_{y_i})^2$, gives
\[
 (2\partial_t-\mathcal D)W+\norm{\gr H}^2W
  +F\ip{\gr H+\gr F}{\gr_x W}
  +G\ip{\gr H+\gr G}{\gr_y W}=0 .
\]
The drift coefficients grow at most linearly, uniformly for $0\le t\le1$, by the Lipschitz bounds and continuity at the origin. Thus the operator on the left is strictly positive on $\e^{Kt}(1+\norm x^2+\norm y^2)$ for large $K$. Add a positive multiple of this function to $W$. The sum starts positive and tends to infinity at spatial infinity, uniformly in time. At a first zero its time derivative would be nonpositive, its gradient zero and its spatial Hessian positive semidefinite, contradicting strict positivity. Letting the multiple decrease to zero gives $W\ge0$.

Take $t=1$, $x=y=0$ and use $f=M-N\dist(\cdot,A)$, with the analogous functions for $B,C$. The inclusion implies $\dist(ax+by,C)\le a\dist(x,A)+b\dist(y,B)$. Let $N\to\infty$ and then $M\to\infty$ to obtain the set bound by dominated convergence.

\step{Enlargement and quantiles}
For $s>0$, apply the set bound to $A/a$ and the closed ball of radius $s/b$ centered at zero. Their weighted sum is the closed $s$-neighborhood $A_s$. As $b\downarrow0$, $J(A/a)\to J(A)$ by convergence of the rescaled Gaussian densities. Also
\[
 b\,\Phi^{-1}\Prob(\norm Z\le s/b)\longrightarrow s.
\]
Indeed $\phibar(u)\le\Prob(\norm Z>u)\le \exp(-(u-\E\norm Z)^2/2)$ for $u>\E\norm Z$ by \eqref{eq:gauss}, and the normal tail bounds in \cref{sec:lower} give the limit. Thus $J(A_s)\ge J(A)+s$. For a $D$-Lipschitz function take $A$ to be the sublevel set at its $\Phi(u)$ quantile. The set $A_s$ has measure at least $\Phi(u+s)$ and on it the function is at most the original quantile plus $Ds$. This proves the quantile bound even for laws with atoms.

\step{Entropy}
For the likelihood $R=R_v$ put $p_t=P_{1-t}(R+\delta)$ with $\delta>0$. The forward and backward heat equations cancel the Laplacian of $p_t$ in the derivative
\[
 \frac{\D}{\D t}P_t(p_t\log p_t)(0)
 =\tfrac12 P_t\left(\frac{\norm{\gr p_t}^2}{p_t}\right)(0)
 \le\tfrac12 P_1\left(\frac{\norm{\gr R}^2}{R+\delta}\right)(0).
\]
The inequality is Cauchy--Schwarz inside $P_{1-t}$. Integrate from zero to one and let $\delta\downarrow0$. Here $\E R=1$, and both $R$ and $\gr\log R$ are bounded. Dominated convergence therefore gives $2\E[R\log R]\le\E[R\norm{\gr\log R}^2]$.

\section{Accounting for every evaluation}\label{sec:ucost}
Each trial succeeds with probability $Z/M$. Summing over the trials we reach gives the expected total cost as the mean cost per trial divided by that probability. Since $Z\ge1$, we need only weight each cost by its unnormalized proposal mass. We will show
\begin{equation}\label{eq:price}
       \E N\le C_0+A\sum_j W_j+U_*\sum_j n_j W_j,\qquad
       C_0<144,\quad A<60,\quad U_*<0.27 .
\end{equation}
The three terms account for different stages of a trial. The ordinary pool costs $C_0=C+B^2/C+K_P\calW$. The reverse experiment contributes $A$ per unit of block weight, and $U_*$ bounds the cost of completing one record, even if it carries the mark.

\step{Screening}
For a biased term at level zero, query $x$ first, then the $15$ unselected anchors one at a time, leaving the selected anchor until last. Stop and reject as soon as the observed $\e^{f(y_j)}$ sum to at least $B\e^{f(x)-h}$. To survive the first $k<B$ unselected anchors we must have
\[
   f(x)-k^{-1}\sum_{j=1}^k f(y_j)> h-\log(B/k).
\]
Fix the angle and apply \cref{thm:comparison}, taking $U$ to include the Gaussian midpoint and the other independent anchors. The left side has reference mean zero, joint Lipschitz bound $\sqrt{1+1/k}$ and bound $\cos\theta$ in $w$. The full event $H>h$ implies $f(x)-B^{-1}\sum f(y_j)>h$, with corresponding bounds $\sqrt{1+1/B}$ and $\cos\theta+\sin\theta/B$. Let brackets denote averages over the initial angles. The expected pool cost and the probability of the full event are bounded, respectively, by
\begin{align}
 D_\lambda&=2+\sum_{k=1}^{15}\left[\Psi\left(
   \frac{h-\log(B/k)-L_\lambda\cos\theta}{\sqrt{1+1/k}}\right)\right],\nonumber\\
 P_\lambda&=\left[\Psi\left(
   \frac{h-L_\lambda(\cos\theta+\sin\theta/B)}{\sqrt{1+1/B}}\right)\right].
 \label{eq:screen}
\end{align}
Biasing the signs preserves the angle law. Indeed the original columns are independent of the angle and the sign likelihood has conditional mean one. The probability bound also covers the plain term at $\lambda=0$.

\step{Gate costs}
Imagine generating the columns at level $i$ even on trials that would have stopped earlier. Under fair signs, fix the midpoint, jitter and sign pattern. Then $T_i^{\rm col}$ is 1-Lipschitz in the Gaussian columns and has median zero by the permutation exchanging the two sign classes. Gaussian isoperimetry bounds its upper tail at $g$ by $1-\Phi(g)$. The same bound holds for a fresh forward record at a reference pool. For a mark of parameter $\lambda$, \eqref{eq:comparisongate} bounds either probability by $\Psi(g-L_\lambda)$. Working on this enlarged probability space allows dependence among the gate, the pool test and the cost of other records.

\begin{center}
\begin{tabular}{@{}ccrrrr@{}}
\toprule
Term & $K$ & $L_\lambda$ at most & $D_\lambda$ at most & $P_\lambda$ at most & First gate at most\\
\midrule
Plain & 4.5 & 0 & --- & $1.1\cdot10^{-6}$ & $10^{-12}$ \\
$\lambda=2.55$ & 0.85 & 2.438 & 3.3 & 0.0031 & $1.6\cdot10^{-6}$ \\
$\lambda=4.65$ & 0.012 & 4.126 & 7.1 & 0.100 & 0.0015 \\
\bottomrule
\end{tabular}
\end{center}

For each row the expected cost of a single record after its first refinement is at most
\[
  R_*= \sum_{j\ge2} m_j\Psi(9.8\cdot2^{j-2}-4.126)<0.00008 .
\]
Here $m_2=964$ and $m_{j+1}<4m_j$, while subtracting $0.4$ from the argument leaves at least $5.27\cdot2^{j-2}$. The Mills bound $1-\Phi(t)\le\phi(t)/t$ gives a geometric majorant. Summing over the three rows, we bound their contribution to $U_*$ by the sum of
\begin{equation}\label{eq:maincompletion}
 K\big[64P_\lambda+244\Psi(7.1-L_\lambda)+0.00008\big].
\end{equation}
This upper bound can count the marked record's first 64 columns twice. Once selected, a plain trial fills the entire forward block.

\step{Refined components}
At each level $i\ge1$ the two direct trials add at most $2\kappa_i(17+\sum_{j=0}^i m_j)$ to $A$, including the pool and all ancestors. Their combined contribution to $U_*$ at level one is at most
\[
 2\kappa_1\big[(64+244)\Psi(7.1-4.025)+0.00008\big]
\]
because each requires the marked record to pass the initial gate. For $i\ge2$ charge every evaluation through level $i$ even if a gate fails. Later levels cost less than $0.00008$ per term before multiplication by $\kappa_i$. Indeed, at level $j>i$ the marked parameter is at most $4.025\cdot2^{j-2}$ and the preceding threshold is $9.8\cdot2^{j-2}$, so the estimate for $R_*$ applies. Summed over all components with $i\ge2$, each of the direct and completion costs is below
\[
    \frac{2\kappa_2(17+64+244+964+0.00008)}{1-4\e^{-24.5}}<0.008 .
\]
Add these bounds to \eqref{eq:maincompletion} and charge $0.85(64+D_{2.55})+0.012(64+D_{4.65})$ for the two main direct trials. Each block requires at most $n_j$ completions and reordering costs no evaluations. This proves \eqref{eq:price}. By \cref{lem:udyad},
\[
       \E N<144+60(1.6)+0.27(159)=282.93<285 .
\]

\step{Second moment}
For the fair forward law, summing the Gaussian gate bounds against any fixed power of $m_j$ gives a moment bound uniform in $d$. For a mark at level $i$, charge all levels through $i$ and apply \eqref{eq:comparisongate} thereafter, for both marked and fresh records. The second moment of a completion or a direct trial is then $O(1+m_i^2)$ before weighting. These bounds are summable against the component weights.

By Cauchy--Schwarz, the squared cost of a block is at most $n_j$ times the sum of the squared record costs. Since $\sum n_j^2 W_j<\infty$, one trial has bounded second moment. The probability of reaching successive trials decays geometrically, uniformly in the input. Minkowski's inequality therefore gives a bounded second moment for the full 64-column sampler.

\step{Reproducible certificate}
The script \texttt{checks/certify\_unit.py} uses 160-bit Arb balls. It checks \eqref{eq:smalltable} on 9,700 intervals of length $0.001$ and sums \eqref{eq:uw} through the geometric tail. For \eqref{eq:screen} it divides the angle range into 64 equal intervals with equal numbers of discrete midpoints, bounding cosine at the left endpoint and sine at the right. To bound $\Psi(t)$ it finds a $z$ with certified $J_+(z)<t$ and uses $1-\Phi(z)$. Retaining the unrounded bounds gives an upper estimate below $278.082$ in \eqref{eq:price}. The certificate covers the scalar inequalities only. The probability lemmas require the proofs above, and the floating-point implementation has separate checks.

\section{Thinning the block before building it}\label{sec:thin}
Most of the work in a large block goes into records we can often avoid drawing. We first give a test that can reject a trial after seeing just one record. We then choose parameters that bring the uniform bound down to 164, keeping the 16 anchors and the range of probe radii in \eqref{eq:scale}.

\subsection{An exact early rejection rule}
The test works with either parameter set. In a tail trial with $T>0$ and block level $j$, mark a uniform slot as in \cref{sec:ufull}. For the plain component, draw an ordinary forward record in that slot. Leave the other slots empty for now. Set $p=1$ for $j=0$ and $p=p_j$ otherwise. Put $c_p=\e^{-a}(\e/p)^p$. For each record write
\[
 y=(a+\log(S/T))_+,\qquad
 y_*=\begin{cases}0&j=0,\\(a+\log(K_P/T))_+&j\ge1,\end{cases}
 \qquad z=y-y_*\ge0 .
\]
If $j\ge1$ and $y_*\ge b_{j-1}$, reject immediately. Both half blocks already attain one, whatever the unseen records may be. Otherwise run the following tests and stop at the first failure.
\begin{enumerate}
\item Keep the mark with probability $q_p=(T/S)c_p z^p$. This is at most one since $z\le y$ and $y^p\le(p/\e)^p\e^y$ for $y>0$. At $j=0$ skip to block completion.
\item At $j>0$ we have $m=n_j/2$ pairs. Draw the partner of the mark and denote the two values by $z_1,z_2$. Retain the pair with probability
$|z_1-z_2|^p/(z_1^p+z_2^p)$.
\item If $k=p/2>1$, draw $k-1$ more pair indices independently and uniformly with replacement. Start the list $(i_1,\ldots,i_k)$ with the marked pair. Generate each required record only once, even if its index recurs. Write $d_i=y_i-y_{i+m}$ and retain with probability
\[
   \frac{\prod_{\ell=1}^k |d_{i_\ell}|^2}
   {k^{-1}\sum_{\ell=1}^k |d_{i_\ell}|^p}.
\]
The arithmetic--geometric mean inequality bounds this ratio by one. Reject if any denominator is zero.
\end{enumerate}
Only now fill the remaining slots. Apply the original orientation rule and accept with probability $I_j/(W_j\rho_* D_j)$, where
\[
 D_0=c_1\overline y,\qquad
 D_j=\tfrac12 c_p\left(m^{-1}\sum_{i=1}^m d_i^2\right)^{p/2}\quad(j\ge1).
\]

\begin{lemma}\label{lem:filters}
These filters preserve the accepted law of \cref{sec:ufull} and cannot increase the second moment bound obtained by charging whole proposed blocks.
\end{lemma}
\begin{proof}
Imagine drawing every record in advance. Work relative to the pool and independent record law, omitting the common factor $W_j/M$ on $H>h$. The first test changes the average of the $S_i$ to $T c_p\overline{z^p}$. For $j\ge1$, average over the two possible marked endpoints of each pair. After the second test the weight is $(T c_p/2)$ times the mean of $|d_i|^p$ over pairs.

The last test is symmetric in the list, so we can put the marked pair in a uniformly chosen position. Averaging over this position introduces exactly the arithmetic mean in the denominator. The test cancels that mean and leaves the product in the numerator. Sampling with replacement makes the average of this product $(m^{-1}\sum d_i^2)^k$. The surviving block thus has weight $T D_j$ for every $j$ outside the shortcut case, where $I_j=0$. This weight is invariant under swaps within pairs.

At $j=0$ we have $I_0\le\bar y/b_0=W_0D_0$. For $j>0$ we return to the moment estimate in the proof of \cref{lem:udyad}, keeping the sharper bound
$\E_{\rm swaps}D^p\le(p-1)!!(m^{-2}\sum_i d_i^2)^{p/2}$ obtained by comparison with Gaussian coefficients before applying Jensen's inequality. The same substitution gives $I_j\le W_j\rho_*D_j$ with the weights in \eqref{eq:uw}, so the accepted weight is $T I_j$. Drawing the entire block in advance bounds each trial's cost from above. Since the success probability is unchanged, the second moment argument of \cref{sec:ucost} still applies.
\end{proof}

\subsection{A sharper comparison for the first sign likelihood}\label{sec:logcosh}
To reduce the initial column count we need a sharper estimate for the expected log likelihood than \cref{lem:col} provides. Define
\[
 \mathcal F(m,\lambda,v)=\lambda v-\E_G\log\E_\delta
  \exp\left(\frac{\lambda}{\sqrt m}
          \sum_{j=1}^m\delta_j(G_j+\epsilon_j v/\sqrt m)\right)
\]
for independent standard scalar normals $G_j$, a fixed balanced sign vector $\epsilon$ and independent uniform balanced $\delta$. The function $\mathcal F$ is concave in $v$ by convexity of log-sum-exp.
\begin{lemma}\label{lem:supplement}
Conditional as in \cref{lem:col}, $\E\log\rho_{i,\lambda}\ge\mathcal F(m,\lambda,v_i)$.
For $n=m/2$, $A=\lambda(G+v/\sqrt m)/\sqrt m$ with $G$ a scalar standard normal and $q_0=\E\tanh A$,
\begin{equation}\label{eq:logcosh}
 \mathcal F(m,\lambda,v)\ge
 \lambda v-m\E\log\cosh A-
       \log\left(\sum_{j=0}^n\frac{\binom nj^2}{\binom{2n}{2j}}q_0^{2j}\right).
\end{equation}
\end{lemma}
\begin{proof}
We first record a Gaussian comparison. If $F$ is a 1-Lipschitz vector map and $G'$ a standard Gaussian input, then for convex Lipschitz $\varphi$,
\[
  \E\varphi(F(G'))\le\E\varphi(\E F(G')+G)
\]
where $G$ is standard Gaussian in the output space. With the Gaussian convolutions of \cref{sec:gaussian-tools}, put $F_t=P_{1-t}F$ and $\varphi_t=P_{1-t}\varphi$ in their respective spaces. The heat equation and the chain rule give, for $0<t<1$ and $J_t$ the Jacobian of $F_t$,
\[
 \frac{\D}{\D t}P_t(\varphi_t\circ F_t)(0)
 =\tfrac12 P_t\!\left(\operatorname{tr}
   \left[(J_tJ_t^\top-I)\big((\gr^2\varphi_t)\circ F_t\big)\right]\right)(0)\le0.
\]
Here the Hessian is evaluated at $F_t(x)$. Convolution preserves convexity and the Lipschitz bound, so the Hessian is positive semidefinite and $\norm{J_t}_{\rm op}\le1$. Gaussian smoothing justifies differentiation in the interior. The Lipschitz bounds give continuity at the endpoints, where the expression being differentiated equals the right and left sides of the comparison, respectively.

The vector $(A_j)$ in \cref{sec:ucol} is 1-Lipschitz in the unprojected Gaussian columns under the Euclidean product norm. The two marginal laws give its conditional mean as a common offset plus $\epsilon v_i/\sqrt m$. Apply the comparison to the log normalizer of the signs. Balance cancels the offset, and the log numerator has mean $\lambda v_i$. This proves the first assertion.

For the second assertion, temporarily use independent fair signs in the denominator. Conditioning on balance multiplies $\prod_j\cosh A_j'$ by the ratio of two balance probabilities, one for independent signs with means $\tanh A_j'$ and the other for fair signs. Here $A_j'=\lambda(G_j+\epsilon_j v/\sqrt m)/\sqrt m$. Apply Jensen's inequality only to the logarithm of the first probability. Averaging over the independent Gaussian variables leaves independent signs with means $\epsilon_j q_0$. Their probability of balance is the constant Fourier coefficient of
$(\cos^2 t+q_0^2\sin^2 t)^n$. Divide by the coefficient at zero bias and expand by the binomial theorem. Integrating $\cos^{2(n-j)}t\sin^{2j}t$ over a period gives the polynomial in \eqref{eq:logcosh}.
\end{proof}

\subsection{Parameters for the 48-column procedure}\label{sec:fastparameters}
With early rejection in place we change the following parameters.
\begin{center}\small
\begin{tabular}{@{}ll@{}}
\toprule
Quantity & Replacement\\\midrule
Cap and columns & $h=4.25,\quad m_i=44\cdot4^i+4$\\
Initial score & $4.65+0.878\,\rho_{0,2.9}+0.0154\,\rho_{0,6.9}$\\
First gate, first refined slope and mass & $6.55,\quad s_1=3.6,\quad\kappa_1=0.0025$\\
Block sizes and shift & $n_j=192\cdot 2^j,\quad b_0=1.14,\quad a=1.432$\\
$10^3\Delta_j$ for $1\le j\le13$ & $28,23,20,19,18,17,17,17,22,19,16,14,8$\\
Powers for positive $j$ & $2$ through 8, $4$ through 10, $6$ through 13, then $8$\\
Geometric continuation of $W_j$ & $W_{j+1}=2^{-2.6}W_j$ for $j\ge14$\\\bottomrule
\end{tabular}
\end{center}
Use \eqref{eq:uw} through $j=14$ and continue $\Delta_j$ geometrically after 13. Keep all other rules, including the factor $1.15$ in $\lambda_i$. We still have $\calW<1.404$ and $\sum n_j^2W_j<\infty$, and the jitter and scale estimates hold for the smaller $m_i$.

For the refined levels replace $0.7$ by $0.675$ in \eqref{eq:affine} and its induction. We now have $m_*\ge176\cdot 4^{i-1}$ for $i\ge1$. Put $c=0.675$ and $\ell=1.15$. At the endpoints $t=0,3.4$ the loss
\[
 \ell^2/2+(1-\ell)t+\frac{\ell^2t^2}{2(176/s_1^2+\ell^2)}
\]
is below $c$. With continuation probability at least $p=1-\e^{-0.18s_1^2}$, we have $2p>1$ and $p(2\cdot3.4-4c-1/2)>3.4-c$. These check the slope and endpoint comparisons in the induction.

At level zero take $s=2.233$ and $q=2s/\pi$, and recompute $B_0$ with the new $h$. For $0\le v\le9$ we need
\[
 \log(4.65+0.878\,\e^{\mathcal F(48,2.9,v)}
              +0.0154\,\e^{\mathcal F(48,6.9,v)})
       \ge s v+B_0+0.01 .
\]
Before subtracting $0.01$ the certified margin exceeds $0.0158$. The plain term suffices for negative $v$. For $v>9$ the gate passes with probability at least $p_0=1-\Psi(9-6.55)>0.9928$. This follows by applying \eqref{eq:meanquantile} to the negative column statistic and approaching the threshold from below to include equality. Now $p_0s_1>s$ and
\[
 (1-p_0)\log 4.65+p_0(\log\kappa_1+9s_1-cs_1^2)>9s+B_0+0.01.
\]
The same smoothing loss estimate as in \cref{prop:record} proves \eqref{eq:unitlog}.

\step{Verifying the curve between grid points}
To evaluate \eqref{eq:logcosh}, divide $[-10,10]$ into intervals of length $0.01$. On each interval replace $G$ by its conditional mean $(\phi(l)-\phi(r))/(\Phi(r)-\Phi(l))$. The conditional variance is at most $0.01^2/4$. Taylor's theorem bounds the error using the second derivative bounds $1,2$ for $\log\cosh,\tanh$, respectively. On the two tails use $|\tanh u|\le1$ and $\log(1+\e^{2u})\le\log 2+2|u|$ in the identity $\log\cosh u=\log(1+\e^{2u})-\log 2-u$. For $v\ge0$, symmetry and monotonicity give $q_0\ge0$, so upper bounds suffice.

The grid alone does not certify the intervening values. At $v=j/25$ for $0\le j\le225$, join adjacent lower bounds by straight lines. Concavity places each true function $\mathcal F$ above its chords. After we substitute the two chords into log-sum-exp, the resulting convex function lies above its tangent at the midpoint. Both the tangent and the target bound are affine, so we need only compare their values at the two endpoints. The script \texttt{checks/certify\_fast.py} uses outward-rounded 144-bit balls throughout.

\subsection{Cost of the thinned algorithm}\label{sec:fastcost}
As in \cref{sec:ucost}, we use $Z\ge1$ and weight each cost by its unnormalized mass. We separate the cost of the first record from the cost incurred only when that record survives the tests.

\step{The pool and the first record}
For $\lambda=0,2.9,6.9$ take $K_\lambda=4.65,0.878,0.0154$, respectively. Use $L_\lambda$ from \cref{thm:comparison} with $m=48$, $D_\lambda,P_\lambda$ from \eqref{eq:screen}, and $G_\lambda=\Psi(6.55-L_\lambda)$. We tabulate $D_0$ for completeness and omit it from the plain component's cost. With $\omega=2.8s_1=10.08$, dividing the angle range into 128 equal intervals gives
\[
\begin{array}{crrrr}
\toprule
\lambda&L_\lambda\le&D_\lambda<&P_\lambda<&G_\lambda<\\\midrule
0&0&2.24&1.87\cdot10^{-5}&2.88\cdot10^{-11}\\
2.9&2.699&5.14&0.02685&0.000059\\
6.9&5.415&11.91&0.567&0.145\\
\bottomrule
\end{array}
\]
The ordinary pool charge is $C+B^2/C+K_P\calW$. The direct charge for initiating the marked record, divided by $\calW$, is at most
\begin{align*}
 A={}&K_P m_0 P_0+\sum_{\lambda>0} K_\lambda(m_0+D_\lambda)
       +2\kappa_1(17+m_0+m_1)\\
     &+\frac{2\kappa_2(17+m_0+m_1+m_2)}{1-4r},
      \qquad r=\e^{-2s_1^2}.
\end{align*}
This pays for the first forward record in a plain trial. For a refined term it covers every level through the mark, including all ancestors. Put
\[
 J=\frac{m_2\phi(5.53)}{5.53(1-4\e^{-3(5.53)^2/2})},
 \qquad \bar\kappa=\frac{2\kappa_2}{1-r}.
\]
The remaining charge for that first record, again divided by $\calW$, is at most
\[
 A'=(2\kappa_1+\bar\kappa)J+
       \sum_\lambda K_\lambda\big[m_1G_\lambda+
                      m_2\Psi(\omega-L_\lambda)+J\big].
\]
To see this, consider level $l\ge2$ after a refined mark at $i<l$. Subtracting the drift and $0.4$ from the preceding threshold leaves at least $5.53\cdot2^{l-2}$ because $\omega-1.15s_1-0.4>5.53$. The same bound holds for the main terms at $l\ge3$. The geometric Mills estimate of \cref{sec:ucost} now applies, with $m_0=48$, $m_1=180$ and $m_2=708$.

\step{The cost of the remaining records}
Draw an ordinary pool and, conditional on that pool, two independent forward records. Let $S$ be the score of the first. For any event $E$ on this enlarged reference space, write
\[
 t_E=\E[T\one_E],\qquad u_E=\E[S\one_{\{H>h\}}\one_E].
\]
Apart from the trial constants the first filter leaves the mark with density $S q_p$. On $H>h$ this is at most $T F_p(S/T)$, where
\[
 F_p(x)=\begin{cases}
 x,&0\le x\le \e^{p-a},\\
 c_p(a+\log x)^p,&x\ge \e^{p-a}.
 \end{cases}
\]
The branches meet with equal slopes and the derivative of the second branch decreases to zero. The function is therefore increasing and concave, giving the first of two useful estimates,
\begin{equation}\label{eq:persp}
 \E[S q_p\one_{\{H>h\}}\one_E]\le t_E F_p(u_E/t_E)
       \quad\text{and also}\quad
 \E[S q_p\one_{\{H>h\}}\one_E]\le 2^p\e^{-a/2}\sqrt{t_E u_E}.
\end{equation}
For the first estimate apply Jensen's inequality with weights $T\one_E$, extending to zero mass by continuity. The right side increases in each argument. For the second use $y^p\le(2p/\e)^p\e^{y/2}$ for $y>0$ and then Cauchy--Schwarz. We can now charge all $n_j-1$ other records as soon as the first test passes. Ignoring later tests raises the bound and avoids conditioning a fresh record on the outcome of a pair test.

Take $E$ to be the whole space in the first line below and $E$ to be the event that the other record passes its initial column gate in the second. Then
\begin{align*}
 u_E &\le \sum_\lambda K_\lambda P_\lambda+
                2\kappa_1\Psi(6.55-1.15s_1)+\bar\kappa<0.03243,\\
 u_E &\le \sum_\lambda K_\lambda G_\lambda+
                2\kappa_1\Psi(6.55-1.15s_1)+\bar\kappa<0.002322.
\end{align*}
To obtain both estimates, expand $S$ and apply the sign comparison. For the first refined term it suffices in either case to require that the mark pass its initial gate. For arbitrary events we also have $u_E\le\E S<6$.

\step{Bounding the residual mass}
Let $W=\e^{f(G)}/\E\e^{f(G)}$. Its law lies below that of $\e^{G_1-1/2}$ in convex order. To see why, apply Gaussian isoperimetry to $f$. The ratio of the two increasing quantiles is nonincreasing, and their means agree. Thus the two quantiles cross at most once, with the quantile of $W$ smaller on the right. Its integral over each upper probability interval is therefore no larger. Subtracting a constant and maximizing over upper intervals compares the expectations of the positive parts. These determine convex order since a piecewise linear convex function is affine plus a nonnegative combination of positive parts, and general convex functions follow by approximation.

The residual $(W_x/\bar W_y-C)_+$ is convex in each positive weight separately, with the bar denoting the average over anchors. By independence we can replace the weights one at a time by independent lognormal weights to obtain an upper bound. With $A=B^{-1}\sum_{j=1}^B\e^{G_j}$ for independent standard normals, integrating over the candidate gives
\[
 \E T\le \E\left[\frac{\e^{1/2}}A\Phi(1-h-\log A)
                      -C\Phi(-h-\log A)\right]<6.19\cdot10^{-5}.
\]
The bracket decreases with $A$, so rounding down gives an upper bound. For $A<\e^{-10/\sqrt B}$, bound the contribution by $\e^{1/2+1/(2B)}\Phi(-10+1/\sqrt B)$ using $A\ge\e^{\bar G}$. Elsewhere round each $\e^{G_j}$ down to a multiple of $1/160$. If the integer indices sum to $k$, use $\max(\e^{-10/\sqrt B},k/(160B))$ capped at four. The coefficients of the $B$th power of the polynomial of Gaussian interval probabilities give all probabilities below the cap. The script \texttt{checks/certify\_pool.py} implements this calculation.

For any event of probability at most $1-\Phi(g)$ with $D_*g>h$, $D_*=\sqrt{17/16}$, we have the additional bound
\begin{equation}\label{eq:gate-res}
   t_E\le \e^{D_*^2/2}\Phi(D_*-g)-C\Phi(-g).
\end{equation}
Indeed $H\le f(x)-\sum f(y_j)/16$. The right side is centered and $D_*$-Lipschitz. The additive version of the quantile argument bounds it in convex order by $D_*G_1$. Use
$T\one_E\le(\e^H-\e^{D_*g})_++(\e^{D_*g}-C)\one_E$
and integrate. The first gate of the other record thus gives $t_E<2.695\cdot10^{-8}$. At later levels $l\ge2$ take $g=\omega 2^{l-2}$, apply the second bound in \eqref{eq:persp} and drop the negative term in \eqref{eq:gate-res}. With $v=\omega-D_*$,
\[
 \sum_{l\ge2} m_l\sqrt{6 t_{E_l}}\le
 m_2\,\frac{\sqrt{6\e^{D_*^2/2}\phi(v)/v}}{1-4\e^{-3v^2/4}},
\]
where $E_l$ denotes passage of the preceding gate by the other record. The reference tail bound applies even if the algorithm would have stopped before testing this gate.

\step{Totals}
For each power, multiply the cost per additional record by $\sum_{j:p_j=p} (n_j-1)W_j$. For $p=1,2,4,6,8$, with $p_0=1$, the five sums are bounded respectively by $258.08,95.91,2.014,0.963,0.333$. Carrying the full enclosures through the calculation and rounding each row up gives
\[
\begin{array}{lr}
\toprule
\text{Charge} &\text{Upper bound}\\\midrule
\text{Ordinary pool}&80.285\\
\calW A\ \text{for initiating the mark}&68.517\\
\calW A'\ \text{for finishing it}&0.575\\
\text{Other records at column level zero}&14.079\\
\text{Other records at level one}&0.149\\
\text{Other records at later levels}&0.001\\\midrule
\text{Sum of displayed bounds}&163.606\\\bottomrule
\end{array}
\]
The displayed sum proves the expected cost bound in \cref{thm:explicit}. The script \texttt{checks/certify\_fast.py} also bounds the total before rounding the individual terms. For the second moment, apply \cref{lem:filters} and the argument of \cref{sec:ucost} with the new geometric tails.

\section{Exponential tails and deterministic query caps}\label{sec:maxtime}
How much error must we allow if every run has to stop by a fixed query count? We prove \cref{th:budget,th:hard} independently of the large-$L$ construction. When both parameters vary, \cref{th:joint} also uses the mixture and pilot bounds.
\subsection{A lower bound from analytic continuation}\label{sec:analytic}
The obstruction already arises for bounded log tilts. It persists even if each query reveals an exact scalar projection and the algorithm may query points of arbitrary norm.

\begin{theorem}\label{th:hard}
There are universal $c,C,D>0$ with the following property. In dimension $d\ge D n+1$, any algorithm limited to $n\ge1$ value calls has worst-case TV error at least $c\e^{-C n}$ on smooth, bounded $1$-Lipschitz log tilts. The same family satisfies $-\tfrac12 I\preceq\gr^2 f\preceq\tfrac12 I$.
\end{theorem}

\step{A hidden projection}
Put $m=d-1$. For $x=(x_0,x')\in\R\times\R^m$ use
\begin{align}
 f_v(x)&=\log\left(1+\alpha\tanh x_0+
                 K\exp\{-\beta(\ip v{x'}-a)^2\}\right),\label{eq:family}\\
 \alpha&=1/16,\quad\beta=10^{-5},\quad
 \beta a^2=9\pi/2,\quad
 K=8^{1/4}\e^{9\pi/8},\quad \norm v^2=p\in[1/4,1/2].\nonumber
\end{align}
Take the positive root $a$. We have $K<60$. The argument of the logarithm is at least $1-\alpha$, with gradient norm at most $\alpha+K\sqrt{2\beta/\e}$ and Hessian operator norm at most $2\alpha+2K\beta$. The chain rule gives both derivative bounds. We track a single event, the half-space $x_0>0$. Its target probability is
\begin{equation}\label{eq:response}
  1/2+c_0/Z(p),\qquad
  c_0=\alpha\E[\tanh(G)\one_{\{G>0\}}]>0,\quad
  Z(p)=1+\frac K{\sqrt{1+2\beta p}}
      \exp\left(-\frac{\beta a^2}{1+2\beta p}\right)
\end{equation}
by integration over two independent Gaussian coordinates, with $G\sim\G(0,1)$. Take the principal square root on the complex right half-plane. The crucial feature of the normalizer is its zero at
\[
    p_*=(1+2\mathrm i)/(2\beta).
\]
In fact $1+2\beta p_*=2+2\mathrm i$. The second summand has modulus one there and phase $-\pi/8+9\pi/8=\pi$.

\step{Reducing adaptive queries to spherical coordinates}
Choose $v$ uniformly on the sphere of radius $\sqrt p$. Give the algorithm the projection $\ip v u$ at any vector $u$ it requests. Orthogonalize each query against the earlier ones. By rotational invariance, the remaining part of $v$ is conditionally uniform on a sphere in the orthogonal complement. A new unit direction therefore reveals just the next spherical coordinate. Redundant queries require only linear combinations of earlier replies. Hence the probability of outputting $x_0>0$, averaged over $v$, is
$\E b(U)$ for a measurable $b:\R^n\to[0,1]$ independent of $p$, where $U$ consists of $\sqrt m$ times the first $n$ coordinates of a uniform point on this sphere. We can draw these coordinates in advance, simulate every value reply by \eqref{eq:family} and average the decision over the algorithm's randomness.

For $m>n+2$ the density of $U$ is
\[
  c_{m,n}\,p^{-n/2}
   \left(1-\frac{\norm u^2}{mp}\right)_+^{(m-n-2)/2},
 \qquad
 c_{m,n}=\frac{\Gamma(m/2)}{(\pi m)^{n/2}\Gamma((m-n)/2)}
          \le (2\pi)^{-n/2}.
\]
The Gaussian representation of a uniform point on the sphere gives the density. For the inequality, split the Gamma ratio into half steps and apply Cauchy--Schwarz to the Gamma integral.

\step{An analytic approximation with uniform growth}
Let $\mathcal K$ be any fixed compact subset of the open right half-plane containing the parameter interval and $p_*$. For any fixed $B\ge2$ integrate $b$ times the same density formula only on $\norm u\le B\sqrt n$, omitting the positive part and using analytic powers. Denote the result by $F(p)$. There is an $M\ge1$ depending only on $\mathcal K$, \emph{independent of $B$}, such that for $m\ge C_{\mathcal K}B^2 n$,
\begin{equation}\label{eq:analyticest}
 \sup_{\mathcal K}|F|\le M^n,\qquad
 \sup_{p\in[1/4,1/2]} |F(p)-\E_p b(U)|
       \le M^n\e^{-c_1 B^2 n}
\end{equation}
for an absolute $c_1>0$. Indeed $\inf_{\mathcal K}\operatorname{Re}(1/p)>0$. For $0\le r\le B^2 n/m$ the bound $|1-r/p|\le\e^{-c_{\mathcal K} r}$ follows by squaring, with $r$ uniformly small. Take $m\ge2n+4$. Then the integrand is bounded by $M_0^n\exp(-c'_{\mathcal K}\norm u^2)$, allowing integration over all space for a bound independent of $B$. The powers are analytic in a neighborhood of $\mathcal K$. On the real interval the positive-part density itself is bounded by $M_1^n\e^{-\norm u^2/2}$ on its whole support. Its tail beyond the ball has the second bound, by splitting that exponential in half.

\step{Interpolation}
Use $w=(p-p_c)/(p+p_c)$ with $p_c=3/8$, so $p=p_c(1+w)/(1-w)$. Write $w_*$ for the image of $p_*$ and $\rho=|w_*|<1$. Fix $\rho<R<1$ large enough that the closed disk of radius $R$ includes the real parameter interval in the new coordinates. For $\mathcal K$ use the image of this disk in the $p$-plane. Take $0<\ell<(R-\rho)/3$ small enough that $[-\ell,\ell]$ maps inside the parameter interval. Then $\omega=(\rho+\ell)/(R-\ell)<1$.

Suppose the worst-case TV error is at most $\varepsilon$. Multiplying by the normalizer in \eqref{eq:response} removes the pole. Consider
\[
 J(w)=Z(p)(F(p)-1/2)-c_0 .
\]
It is bounded by $M_2^n$ on the disk, by $M_3(\varepsilon+M^n\e^{-c_1B^2n})$ on $[-\ell,\ell]$, and $J(w_*)=-c_0$. All constants can be fixed before choosing $B$. Interpolate at $k+1$ equally spaced real nodes in $[-\ell,\ell]$. At $w_*$ the sum of absolute Lagrange basis values is bounded by
\[
 \sum_{j=0}^k\frac{(\rho+\ell)^k}{(2\ell/k)^k j!(k-j)!}
 \le\left(\frac{\e(\rho+\ell)}{\ell}\right)^k=H^k.
\]
The Cauchy integral remainder on $|w|=R$ is bounded by
$M_2^n R\omega^{k+1}/(R-\rho)$, since every node is at distance at most $\rho+\ell$ from $w_*$ and at least $R-\ell$ from the contour. We conclude
\[
 c_0\le M_3 H^k(\varepsilon+M^n\e^{-c_1B^2n})
                  + M_2^n R\omega^{k+1}/(R-\rho).
\]
First choose $k=\lceil A n\rceil$ with $A$ large enough that the remainder is at most $c_0/3$ for every $n\ge1$. Next increase $B$ until the truncation term is at most $c_0/3$. Finally choose $D$ to meet the dimension requirement in \eqref{eq:analyticest}. This proves \cref{th:hard}. The argument gives the exponential rate with very conservative constants.

\begin{corollary}\label{cor:exacttail}
For any exact sampler and any $n\ge1$, if $d\ge Dn+1$ then
$\sup_f\Prob_f(N>n)\ge c\e^{-Cn}$, even over the family \eqref{eq:family}.
\end{corollary}
\begin{proof}
Stop before an $(n+1)$st query and give a fixed fallback answer. Coupling bounds the TV error by the probability of this change.
\end{proof}

\section{A search along the Gaussian smoothing path}\label{sec:search}
Set $\ell=\max(1,L)$ and $u=f/\ell$. With $P=\gamma\otimes\gamma$ the reference for the pair $(x,y)$, put
\[
 H=f(x)-f(y),\qquad h=H/\ell,\qquad k=\lceil H\rceil .
\]
Normalizing $\e^H P$ gives first marginal $\pi_f$, and Cauchy--Schwarz bounds the original mass below by one. Ordinary rejection handles $H\le H_0\ell^2$. We focus here on $H>H_0\ell^2$, where $H_0$ is a sufficiently large absolute constant. The forward procedure knows the pair and $H$.

\begin{proposition}\label{prop:search}
There is a forward experiment at a fixed pair, returning a level $J\in\{0,1,\ldots\}$ and a success bit, with the following properties. Write $p_j$ for the conditional probability of failure \emph{at} level $j$ and $q=1-\sum_j p_j$.
\begin{enumerate}
\item The cost is at most $C(k+J+1)$. One can test for failure at $j$ alone at cost at most $C(k+j+1)$. For some absolute $a>0$,
\begin{equation}\label{eq:catfail}
       p_j\le \exp\left(-a(k/\ell^2)(j+1)^6\right).
\end{equation}
\item For an absolute $c>0$ the reference law satisfies
\begin{equation}\label{eq:searchtail}
  \E_{P}\left[\one_{\{H>H_0\ell^2\}}
                   \E[\exp(cJ)\mid x,y]\right]\le C.
\end{equation}
\item A reverse trial from scratch, allowing failure, produces pairs with subprobability law
\[
        \one_{\{H>H_0\ell^2\}}\,\e^H q\,P .
\]
Its cost $Q$ including failures satisfies $\E\exp(cQ)\le C$.
\end{enumerate}
\end{proposition}

\subsection{A bracket at a random scale}
Write
\[
 F_t(z)=\E_{G\sim\gamma} u(z\cos t+G\sin t),\quad
 t_i=(\pi/2)2^{-i},\qquad V_i=F_{t_i}(x)-F_{t_i}(y).
\]
Although $V_0=0$ and $V_i\to h$, the path need not be monotone. We look for a crossing of the thresholds
\[
 b_i=\frac h2\left(1-\frac1{i+1}\right),\qquad
 w_i=\frac1{(i+1)(i+2)},\qquad b_{i+1}-b_i=h w_i/2.
\]
At each $i>0$ estimate $V_i$ with a fresh Gaussian for each term. Save $\widehat V_i$ for later visits and set $\widehat V_0=0$. To guarantee termination we force a crossing at the first power of two $R$ satisfying
\[
 (1-\cos t_R)(\norm x+\norm y)+2\sin t_R\sqrt d\le h/16 .
\]
Computing this index costs no queries. At $R$ set $\widehat V_R=h$. Lipschitz continuity gives $V_R\ge15h/16$, and we use the assigned value only to declare a crossing.

Probe $1,2,4,\ldots$ and let $2^J$ be the first probed index where $\widehat V_i\ge b_i$. Take the preceding probe (zero if $J=0$) and this crossing as bracket endpoints. Bisect, retaining a lower endpoint where the estimate is below threshold and an upper one where it is at least threshold. The left endpoint zero is always treated as below. At the end write $i,i+1$ for the endpoints. If $J=0$ then $i=0$. Otherwise $2^{J-1}\le i<2^J$. Only $O(1+J)$ oracle calls were used. To decide if $J=j$ one can stop as soon as the answer is determined, after $O(1+j)$ calls.

For each \emph{fixed} possible $i$, except on an event of probability at most $4\exp(-c h^2 w_i^2/t_i^2)$,
\begin{equation}\label{eq:pilotgap}
 \text{if $i$ is selected,}\qquad V_{i+1}-V_i\ge h w_i/4 .
\end{equation}
To avoid conditioning on selection, imagine drawing both endpoint estimates in advance. Gaussian concentration gives scale $\sqrt2\sin t_l$ at index $l$. Errors of at most $h w_i/8$ suffice at ordinary endpoints. At zero use $V_0=b_0$. For a forced upper endpoint we need only $V_R\ge b_R$, irrespective of the absolute error in the assigned value.

\subsection{Finding two close levels of smoothing}
For $J=j$ set
\[
 m=64(k+j+1),\qquad N=\lceil 8\sqrt m\rceil .
\]
Use an equally spaced grid of $N$ segments from $t_i$ down to $t_{i+1}$. At every vertex make two fresh estimates, one of $F_t(x)$ and one of $-F_t(y)$. For each use the mean of $b=\lceil\log(m+1)\rceil$ independent evaluations. Find the largest estimated increment among the $2N$ choices of side and segment, in the direction of \emph{decreasing} $t$. Break all ties deterministically. Write $z=x,g=u$ or $z=y,g=-u$ for the selected side and $s<r$ for its two angles. Put $G_t(z)=\E g(z\cos t+G\sin t)$, with the same standard Gaussian convention as above.

By telescoping, \eqref{eq:pilotgap} gives a true increment of at least $h w_i/(8N)$ on one side of some segment. If every fine estimate is accurate to within $h w_i/(64N)$, the chosen segment satisfies
\begin{equation}\label{eq:segmentgap}
             G_s(z)-G_r(z)\ge h w_i/(16N).
\end{equation}
Conditional on the coarse search, Gaussian concentration bounds the probability that any fine estimate misses this tolerance by $4(N+1)\exp(-c b h^2 w_i^2/(N^2 t_i^2))$.

\subsection{A likelihood ratio by sorting}
Set $c_0=(\cos s+\cos r)/2$ and $d_0=(\cos s-\cos r)/2$. There exist angles $\alpha,\beta\in[0,\pi/2]$ with
\[
      \cos\alpha\cos\beta=c_0,\qquad
      \sin\alpha\sin\beta=\sqrt m\,d_0.
\]
In fact $d_0\le t_i^2/(4N)$, whereas $1-c_0\ge1-\cos(t_i/2)\ge t_i^2/(2\pi^2)$. Thus $c_0+\sqrt m\,d_0\le1$. Take $\alpha+\beta=\arccos(c_0-\sqrt m\,d_0)$ and $\alpha-\beta=\arccos(c_0+\sqrt m\,d_0)$. Their sum gives $2\alpha\le\pi$ by $c_0\ge0$.

Consider first a reference experiment at fixed labels $k,j,i,z$-side and segment. Draw $Z,V_1,\ldots,V_m$ independently from $\gamma$ and fair balanced signs $\epsilon_l$ with $m/2$ plus signs. Define
\begin{equation}\label{eq:sort}
  W=\frac1{\sqrt m}\sum_{l=1}^m\epsilon_l V_l,\qquad
  z=Z\cos\alpha+W\sin\alpha,\qquad
  B_l=Z\cos\beta+V_l\sin\beta .
\end{equation}
Here $z$ is the point on the chosen side. Draw the other point independently from the standard Gaussian. Rank the columns by $g(B_l)$, breaking ties by index. Put plus signs at the largest $m/2$ values to form the reference pattern. The trial succeeds if at most $m/8$ signs disagree with this pattern.

The forward procedure generates this experiment conditional on the pair, after choosing the labels by the searches above. Draw fair balanced signs, then condition independent Gaussians on the one linear combination giving $z$. Explicitly if $\widetilde Z,\widetilde V_l$ are fresh and $\widetilde z$ their combination in \eqref{eq:sort}, add $(z-\widetilde z)\cos\alpha$ to $\widetilde Z$ and $(z-\widetilde z)\epsilon_l\sin\alpha/\sqrt m$ to $\widetilde V_l$. This is Gaussian orthogonal projection. Each $B_l$ given $z$ and the signs has marginal law
\[
 \begin{cases}
  \G(z\cos s,I\sin^2 s),&\epsilon_l=+1,\\
  \G(z\cos r,I\sin^2 r),&\epsilon_l=-1 ,
 \end{cases}
\]
since its covariance with $z$ is $(c_0+\epsilon_l d_0)I$. Under \eqref{eq:segmentgap}, success follows if at most $m/16$ evaluations differ from their conditional means by more than $h w_i/(64N)$. Pair each misplaced plus sign with a misplaced minus sign. At least one member of each pair must deviate by this much. Markov's inequality applied to the fraction of deviating columns bounds failure on a good segment by $32\exp(-c h^2 w_i^2/(m t_i^2))$, even though the $B_l$ may be dependent after conditioning.

\step{Probability and cost}
Given the pair, summing over possible $i$ at level $j$ bounds $p_j$ by
\begin{equation}\label{eq:presum}
 C\,2^j \max_{i\ \mathrm{at}\ j}
       \exp\left(-c\frac{h^2 w_i^2}{m t_i^2}\right).
\end{equation}
For $j\ge1$, $w_i/t_i$ is at least $c\,2^{2^{j-1}-2j}$. Since $h\ge k/(2\ell)$ and $m\le128 k(j+1)$, the exponent in magnitude is at least $c'(k/\ell^2)(j+1)^8$ for all $j$, after decreasing $c'$. This bound on the exponent also explains why the fine search contributes no growing prefactor in \eqref{eq:presum}. Its extra factor $C(N+1)$ is absorbed by $b\ge\log(m+1)$ in its own exponent, for sufficiently large $H_0$. Absorbing $C\,2^j$ gives \eqref{eq:catfail}. The cost assertions follow from $O(1+j+bN+m)=O(k+j+1)$.

\step{Tail of the bracket}
For $j\ge1$ we can reach level $j$ only if the probe at $l=2^{j-1}$ falls below $h/2$. This probe must be ordinary, since a forced probe ends the search. For independent standard Gaussians $X,G$, the difference
$u(X)-u(X\cos t+G\sin t)$ is centered and subgaussian with scale $t$. Indeed along the rotation its directional derivative has conditional Gaussian law with variance at most one given the rotated point. Integrate that derivative and apply Jensen to its exponential. One may first smooth $u$ and then pass to the Lipschitz limit. The same reasoning for the two independent sides bounds
\[
 \Prob_{P,\mathrm{search}}\{H>H_0\ell^2,\ J\ge j\}
             \le \exp(-c H_0^2 \ell^2/t_l^2)
\]
by pre-generating the ordinary probe, since $h>H_0\ell$ on the indicated range. This proves \eqref{eq:searchtail}.

\subsection{Running the experiment in reverse}
Propose $k\ge1$ with probability $2^{-k}$ and $j\ge0$ with probability $2^{-j-1}$. Choose $i$ uniformly among its possible values at $j$ and the side and segment uniformly among $2N$ possibilities. Call the joint proposal probability $r_*$. For the fixed labels draw $Z,V_l$ independently as in \eqref{eq:sort}, but sort $g(B_l)$ and choose the signs uniformly among the successful balanced patterns before constructing $z$. Draw the remaining member of the pair independently. Relative to the fixed-label reference this biases by
\[
        M\,\one_{\mathrm{success}}, \qquad M=\binom m{m/2}\bigg/\sum_{b=0}^{m/16}\binom{m/2}{b}^2,
\]
because changing $b$ plus and $b$ minus signs gives Hamming distance $2b$. The denominator is at most $\sum_{l\le m/8}\binom ml\le 2^{3m/4}$, by the binomial bound with parameter $1/8$. Compute $H$, require the high range and the proposed $k$, run the two ordinary searches given the pair and require all remaining labels to agree. Stop the coarse search at $2^j$ if still unsuccessful. These requirements depend only on the pair and independent search randomness. Accept the trial with probability $\e^H/(M r_*)$. Indeed
\[
      M r_* \ \ge\ \frac{2^{m/4-k-2j-1}}{2N(m+1)}
                    \ \ge\ \e^k
\]
by our choice of $m,N$. Integrate over the conditional reference columns and search variables, then sum over the labels. This gives $\e^H q$ times $P$ on the high range. Even a mismatch costs at most $C(k+j+1)$ for the proposed labels. Their geometric tails yield the exponential cost bound.

This proves \cref{prop:search}. Averaging in the fine search and tolerating a few sign errors are what keep the threshold $H_0\ell^2$ quadratic in $\ell$.

\section{A Bernoulli factory with a stopping rule based on counts}\label{sec:coin}
A Bernoulli factory uses independent coins of unknown success probability $p$ to produce a coin of probability $g(p)$. For the connection between analyticity and exponential tails, see \citet{np}. Here $p$ can be tiny, and each input coin can be costly. We need a rule under which a long run is possible only if we have already seen many ones.

\begin{lemma}\label{lem:coin}
Let $A\ge1$ and take $n=\lceil 10^5 A\rceil$. For $0\le p\le 1/(100n)$, independent $p$-coins suffice to simulate
\[
                  g(p)=\frac{A p}{1-2p}.
\]
The rule uses blocks of $n$ coins. It returns one only after observing at least one input one. If more than $k$ blocks are used, for $k\ge64$ the first $nk$ coins contain at least $k/2$ ones.
\end{lemma}
\begin{proof}
Put $z=p(1-p)^{n-1}$. Lagrange inversion gives
\begin{equation}\label{eq:lagrange}
 g(p)=\sum_{k\ge1} b_k p^k(1-p)^{nk-k},\qquad
 b_k=\frac Ak[t^{k-1}](1-2t)^{-2}(1-t)^{-k(n-1)}.
\end{equation}
To recover the coefficient of $z^k$, multiply it by $k$ and change variables in the coefficient integral. The result is the residue of $g'(t)/[t(1-t)^{n-1}]^k$ at zero. The coefficients are nonnegative and satisfy
\begin{equation}\label{eq:coeff}
        b_k\le \frac{4 A}{nk}\binom{nk}k .
\end{equation}
Indeed the coefficient of $t^{k-1}$ in the last factor alone is $\binom{nk-2}{k-1}\le \binom{nk}k/n$. Stepping down one degree multiplies it by at most $1/(n-1)$. Summing the contributions from $(1-2t)^{-2}$ gives a factor at most four. The bound $\binom{nk}k\le(\e n)^k$ now ensures convergence and the identity on the indicated interval by analyticity.

After block $k$, consider the surviving strings with exactly $k$ ones. Assign them total acceptance weight $b_k$. Each string's weight is its survival probability over the auxiliary randomness alone, before multiplying by the probability of the coin sequence. Accept a common fraction of the surviving weight at count $k$. If $k\ge64$, return zero on strings with fewer than $k/2$ ones. Continue on the remaining strings. Convolution with binomial coefficients updates the weights at each count without using $p$.

We must check that enough weight survives. Choose a uniform string of length $nk$ with exactly $k$ ones. For $l\le k$ the number $X_l$ of ones in the first $nl$ positions has a hypergeometric distribution with mean $l$ and
$\Prob(X_l<l/2)\le\e^{-l/8}$. For $t>0$, $\E\e^{-tX_l}$ is the mean of products of $nl$ distinct entries from a list of $k$ copies of $\e^{-t}$ and $nk-k$ ones. Averaging any two entries preserves their sum and increases their product, so this mean is largest at equal entries. Thus $\E\e^{-tX_l}\le(1-(1-\e^{-t})/n)^{nl}\le\e^{-l(1-\e^{-t})}$. Take $t=\log 2$ and apply Markov's inequality. Thus earlier stops with output zero affect at most $\sum_{l\ge64}\e^{-l/8}<1/10$ of the strings.

Earlier acceptances removed at most the fraction
\[
 \sum_{l=1}^{k-1} b_l\,\binom{n(k-l)}{k-l}\bigg/\binom{nk}k
 \ \le\ \frac{40 A}n
       \sum_{l=1}^{k-1}\frac1l\sqrt{\frac{k}{l(k-l)}}\ <\ 1/10 .
\]
Indeed $\binom{nu}u(1/n)^u(1-1/n)^{(n-1)u}$ lies between $1/(5\sqrt u)$ and $1/\sqrt u$ by Stirling's bounds for $u\ge1,n\ge2$. Apply this at $u=l,k-l,k$ and use \eqref{eq:coeff}. The last sum is less than ten by splitting at $k/2$. This leaves more than enough weight for \eqref{eq:coeff} itself. The continuation condition gives almost sure termination by the law of large numbers, including $p=0$. Summing the accepted masses gives \eqref{eq:lagrange}.
\end{proof}

\section{Removing the unknown success probability}\label{sec:reciprocal}
On the high range the reverse trial gives weight $\e^H q$. We need to cancel $q$, an unknown probability that depends on the pair. Repeating the full search for every input coin could be expensive each time we encounter the same unusual pair. We run it once. Only on failure do we need further searches, each with a prescribed horizon.

\begin{proposition}\label{prop:recip}
At any high pair one can generate $R_*\in[1,5]$ with conditional expectation $1/q$. For its cost $Q_*$ there is an absolute $\eta>0$ such that
\begin{equation}\label{eq:recipmgf}
       \E_P\left[\one_{\{H>H_0\ell^2\}}\e^H
         \E\big[\exp(\eta Q_*/\ell^2)\mid x,y\big]\right]
                    \le \exp(C\ell^2).
\end{equation}
\end{proposition}
Fix the pair until the final integration. Write
\[
 P_i=\sum_{j=0}^i p_j,\qquad F_i=\frac1{1-P_i},\qquad P_{-1}=0,\quad F_{-1}=1.
\]
The algorithm never evaluates these quantities. Choose $H_0$ large enough that $\sum p_j\le1/4$ by \eqref{eq:catfail}. We use the identities
\begin{equation}\label{eq:telescoperecip}
 F_j-F_{j-1}=p_j F_j F_{j-1}
   = F_{j-1}\frac{2r_j}{1-2r_j},\qquad r_j=p_j F_{j-1}/2.
\end{equation}

\subsection{Bounded estimators on finite horizons}
To construct $B_i\in[1,2]$ with mean $F_i$, start with $B_{-1}=1$. Independently sample $j\ge0$ with probabilities $\delta_j=1/((j+1)(j+2))$. If $j>i$ return one. Otherwise proceed as follows.
\begin{enumerate}
\item To generate an $r_j$-coin, test whether a fresh forward experiment fails at level $j$ using only the horizon $j$. Only if it does, draw a fresh $B_{j-1}$ and return a one with probability $B_{j-1}/2$. In all other cases return zero.
\item Run \cref{lem:coin} with $A_j=4/\delta_j$ on independent such coins. If its answer is zero, set $X_j=0$. On a one draw a fresh $B_{j-1}$, and let $X_j$ be a coin of probability $B_{j-1}/2$.
\item Return $B_i=1+X_j$.
\end{enumerate}
Each recursive call decreases the horizon. Since $r_j\le p_j$ and $n_j=\lceil 10^5 A_j\rceil\le C(j+1)^2$, increasing $H_0$ gives $r_j\le1/(100n_j)$ simultaneously at all levels. By induction and \eqref{eq:telescoperecip}, $\delta_j\E X_j=F_j-F_{j-1}$. This proves the mean and range assertions.

\subsection{Cost of a bounded estimator}
Write $s=k/\ell^2\ge H_0$ and $D_i$ for the cost of generating $B_i$. We claim that, for a sufficiently small absolute $\eta>0$,
\begin{equation}\label{eq:boundedmgf}
       \E\exp(\eta D_i/\ell^2)
          \le \exp\big( (a/8)s(i+1)^4\big).
\end{equation}
Here $a$ is the fixed constant of \eqref{eq:catfail}. All lower bounds on $H_0$ below are absolute. The result is immediate at $i=-1$.

Condition on a chosen $j\le i$. Set
\[
      v=a s(j+1)^6,\qquad d_0=C\eta s(j+1),\qquad n=n_j.
\]
We may and do choose $H_0$ large and then $\eta$ small enough that for all $j$
\[
 v\ge10^5,\qquad
 1000\log(2n)\le v,\qquad
 1000 n d_0\le (a/32)s(j+1)^4 .
\]
A horizon-$j$ failure test costs at most $C(k+j+1)$, contributing at most $d_0$ to the exponent for one input coin. A $B_{j-1}$ call contributes a moment factor at most $\e^{v/8}$ by induction. It is invoked in an input coin with probability at most $\e^{-v}$. Thus for the cost $D$ and result $Y$ of one input coin we have
\[
 \E\e^{\eta D/\ell^2}\le \e^{d_0}(1+\e^{-7v/8}),\qquad
 \E[\e^{\eta D/\ell^2}\one_{\{Y=1\}}]\le \e^{d_0}\e^{-7v/8}.
\]
The second inequality keeps track of how much more a coin can cost when it returns one.

Imagine drawing independent coins and recording their costs in advance. For termination within the first 64 blocks charge all $64n$ coins. A final call to $B_{j-1}$ requires at least one observed one. A union bound over its position gives the following contribution to the exponential moment,
\[
    \e^{64n d_0}(1+\e^{-7v/8})^{64n}
                  (1+64n\e^{-7v/8}\e^{v/8})
             \ \le\ 2\e^{64n d_0}.
\]
For termination in block $b>64$ there must be at least $l=\lceil(b-1)/2\rceil$ ones among the first $(b-1)n$ coins. Charge all $bn$ costs and allow one final $B_{j-1}$ call. The contribution is at most
\[
   \e^{v/8+bn d_0}(1+\e^{-7v/8})^{bn}
                  \binom{bn}{l}\e^{-7vl/8}\ \le\ \e^{-vb/8}.
\]
Here $\binom{bn}{l}\le(3\e n)^l$, and the displayed choices of $v,d_0$ suffice. Summing and using $v/(j+1)^2=a s(j+1)^4$ gives a bound of at most $\exp((a/8)s(j+1)^4)$, enlarging $H_0$ so that $a s\ge10^5$. Averaging over $j$ proves \eqref{eq:boundedmgf}.

\subsection{One full search}
Run one full forward experiment. On success take $R_*=1$. On failure at level $j$, draw independent $B_{j-1},B_j$ and set
\[
                     R_*=1+B_{j-1}B_j.
\]
Its mean is $1+\sum p_j F_{j-1}F_j=1/q$ by \eqref{eq:telescoperecip}. The moment on failures at the fixed pair is bounded by
\[
 \sum_{j\ge0}\exp\left(
  -as(j+1)^6 + C\eta s(j+1) + (a/4)s(j+1)^4\right)\le C
\]
by \eqref{eq:catfail} and \eqref{eq:boundedmgf}. On success we need only pay for the single full search. Its cost is bounded by $C(k+J+1)$. Under $P$, $H$ is centered and $\sqrt2\ell$-subgaussian by Gaussian concentration. Consequently Cauchy--Schwarz, \eqref{eq:searchtail} and a further decrease of $\eta$ give \eqref{eq:recipmgf}. This proves \cref{prop:recip}.

\section{The exact sampler and the deterministic cap}\label{sec:final}
Let $C_0=\exp(H_0\ell^2)$.

\textbf{One independent trial.}
\begin{enumerate}
\item With probability $C_0/(C_0+5)$ draw an ordinary pair, require $H\le H_0\ell^2$ and accept with probability $\e^H/C_0$.
\item Otherwise run the reverse trial of \cref{prop:search}. If it produces a pair, draw $R_*$ by \cref{prop:recip} on fresh randomness and accept with probability $R_*/5$.
\item On acceptance output $x$. Otherwise restart.
\end{enumerate}

The two branches contribute a total accepted measure of $\e^H P/(C_0+5)$. The output thus has law $\pi_f$ and each trial succeeds with probability $p\ge1/(C_0+5)$. Writing $Q$ for the cost of one trial, we have
\[
               \E\exp(\eta' Q/\ell^2)\le \exp(C\ell^2)
\]
for a small enough absolute $\eta'>0$. Indeed use Cauchy--Schwarz for reverse cost and correction cost, taking the latter to be zero on reverse failure. For the correction the pair subprobability is dominated by $\one_{\{H>H_0\ell^2\}}\e^H P$.

There exists $\lambda=\exp(-C'\ell^2)$ with $\E(\e^{\lambda Q}-1)\le p/4$ by convexity in the exponent and the moment bound, choosing $C'$ sufficiently large. The total cost $N$ through success then satisfies
\[
 \E\e^{\lambda N}=
 \frac{\E[\e^{\lambda Q}\one_{\mathrm{success}}]}
      {1-\E[\e^{\lambda Q}\one_{\mathrm{failure}}]}
 \le\frac{p+p/4}{p-p/4}\le2.
\]
This calculation allows the cost of a trial to depend on its outcome. Stop before exceeding $\lceil\lambda^{-1}\log(2/\varepsilon)\rceil$ queries and return a fixed fallback on timeout. By coupling, the TV error is at most $\varepsilon$. This proves \cref{th:budget}.

\section{When the Lipschitz bound also grows}\label{sec:joint}
Write $D_\varepsilon(L)$ for the smallest deterministic cap valid in every dimension and put $z=\log(2/\varepsilon)$. We have settled its order at unit Lipschitz bound. To see how it changes with $L$, we combine the mixture Poincar\'e and pilot estimates of \cref{sec:transport,sec:pilot} for an upper bound. For the lower bound we hide several independent directions in the same tilt.

\begin{theorem}\label{th:joint}
Write $\mathcal T_L=(1+L)\exp(L^2/8)$. For $L\ge1$ and $0<\varepsilon\le 1/2$ we have
\begin{equation}\label{eq:jointup}
                     D_\varepsilon(L)\le C\mathcal T_L z.
\end{equation}
For $L\ge4$, any integer $1\le k\le \exp(L^2/2)$ and $\varepsilon\le\exp(-C'k)$, we have
\begin{equation}\label{eq:jointlo}
 D_\varepsilon(L)\ \ge\ c\,\mathcal T_L\sqrt k\,
                      \exp\left(\frac{\log^2 k}{2L^2}\right).
\end{equation}
All constants are absolute. In \eqref{eq:jointlo} one can take $c=2^{-16}$ and $C^\prime=15\log 2$.
\end{theorem}

For sufficiently large $z$ with $\log z\le L^2/2$, we may replace $k$ by $z$ in the lower bound up to absolute factors. This rules out an additive bound of order $O(\mathcal T_L+z)$. A gap remains between the two estimates in the joint regime. The upper bound \eqref{eq:jointup} uses an approximate sampler. The single exact algorithm in \cref{th:budget} has an exponential moment at a larger cost scale.

\subsection{A return chain for the upper bound}
By the pilot estimate in \cref{sec:pilot}, one can estimate $\log Z_f$ to within one with probability at least $9/10$ using at most $C\mathcal T_L$ calls \emph{in expectation}. Here $Z_f=\int\e^f\D\gamma$. Stop each repetition at a sufficiently large multiple of this cost and substitute an arbitrary value on timeout. Its error probability is now at most $1/5$ by Markov's inequality. Take the median of $C z$ independent repetitions, rounding counts up throughout the argument. By the binomial tail bound the resulting $a$ satisfies $|\log Z_f-a|\le1$ except with probability at most $\varepsilon/4$.

Condition on a good $a$. Let $p=Z_f/(\e^a+Z_f)$ and $\mu=(1-p)\gamma+p\pi_f$, with $1/4<p<3/4$. The proximal kernel $K$ for $\mu$ first adds $\G(0,L^{-2}I)$ noise to the state and then resamples the original point from its conditional distribution given that noisy observation. It is a positive self-adjoint Markov operator on $L^2(\mu)$. The transport theorem and the energy estimate for $K$ in \cref{sec:transport,sec:pilot} give
\[
 \mathcal C_{\mathrm P}(\mu)\le C\e^{L^2/8}/L,\qquad
 \|K\|_{L^2_0(\mu)}\le
 \frac{\mathcal C_{\mathrm P}(\mu)}{\mathcal C_{\mathrm P}(\mu)+L^{-2}} .
\]
Here $L^2_0$ denotes the centered subspace. In particular for $m=\lceil C_1\mathcal T_L\rceil$ with $C_1$ sufficiently large, $K^m$ has norm at most $1/8$ there. Each proximal conditional is a tilt of a Gaussian of covariance $(1+L^2)^{-1}I$ by the potential $\log(1+\e^{f-a})$. After standardization this is at most unit Lipschitz for \emph{every} $a$ and observation. By \cref{th:budget} each update has a uniform exponential cost moment at an absolute scale.

Introduce a single state $o$ representing the reference component, with extended stationary law $\nu=(1-p)\delta_o+p\pi_f$. To take one step of a kernel $Q$, replace $o$, if present, by a fresh $\gamma$ draw. Apply $K^m$ and at the resulting point $x$ output $x$ with probability $(1+\e^{a-f(x)})^{-1}$, otherwise $o$. The initial replacement and the final label draw are adjoints as conditional expectations under the natural coupling of $\nu$ and $\mu$. Both are contractions, preserving constants. Hence $Q$ is positive self-adjoint with centered norm at most $1/8$. In particular
\[
      q_0=Q(o,\R^d)\ge 7p/8
\]
by applying the gap bound to $\one_{\{o\}}$. From $o$ the first visit to $\R^d$ has law $\sigma=Q(o,\cdot)|_{\R^d}/q_0$. Reversibility gives $\D\sigma/\D\pi_f\le p/((1-p)q_0)\le 5$.

Observe the chain only when it visits $\R^d$, counting consecutive visits separately. Writing $T=\R^d$ for this part of the state space, the resulting kernel is
\[
                M=Q_{TT}+Q_{To}\,Q_{oT}/q_0 .
\]
It is positive and reversible for $\pi_f$. For a centered function $v$ on $T$, extend it by $v(o)=\int v\,\D\sigma$. Then $Qv(o)=v(o)$ and $Qv|_T=Mv$. The gap inequality therefore gives
\[
 p\langle v,(I-M)v\rangle_{\pi_f}
   =\langle v,(I-Q)v\rangle_\nu
   \ge (7/8)\Var_\nu v\ge (7/8)p\Var_{\pi_f} v .
\]
Thus starting at $o$ and returning the point at the $\lceil C_2 z\rceil$th visit to $T$ gives TV error at most $\varepsilon/4$ by $L^2$ contraction from $\sigma$.

Between visits at most one step from $T$ and a geometric number of steps from $o$ are needed, with $q_0\ge7/32$. This also bounds the initial wait. Stop after $C_3 z$ extended steps at an additional cost in error of at most $\varepsilon/4$, by the exponential moment of that geometric law. The number of proximal steps is now bounded by $C_4\mathcal T_L z$. Count one additional value query for each final label draw in an extended step. Their query counts have uniform conditional exponential moments, so iterating conditional expectations and applying Markov's inequality permits a further truncation at $C_5\mathcal T_L z$ queries with error at most $\varepsilon/4$. Enforce both caps also for a bad pilot. Including the pilot calls proves \eqref{eq:jointup}.

\subsection{An obstruction involving many hidden directions}
Choose $k$ independent uniform unit vectors $v_1,\ldots,v_k$ in dimension $m$. Set
\[
 h=L/2+(\log k)/L,\qquad R_m=\sqrt m+m^{1/4},\qquad
 g(t)=\min(1,t_+).
\]
For $S\subseteq\{1,\ldots,k\}$ use coordinates $(x_0,x')$ and the $L$-Lipschitz potential
\[
 f_S(x)=\max\left\{g(x_0),\ 
     \max_{i\in S} L\min\{(\ip{v_i}{x'}-h)_+,(R_m-\norm{x'})_+\}\right\},
\]
retaining just the first term for $S=\varnothing$. To detect whether the algorithm has learned every hidden direction, compare the probabilities of $x_0>0$ over all subsets using the alternating sum with signs $(-1)^{|S|}$.

\step{What the algorithm can learn}
Draw $S$ with independent fair membership bits. Grant an algorithm additional information whenever a query has $\norm{x'}<R_m$ and $\ip{v_i}{x'}>h$, whether or not $i\in S$. Reveal the corresponding direction and bit. This suffices to simulate every value reply. A fixed point reveals each initially unknown direction with probability at most
\[
 q_m=\Prob\{\sqrt m\, (v_1)_1>h\sqrt m/R_m\}
                   \ \longrightarrow\ q=\phibar(h).
\]
After any transcript the remaining directions are conditionally independent, each restricted by the previous misses, and their remaining bits are independent fair coins. Indeed at each fixed next query the tests on the unrevealed directions are separate and independent of their bits. For $nq_m\le1/2$, at any step the conditional probability of hitting a specified unrevealed direction is at most $q_m/(1-nq_m)\le 2q_m$. Assign a first reveal time in $1,\ldots,n$ to each of the $k$ directions. Conditional multiplication along the transcript, including simultaneous hits, bounds the probability of any such assignment by $(2q_m)^k$. Therefore the probability of revealing all directions by $n$ queries is at most $(2nq_m)^k$.

As long as one bit remains hidden, the conditional expectation of $(-1)^{|S|}$ times the output event indicator is zero. Averaging over the directions therefore bounds the absolute alternating sum of the algorithm's event probabilities by $2^k(2nq_m)^k$. If each input allows TV error $\varepsilon$, the corresponding sum for the target can be larger by at most $2^k\varepsilon$.

\step{The corresponding target probabilities}
For fixed $L,k$, let $m\to\infty$. The Gram matrix of the directions converges in probability to the identity, and $R_m-\norm{X'}\to\infty$ in probability for $X'\sim\gamma$. Thus for $j=|S|$ the averaged target probability converges to the one with independent standard normal projections and no radial cutoff. For instance the conditional Gaussian integrals converge in probability by the Gram matrix convergence and a uniform second moment bound from $\e^{f_S}\le\e+\sum_i \exp(L\ip{v_i}{X'})$. The cutoff changes these integrals by $o(1)$ by truncating the projections to a fixed compact interval first. Denominators are at least one.

Let $G$ be standard normal and $D_r=\Phi(h+r/L)$, $r\ge0$. The limiting target probability is $1/2+U_j/Z_j$, where
\begin{align}
 Z_j&=Z_0+\int_0^\infty (1-D_r^j)\,\mu(\D r),
 & Z_0&=\E\e^{g(G)},\qquad
 \mu(\D r)=\e^r\Prob(g(G)<r)\,\D r,\label{eq:Zj}\\
 U_j&=\tfrac12\int_0^1 \e^r\Prob(g(G)>r)D_r^j\,\D r .\label{eq:Uj}
\end{align}
These follow by integrating the tail formula for the exponential. In \eqref{eq:Uj} the contributions from a cap already above $r$ cancel between the two signs of $G$. We have $U_0>0$ absolute. Since $L/2\le h\le L$,
\begin{align*}
 A&=\int_0^\infty (1-D_r)\,\mu(\D r)
 \ge \tfrac12\int_0^\infty\e^r\phibar(h+r/L)\,\D r\\
 &=\tfrac12\big(\e^{L^2/2-Lh}\Phi(L-h)-\phibar(h)\big)
 \ge \frac1{8k}.
\end{align*}
For the last inequality $\e^{L^2/2-Lh}=1/k$ and $k\phibar(h)\le 1/(h\sqrt{2\pi})$ since $k\e^{-h^2/2}=\e^{-(h-L)^2/2}$.

\step{A positive alternating sum}
Define $\Delta v_j=v_j-v_{j+1}$ and $V_j=1/Z_j$. The same integral with $\Prob(g(G)<r)\le1$ gives $A\le1/k$. Thus for $0\le j\le k$,
\[
 Z_j\le Z_0+jA\le4,\qquad
 -\Delta Z_j=\int D_r^j(1-D_r)\,\mu(\D r)\ge (1-k\phibar(h))A\ge\frac1{10k},
\]
where $h\ge2$ gives $k\phibar(h)\le1/5$. For every $s\ge1$,
$-\Delta^s Z_j=\int D_r^j(1-D_r)^s\,\mu(\D r)\ge0$, and $\Delta^s U_j\ge0$ by \eqref{eq:Uj}. Apply the finite-difference product rule to $Z_jV_j=1$ to get
\[
 Z_j\Delta^s V_j=
 \sum_{i=1}^s\binom si (-\Delta^i Z_j)\Delta^{s-i}V_{j+i}.
\]
Induction shows that all terms are nonnegative. Keeping just $i=1$ gives
$\Delta^s V_j\ge s\,\Delta^{s-1}V_{j+1}/(40k)$ when $j+s\le k$. Apply the product rule again and iterate to obtain
\[
 \sum_{j=0}^k(-1)^j\binom kj\frac{U_j}{Z_j}
 =\Delta^k(UV)_0
 \ge U_0\Delta^kV_0
 \ge\frac{U_0}4\frac{k!}{(40k)^k}\ge 2^{-13k}.
\]
Here $U_0\ge\phibar(1)/2>1/16$ and $k!\ge(k/\e)^k$.

The constant half cancels from the alternating sum. When $nq<1/4$ we can pass to the dimension limit in the transcript estimate, obtaining
\[
  2^{-13k}\le 2^k((2nq)^k+\varepsilon).
\]
For $\varepsilon\le2^{-15k}$, $(2nq)^k\ge2^{-14k}-2^{-15k}\ge2^{-15k}$. Thus $nq\ge 2^{-16}$, also true if $nq\ge1/4$. Finally $1/q\ge\sqrt{2\pi}\,h\e^{h^2/2}$ and $\sqrt{2\pi}\,h\ge1+L$ for $L\ge4$. This proves \eqref{eq:jointlo}.

\step{Consequences for exact algorithms}
Write $W(t)=\mathcal T_L\sqrt t\exp(\log^2t/(2L^2))$. For each admissible $k$, truncate at $\lfloor2^{-17}W(k)\rfloor$ queries. Since this cap is strictly below \eqref{eq:jointlo}, some input must have $\Prob(N>2^{-17}W(k))>2^{-15k}$ by coupling. For $1\le r\le\exp(L^2/2)$ take $k=\lfloor r\rfloor$. Then $k\ge r/2$ and $\log^2r-\log^2k\le2\log 2\log r\le L^2\log 2$, so $W(k)\ge W(r)/2$. Thus the worst-case $L^r$ norm of each exact algorithm is at least
\[
 2^{-17}W(k)\,2^{-15k/r}\ge2^{-33}\mathcal T_L\sqrt r\exp\left(\frac{\log^2r}{2L^2}\right).
\]
Here the order of the moment can grow with the Lipschitz bound. For any fixed order the estimate is consistent with \cref{thm:main}.

\section{Lower bounds for rounded output and finite oracle inputs}\label{sec:roundlower}
Can rounding the output make sampling easier? Can more queries compensate for coarse inputs? The two bounds below complement \cref{thm:word}.

\begin{proposition}[Query cost after output rounding]\label{prop:roundcost}
For nearest-coordinate rounding $[\,\cdot\,]_b$ at any integer $b\ge0$, replace the target law in the definition of $C_\varepsilon(L)$ by the law of $[X]_b$ for $X\sim\pi_f$ and restrict to $f(0)=0$. The lower bound of \cref{cor:constant} still holds, uniformly in $b$. In particular the query order of \cref{thm:word} is sharp for this target at any fixed $0<\varepsilon\le1/2$.
\end{proposition}

\begin{proof}
Let $R_b$ denote scalar rounding and $G$ a standard normal. Set $m(t)=\E R_b(G+t)$. Symmetry gives $m(0)=0$. Differentiating the Gaussian density in the convolution and bounding the rounding error by $1/2$ gives
\[
 m'(t)=\E[G R_b(G+t)]\ge1-\tfrac12\E|G|>0.60,\qquad
 \Var(R_b(G+t))\le\E(|G|+1/2)^2<2.1 .
\]
For every unit $v$ and $Y\sim\G(Lv,I_d)$, independence now gives
$\E\ip v{[Y]_b}\ge0.60L$ and $\Var(\ip v{[Y]_b})<2.1$. Let $A_v'=\{z:\norm z\le2\sqrt d,\ \ip vz>L/3\}$. Under $[Y]_b$ its probability is at least $1-O(L^{-2})-o_d(1)$ by Chebyshev's inequality and $\norm{[Y]_b-Y}\le\sqrt d/2$, taking $d\to\infty$ first at fixed $L$.

Use the hard function of \cref{prop:lower} at $h=L/2-(\log x)/L$ for fixed $x>0$ and sufficiently large $L$. Removing the radial cutoff changes the target by $o_d(1)$ in TV uniformly in $v$, since the lost unnormalized mass is independent of the orientation and tends to zero by the same domination as in that proof. Above height $h$ the uncut tilted measure before normalization is exactly $x$ times the law of $Y$ restricted to $\ip vY>h$. Its normalizer is $\Phi(h)+x\Phi(L-h)$. Under $Y$ the restriction loses probability $\Phi(h-L)$, tending to zero as $L$ grows. Thus the rounded target mass of $A_v'$ has iterated lower limit at least $x/(1+x)$.

Fix an output $z$ of the zero-input run. For uniform $V$, the probability of $z\in A_V'$ is at most $\Prob(\sqrt d\, V_1>L/6)$, which converges to $\phibar(L/6)$. The hidden run produces the same output unless a query hits the original cap. Hence the probability that all queries miss is at most
\[
 1-\E_V\pi_{f_V}\{X:[X]_b\in A_V'\}+\varepsilon+\Prob(\sqrt d\, V_1>L/6).
\]
Apply \cref{cor:constant} to the queries alone, allowing an empty list. The extra term vanishes in the iterated limit, leaving the same constant. The argument allows exact real queries. It covers any algorithm that must work for every valid table, since we can round exact replies at the requested points to simulate such a table.
\end{proof}

\begin{proposition}[External precision]\label{prop:gridlower}
Fix $L\ge1$, $b\ge0$ an integer and $d\ge1$. Suppose each query coordinate $i$ must belong to a fixed, known alphabet $\mathcal A_i\subset\R$ of at most $M$ values, with $M\ge1$. Even with exact replies and unrestricted query count, the worst-case TV error for the rounded target over $L$-Lipschitz functions satisfying $f(0)=0$ is at least
\[
                 c\min\{1,L\sqrt d/M\},\qquad c=1/160000 .
\]
For an unbounded dyadic input grid of mesh $a=2^{-t}$, $t\ge0$ an integer, the bound is $c\min\{1,La\sqrt d\}$. If instead the replies may be any fixed table of absolute error at most $\eta$, the error is at least $c\min\{1,\eta\}$ even with unrestricted input precision.
\end{proposition}

\begin{proof}
Let $\mathcal A=\prod_i\mathcal A_i$ and $\delta=1/(4M)$. In each interval $[0,1]$ and $[1,2]$ the points at distance at least $\delta$ from $\mathcal A_i$ have length at least $1/2$, since $M$ intervals of length $2\delta$ cover at most half the interval. The same property holds for $\mathcal A_i=a\mathbb Z$ with $\delta=a/4$, by taking the middle half of each grid cell.

Let $G\sim\gamma$ and $W_i=\one_{\{\dist(G_i,\mathcal A_i)\ge\delta\}}$. Use nonempty alphabets, enlarging any empty one to a singleton. The event $E=\{1\le G_1\le2,\ W_1=1\}$ has probability at least $\phi(2)/2>1/40$. For $i>1$, $\Prob(W_i=1)\ge\phi(1)/2>1/10$. Conditionally on $E$, the count $W=\sum_i W_i$ has mean at least $d/10$ and is bounded by $d$. Hence $W\ge d/20$ with conditional probability at least $1/20$. With probability at least $1/800$ we therefore have both $G_1\ge1$ and $\dist(G,\mathcal A)\ge\delta\sqrt{d/20}$.

The $L$-Lipschitz function $f(z)=\min\{1,L(z_1-1/2)_+,L\dist(z,\mathcal A)\}$ vanishes at the origin and every possible query point. The preceding event gives
$\E f(G)\ge\min(1,4L\delta\sqrt d)/(800\cdot18)$.
Let $A$ be the event that the first rounded coordinate is positive. The entire support of $\e^f-1$ up to null boundaries lies in its preimage, and $p=\Prob([G]_b\in A)\le1/2$. The increase in mass of this event under the tilt is
\[
 (1-p)\frac{\E\e^{f(G)}-1}{\E\e^{f(G)}}\ge \frac{\E f(G)}{2\e}.
\]
The two inputs give the same transcript and hence the same output law. By the triangle inequality, one input incurs at least half the increase above. This proves both bounds on input precision. For the reply bound compare zero with $\min\{1,\eta,L(z_1-1/2)_+\}$. The all-zero table is valid for both and the same event separates their targets.
\end{proof}

For $L\ge1$, a fixed decoding of $w$ bits per coordinate gives $M\le2^w$, so $\varepsilon<c$ requires $w\ge\log_2(cL\sqrt d/\varepsilon)$. With \cref{thm:word} this settles the order of the common external word length for small error and fixed decoding. These bounds leave internal precision and adaptive alphabets undetermined.

\section{Application to proximal sampling}
\label{app:proximal}

\noindent\textbf{Corollary (Proximal sampling).}
\emph{Let $V\colon\R^d\to\R$ be $G$-Lipschitz, $G>0$, and suppose $\pi(\D x)\propto\e^{-V(x)}\D x$ is a probability law. Starting from $X_0\sim\rho_0$, let $K$ be the transition}
\[
 Y_j=X_j+G^{-1}Z_j,\qquad
 X_{j+1}\sim q_{Y_j,G^{-2}},\quad Z_j\sim\gamma
\]
\emph{with fresh independent Gaussian noise. For every $k\ge1$, the first $k$ transitions can be simulated exactly with fewer than $164k$ expected value queries. Write $\rho_k=\rho_0 K^k$. If $V$ is convex,}
\[
 \KL(\rho_k\|\pi)\le \frac{G^2W_2^2(\rho_0,\pi)}{k}.
\]
\emph{Without convexity, if $\pi$ has Poincar\'e gap $\alpha>0$, then}
\[
 \chi^2(\rho_k\|\pi)
 \le (1+\alpha/G^2)^{-2k}\chi^2(\rho_0\|\pi).
\]
\emph{For the largest $\alpha$ such that $\alpha\Var_\pi h\le\E_\pi\|\nabla h\|^2$, the $L^2(\pi)$ spectral gap of $K$ satisfies}
\[
 \frac{\alpha}{G^2+\alpha}\le \operatorname{gap}(K)
 \le \min\!\left\{\frac{4\alpha}{G^2},\frac1{d+1}\right\}.
\]

\begin{proof}
Given $Y_j=y$, the log weight $u\mapsto-V(y+u/G)$ is $1$-Lipschitz. \Cref{thm:explicit} bounds the conditional expected cost uniformly in $y$. Each evaluation costs one query to $V$. Summing conditional expectations proves the cost bound. The convergence estimates follow from \citet[Theorems~2 and~4]{ccsw} at $\eta=G^{-2}$.

At stationarity write $X\sim\pi$ and $Y=X+Z/G$ with independent $Z\sim\gamma$. The operator $K$ is positive and self-adjoint, with
\[
 \langle h,(I-K)h\rangle_\pi=\E\Var(h(X)\mid Y).
\]
Applying the one-step $\chi^2$ bound to densities $1+t h$ for bounded centered $h$ and small $t$ and then using density bounds $\|K\|_{L^2_0(\pi)}$ by $(1+\alpha/G^2)^{-1}$, proving the lower gap bound.

For the converse take smooth compactly supported $h$. Let $\nu=\Law(X\mid Y=y)$ and $w=\D\nu/\D\G(y,G^{-2}I)$. Choose $a$ so that $(h-a)\sqrt w$ has Gaussian mean zero. Gaussian Poincar\'e and $\|\nabla\log w\|\le G$ almost everywhere give, in $L^2(\nu)$,
\[
 \|h-a\|_2\le G^{-1}\|\nabla h\|_2+\tfrac12\|h-a\|_2 .
\]
Hence $\Var_\nu h\le 4G^{-2}\E_\nu\|\nabla h\|^2$. Averaging over $Y$ and taking the infimum of the Rayleigh quotient gives $\operatorname{gap}(K)\le4\alpha/G^2$.

Finally, Poincar\'e applied to truncated coordinates gives finite covariance $\Sigma$. Integration by parts with a cutoff yields
\[
 d=\E\langle X-\E X,\nabla V(X)\rangle
 \le G\sqrt{\operatorname{tr}\Sigma}\le G\sqrt{d/\alpha}.
\]
Thus $\alpha\le G^2/d$ and $\lambda=\|\Sigma\|_{\rm op}\ge d/G^2$. Along a top eigenvector, the best linear predictor of the centered coordinate from $Y$ has mean squared error $\lambda/(1+G^2\lambda)$. Conditional expectation minimizes this error, so the same coordinate in the gap formula gives $\operatorname{gap}(K)\le1/(1+d)$.
\end{proof}

For convex $V$, KL error $\varepsilon$ requires at most
$O(1+G^2 W_2^2(\rho_0,\pi)/\varepsilon)$ expected queries. Under the Poincar\'e assumption, \citet[Theorem~4]{ccsw} also give the following bound for R\'enyi divergence. For $q\ge2$ and $0<\varepsilon\le1/2$, $D_q(\rho_k\|\pi)\le\varepsilon$ is attainable in
\[
 O\!\left(\frac{qG^2}{\alpha}
 \left[D_q(\rho_0\|\pi)+\log(1/\varepsilon)\right]\right)
\]
expected queries. The per-step cost is dimension-free. For the optimal $\alpha$, the relaxation time $1/\operatorname{gap}(K)$ is $\Theta(G^2/\alpha)$ and at least $d+1$. This lower bound is specific to the proximal chain.

\bookmark[level=0,dest=page.1]{Main paper}
\bookmark[level=1,dest=section.1]{1. Introduction and model}
\bookmark[level=2,dest=theorem.1]{Theorem 1. Sharp query order}
\bookmark[level=2,dest=theorem.2]{Theorem 2. Explicit unit-scale cost}
\bookmark[level=2,dest=theorem.3]{Theorem 3. Exponential work tail}
\bookmark[level=2,dest=subsection.1.2]{1.2. Restricted Gaussian oracles and related work}
\bookmark[level=2,dest=table.caption.1]{Table 1. Query bounds for one conditional draw}
\bookmark[level=1,dest=section.2]{2. Why the exponent is one eighth}
\bookmark[level=2,dest=proposition.4]{Proposition 4. Mixture estimate}
\bookmark[level=1,dest=section.3]{3. From estimates to an exact sample}
\bookmark[level=1,dest=section.4]{4. The unit Lipschitz bound}
\bookmark[level=1,dest=section.5]{5. Deterministic query budgets}
\bookmark[level=1,dest=section.6]{6. Scope and open questions}
\bookmark[level=1,dest=section*.2]{Impact statement}
\bookmark[level=1,dest=section*.3]{References}
\bookmark[level=0,dest=appendix.A]{Sharp query order and precision}
\bookmark[level=1,dest=appendix.A]{A. Proof guide and perturbation model}
\bookmark[level=2,dest=theorem.5]{Theorem 5. Robust upper bound}
\bookmark[level=1,dest=appendix.B]{B. A cap at the critical height}
\bookmark[level=2,dest=proposition.6]{Proposition 6. Adaptive lower bound}
\bookmark[level=2,dest=lemma.7]{Lemma 7. Gaussian orthant comparison}
\bookmark[level=2,dest=corollary.8]{Corollary 8. Leading lower constant}
\bookmark[level=1,dest=appendix.C]{C. Exact rejection from a log bound}
\bookmark[level=2,dest=lemma.9]{Lemma 9. Allocation}
\bookmark[level=1,dest=appendix.D]{D. A unit-scale proposal}
\bookmark[level=2,dest=lemma.10]{Lemma 10. Local proposal}
\bookmark[level=2,dest=corollary.11]{Corollary 11. Starting the recursion}
\bookmark[level=1,dest=appendix.E]{E. Transport at the barrier scale}
\bookmark[level=2,dest=theorem.12]{Theorem 12. Transport and the mixture gap}
\bookmark[level=1,dest=appendix.F]{F. Estimating a log normalizer}
\bookmark[level=2,dest=proposition.13]{Proposition 13. Pilot estimates}
\bookmark[level=1,dest=appendix.G]{G. Exact correction along a Brownian path}
\bookmark[level=2,dest=lemma.14]{Lemma 14. Step bounds}
\bookmark[level=1,dest=appendix.H]{H. The normalizer and the cost of recursion}
\bookmark[level=1,dest=appendix.I]{I. Precision and consequences}
\bookmark[level=2,dest=corollary.15]{Corollary 15. Rounded data and output}
\bookmark[level=2,dest=proposition.16]{Proposition 16. Fresh random replies}
\bookmark[level=2,dest=theorem.17]{Theorem 17. Finite arithmetic}
\bookmark[level=0,dest=appendix.J]{The explicit sampler and its query bound}
\bookmark[level=1,dest=appendix.J]{J. The pool and rejection rule}
\bookmark[level=2,dest=lemma.18]{Lemma 18. Dyadic envelope}
\bookmark[level=1,dest=appendix.K]{K. The record}
\bookmark[level=2,dest=lemma.19]{Lemma 19. Sign likelihood}
\bookmark[level=2,dest=proposition.20]{Proposition 20. Log-score bound}
\bookmark[level=1,dest=appendix.L]{L. Tail comparison for balanced signs}
\bookmark[level=2,dest=theorem.21]{Theorem 21. Balanced sign comparison}
\bookmark[level=2,dest=subsection.L.4]{Gaussian inequalities used in the comparison}
\bookmark[level=1,dest=appendix.M]{M. Accounting for every evaluation}
\bookmark[level=1,dest=appendix.N]{N. Thinning the block}
\bookmark[level=2,dest=lemma.22]{Lemma 22. Early rejection}
\bookmark[level=2,dest=lemma.23]{Lemma 23. Sharper sign estimate}
\bookmark[level=2,dest=subsection.N.4]{Cost of the 48-column algorithm}
\bookmark[level=0,dest=appendix.O]{Exponential tails and deterministic caps}
\bookmark[level=1,dest=appendix.O]{O. Analytic lower bound}
\bookmark[level=2,dest=theorem.24]{Theorem 24. A bounded smooth hard family}
\bookmark[level=2,dest=corollary.25]{Corollary 25. Exact sampler tails}
\bookmark[level=1,dest=appendix.P]{P. Search along Gaussian smoothing}
\bookmark[level=2,dest=proposition.26]{Proposition 26. Forward and reverse search}
\bookmark[level=1,dest=appendix.Q]{Q. A coin rule for rare outcomes}
\bookmark[level=2,dest=lemma.27]{Lemma 27. Coin simulation}
\bookmark[level=1,dest=appendix.R]{R. Removing the success probability}
\bookmark[level=2,dest=proposition.28]{Proposition 28. Reciprocal estimator}
\bookmark[level=1,dest=appendix.S]{S. Exact sampler and deterministic cap}
\bookmark[level=1,dest=appendix.T]{T. When the Lipschitz bound also grows}
\bookmark[level=2,dest=theorem.29]{Theorem 29. Joint cap bounds}
\bookmark[level=0,dest=appendix.U]{U. Rounded output and finite oracle inputs}
\bookmark[level=1,dest=proposition.30]{Proposition 30. Query cost after rounding}
\bookmark[level=1,dest=proposition.31]{Proposition 31. External precision}

\end{document}